\documentclass[10pt,twocolumn,letterpaper]{article}

\usepackage[pagenumbers]{cvpr}

\usepackage{xcolor}
\usepackage{multirow}
\usepackage{arydshln}
\usepackage{listings}
\usepackage{pifont}

\definecolor{cvprblue}{rgb}{0.21,0.49,0.74}
\usepackage[pagebackref,breaklinks,colorlinks,allcolors=cvprblue]{hyperref}

\usepackage[hyphens]{url}
\usepackage{graphicx}
\usepackage{natbib}
\usepackage{caption}

\def\confName{CVPR}
\def\confYear{2027}

\title{Prompts When You Need Them: Failure-Aware Prompting for Automatic Video Segmentation in the Wild}
\author{
Kasra Derakhshandeh$^{1}$ \quad
Juan Luis Gonzalez$^{2}$ \quad
Pablo Garrido$^{2}$ \quad
Somali Chaterji$^{1}$\\
$^{1}$Purdue University \qquad $^{2}$Move78
}

\usepackage{algorithm}
\usepackage{algorithmic}
\usepackage{amsmath}
\usepackage{xcolor}

\newcommand{\name}{ReCue}

\begin{document}

\maketitle
\begin{abstract}
Automatic video segmentation with promptable foundation models such as SAM~2 has no user in the loop, so the system must decide on its own when to add or refresh prompts and what to inject. Existing methods update on fixed schedules or through learned queries, without checking whether propagation has failed, leading to missed objects, duplicate tracks, and degraded masks.
We propose \name{}, a failure-aware prompting framework for automatic video segmentation that requires no video-level training.
\name{} pairs a promptable video propagator, instantiated with SAM~2, with an off-the-shelf image segmenter, and decides when and what to re-cue (re-prompt). 
To decide when, it intervenes only on detected failure events, starting a new track when an entity is missing
from the propagated masks and refreshing a track when its occlusion score drops. 
To decide what, it validates each proposal against the mask of a promptable image predictor and starts new tracks only from proposals that pass.
To stress-test \name{}, we introduce FaceParse-Video, a synthetic video face parsing benchmark with 22 classes and rapid pose transitions that reveal unseen facial regions, and evaluate on it alongside six standard benchmarks.
With the image segmenter and the propagator held fixed, proposal validation raises the VEQ of periodic updates from 49.7 to 53.9 on VIPEntitySeg and from 43.4 to 53.8 on FaceParse-Video. Replacing periodic updates with failure-aware prompting raises it further to 56.1 and 66.4.
On occlusion-heavy OVIS, ReCue improves AP by 10.1 points over EntitySAM and by 3.6 points over DEVA with the same image segmenter and propagator. On FaceParse-Video, it improves fine-grained facial mIoU by 13.9 points over the strongest baseline. \looseness=-1

\end{abstract}

\section{Introduction}
\label{sec:intro}
    
\begin{figure*}[t]
  \centering
  \includegraphics[width=\textwidth]{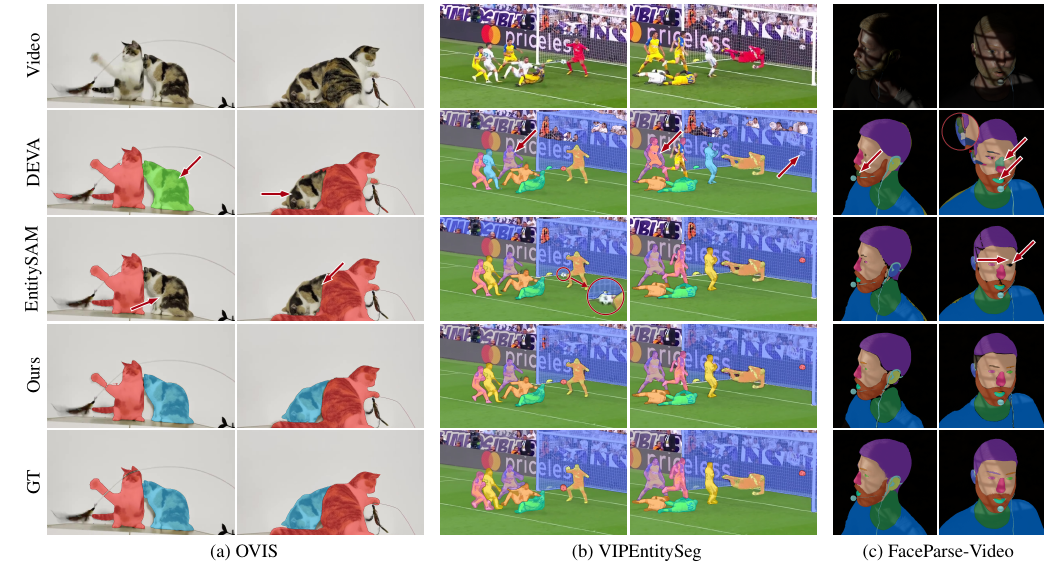}
  \caption{\small Qualitative comparison on video segmentation in the wild: (a) OVIS, (b) VIPEntitySeg, and (c) FaceParse-Video. Arrows mark failures. DEVA periodically merges image segmentations without checking whether propagation has failed, so it misses the cat after occlusion, switches a player's identity, loses the ball, and creates duplicate tracks (magnified ear). EntitySAM relies on learned query-based prompting and misses the occluded cat in OVIS, the small ball in the soccer scene (inset), and fine-grained facial parts in FaceParse-Video. In contrast, \name{} intervenes upon explicit failure cues: \textit{gap} events initialize tracks for missing entities, such as the ball, while \textit{degradation} events refresh degraded tracks, such as the occluded cat and the facial parts in (c).}
  \label{fig:teaser}
\end{figure*}

Video segmentation is a fundamental problem in computer vision with applications in autonomous driving, video editing and creative content, surveillance, medical imaging, and robotics \cite{chen2025solve, yang2026live, norouzi2026videomt, ma2025medsam2, li2025object}. Many of these applications need every entity in a video segmented and tracked automatically.

Promptable foundation models for segmentation such as SAM~2~\cite{Ravi2024SAM2S} propagate masks from user-provided prompts, but automatic video segmentation has no user in the loop, so the system must decide on its own when to add or refresh prompts and what to inject. Otherwise, a new track does not start when a new object appears or is disoccluded, and a track that drifts over a long video does not get corrected. These challenges expose two main failure modes: coverage \textit{gap} and mask \textit{degradation}. A gap occurs when a visible entity is missing from the propagated masks. Degradation occurs when a tracked entity's mask becomes unreliable over time. Reliable automatic segmentation requires detecting both failure modes and intervening when needed.

Existing automatic video segmentation methods address object discovery and temporal propagation from different perspectives. Decoupled video segmentation frameworks, such as DEVA~\cite{deva}, combine image segmentation with video propagation to enable automatic segmentation without end-to-end video training. However, they periodically merge image predictions into propagated tracks instead of triggering updates in response to detected failures, which can further introduce duplicated tracks and unnecessary mask prompt updates. In contrast, EntitySAM~\cite{Ye2025EntitySAMSE} extends SAM~2 with learned query-based prompting for automatic object discovery. However, it does not explicitly detect propagation failures or adapt its prompting strategy based on propagation reliability. Thus, it may miss small or late-appearing objects or propagate degraded masks, as shown in Figure~\ref{fig:teaser}. Although both approaches update predictions, neither explicitly conditions corrective intervention on detected coverage gaps or mask degradation. Such observations call for a failure-aware strategy that intervenes whenever coverage is incomplete or propagation becomes unreliable.\looseness=-1

We propose \name{}, a failure-aware prompting framework for automatic video segmentation that requires no video-level training. \name{} pairs a promptable video propagator, instantiated with SAM~2, with an off-the-shelf image segmenter. It initializes tracks from the segmenter's first-frame proposals and propagates them, and instead of fusing new proposals at fixed intervals, it decides \textit{when} and \textit{what} to re-prompt. To decide when, we detect two failure events: \textit{gap events}, where the image proposals reveal missing objects from the propagated masks, and \textit{degradation events}, where low occlusion scores, which measure visibility of previous segmentations in the current frame, signal unreliable propagation. To decide what, as image proposals may be noisy, we first validate their consistency against a promptable image-level predictor. We then add validated proposals as new prompts for missing objects, while refreshing a degraded track with the best-matching proposal of its class, enabling robust mid-video object discovery and prompt correction, as shown in Figure~\ref{fig:teaser}.

To validate our approach under challenging, fine-grained conditions, we introduce \textit{FaceParse-Video}, a synthetic benchmark for video face parsing with 22 semantic classes (Figure~\ref{fig:teaser}(c)). It tests segmentation under occlusions and rapid pose and camera changes that progressively reveal previously unseen facial regions.
We evaluate \name\ on VIPEntitySeg, VIPSeg, OVIS, FaceParse-Video, BURST, and VSPW. Extensive experiments show that failure-aware prompting improves both the precision and recall of predicted tracks, reducing spurious tracks and missed entities and improving overall segmentation quality. Additional analysis on 300-VW using oracle image proposals further shows the benefits of our prompting strategy for fine-grained segmentation on in-the-wild face videos. Our contributions are:

\begin{enumerate}
    \item We introduce \name{}, a failure-aware prompting framework for automatic video segmentation that re-prompts only upon explicit failure cues and requires no video-level training. On FaceParse-Video, \name{} outperforms every tested fixed-interval policy by at least 18.1 points in track precision and 6.9 points in track recall.

    \item We propose \textit{consistency-based proposal validation}, which starts new tracks only from proposals that pass a single-frame check against the mask of a promptable image predictor, suppressing fragmented or inconsistent proposals and improving robustness across different off-the-shelf image segmenters.

    \item We present \textit{FaceParse-Video}, the first synthetic benchmark for video face parsing with 22 semantic classes and dense ground-truth annotations. The dataset is designed to evaluate fine-grained segmentation under occlusions and challenging pose and camera transitions that progressively reveal unseen regions.
    \item \name{} outperforms prior automatic segmentation methods on VIPEntitySeg, VIPSeg, OVIS, FaceParse-Video, and 300-VW. On occlusion-heavy OVIS, it gains 10.1 AP points over EntitySAM and 3.6 over DEVA. On FaceParse-Video, \name{} improves mIoU on fine-grained facial parts by 13.9 points over the strongest baseline. \looseness=-1

\end{enumerate}

\section{Related Work}
\label{sec:related_work}

\noindent\textbf{End-to-End Video Segmentation.}
End-to-end video segmentation methods jointly learn segmentation and temporal association in a unified architecture using densely annotated video datasets~\cite{Wu2021SeqFormerST,li2022video,wang2021max,zhang2023dvis,Kim2022TubeFormerDeepLabVM,VPS, huang2022minvis,idol,heo2025autoregressive,norouzi2026videomt}. Subsequent work further improves temporal robustness through enhanced query matching, memory management, open-vocabulary supervision, and video-specific adaptation of pretrained image segmentation models~\cite{mdqe, lee2025cavis, lee2025lomm, fang2024unified,zhang2025dvis++, kim2026bootstrapping, zhu2026generalizing}.
Unlike these approaches, \name\ uses frozen foundation models with failure-aware prompting, eliminating video-specific training.

\noindent\textbf{Video Object Segmentation (VOS).}
VOS propagates user-initialized objects throughout a video while maintaining temporal consistency~\cite{vos, cheng2022xmem, cheng2024putting}. To mitigate propagation errors, Reliable Propagation-Correction Modulation~\cite{xu2022reliable} uses reliability-filtered features to correct tracked objects. More recently, foundation models such as SAM~2~\cite{Ravi2024SAM2S} have advanced promptable video segmentation through robust mask propagation from diverse prompt types. Extensions such as SAM2Long and SAMURAI further improve propagation robustness and memory management~\cite{ding2025sam2long,yang2024samurai,videnovic2025distractor,wang2026detectorinthelooptrackingactivememory}. While generic automatic mask proposals exist, these methods still require user-provided prompts or lack explicit mechanisms for reliably integrating newly appearing entities during propagation. In contrast, \name{} adds and refreshes prompts only when propagation fails, starting new tracks from validated image proposals.

\noindent\textbf{Automatic Video Segmentation.}
Automatic video segmentation aims to segment and track objects throughout a video without user input. It often combines image segmentation with temporal association or propagation.
Earlier approaches do not filter image segmentation proposals and just associate them to detected video objects~\cite{Bergmann2019TrackingWB, Liu2021OpeningUO, Garg2021MaskSA, Cheng2021RethinkingSN, burst,Yang2023TrackAS}. 
DEVA~\cite{deva} advances this paradigm through semi-online denoising and periodic fusion of image segmentations. SAM-Track~\cite{cheng2023segmenttrack} periodically searches for untracked objects, and SAM2MOT~\cite{jiang2026sam2mot} and SAMIDARE~\cite{samidare} add and refresh tracks from detector boxes, but these methods use the proposals without independent validation. EntitySAM~\cite{Ye2025EntitySAMSE} builds on SAM~2 and learns automatic prompt generation for object discovery, while SAM~3~\cite{carion2025sam} introduces text-guided promptable video segmentation. Concurrent works build on SAM~2 and SAM~3 to discover objects in uncovered regions~\cite{su2026toward}, resolve a box tracker's ambiguous identity assignments~\cite{holmberg2026selective}, or process long videos in overlapping chunks~\cite{rocky2026towards}. Unlike these methods, \name{} updates prompts only upon explicit \textit{gap} or \textit{degradation} events and starts new tracks only from validated proposals.

\noindent\textbf{Video Face Parsing Benchmarks.}
Image face parsing datasets~\cite{le2012interactive, lapa, CelebAMask-HQ, wood2021fake} provide detailed facial part annotations but do not assess temporal consistency. The Short-video Face Parsing Challenge~\cite{zhang2021shuffle} covers 18 categories but annotates only one frame per second. The 300-VW parsing benchmark~\cite{wang2019face} labels every frame but distinguishes only four foreground classes. We introduce \textit{FaceParse-Video}, which labels 22 semantic classes in every frame. It stress-tests video segmentation under occlusion and rapid pose and camera transitions that reveal previously unseen fine-grained facial regions. 

\section{Approach}
\label{sec:method}
\begin{figure*}[ht]
    \centering
    \vspace{-5pt}
    \includegraphics[width=0.8\textwidth]{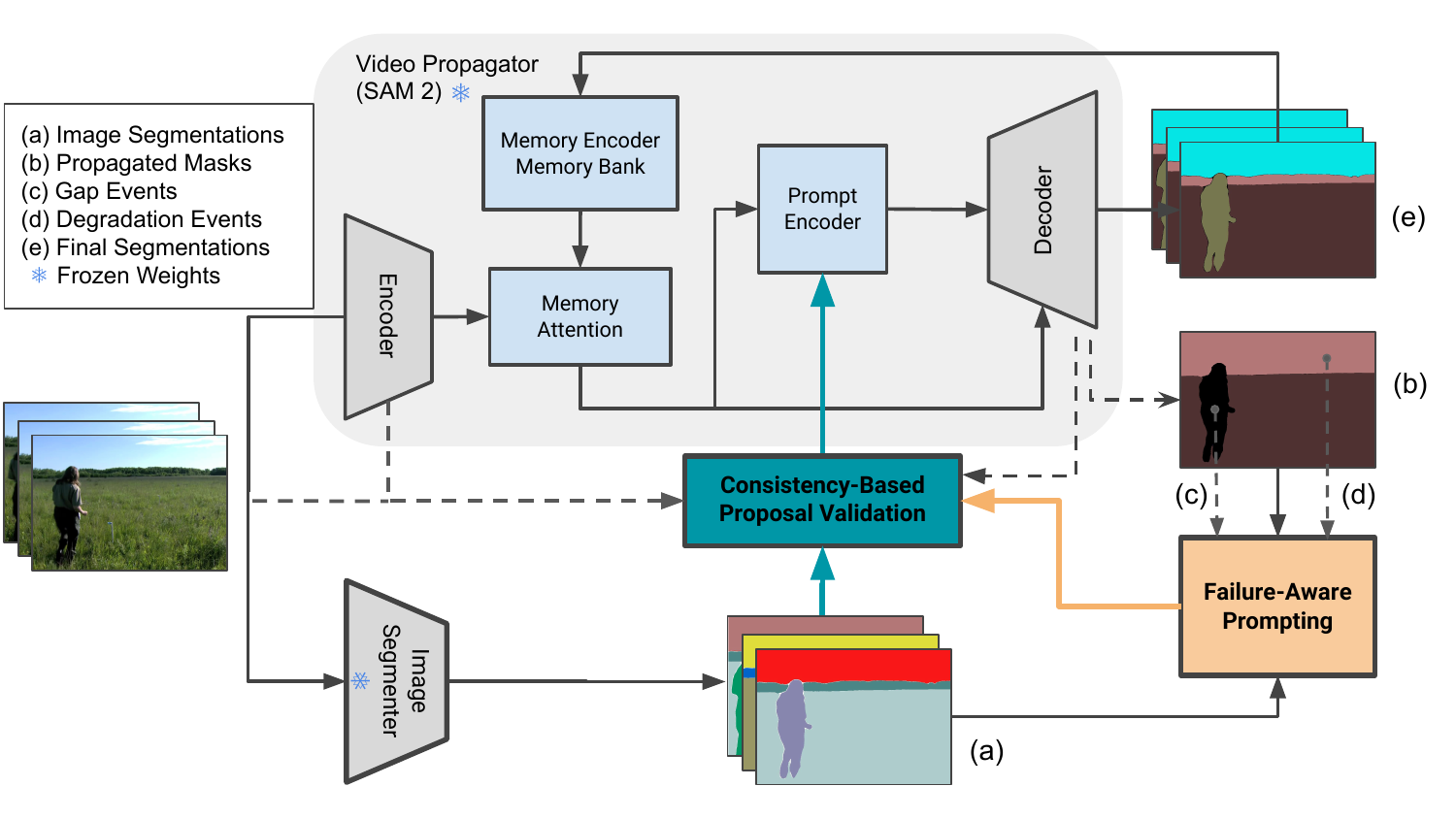}
    \vspace{-10pt}
    \caption{\name{} overview. Each input frame is processed by two frozen models: (1) a video propagator (SAM~2) that propagates instance masks with memory attention (b), and (2) a pretrained image segmenter that generates per-frame mask proposals (a). Failure-Aware Prompting decides \textit{when to prompt}: it selects candidate proposals only upon \textit{gap} events (c) or \textit{degradation} events (d). Consistency-Based Proposal Validation decides \textit{what to prompt}: a proposal is used to initialize a new track only if it passes a single-frame consistency check. The check reuses the propagator's image encoder and mask decoder as a promptable image predictor (dashed lines). The injected prompts are encoded and passed to the decoder to produce the final segmentations (e).}
    \label{fig:overview}
    \vspace{-3.5pt}
\end{figure*}

We propose \name, a failure-aware prompting framework for automatic video segmentation on in-the-wild videos. Our framework combines the benefits of SAM~2's memory-based video mask propagation and domain-specific image-based segmentation with our novel failure-aware prompting for reliable object discovery and tracking. Figure~\ref{fig:overview} provides an overview.
Given an input video, \name{} utilizes image-level segmentations to provide explicit mask initialization and to create new tracks for novel entities or instances that appear mid-video (see Figure~\ref{fig:overview} (a)).
Since image-level proposals may be noisy, our \emph{consistency-based proposal validation} decides \textit{what to prompt}: we sample points within each proposal to prompt the SAM~2 image predictor, compare the resulting mask with the original proposal, and retain proposals that pass overlap and confidence checks for first-frame initialization and new tracks. We initialize SAM~2 from the validated masks in the first frame and propagate them over time (see Figure~\ref{fig:overview} (b)). During propagation, our \emph{failure-aware prompting} mechanism uses explicit failure cues to decide \textit{when to prompt} (see Figure~\ref{fig:overview} (c) and (d)). See Section~\ref{sec:supp_intuitions} for the design rationale.

\vspace{-0.5cm}
\paragraph{Failure events.}
We define a \emph{failure event} as an observable condition during propagation indicating that the prompt set is incomplete or unreliable and thus requires intervention.
In \name, we use two failure events: (i) a \emph{gap event}, triggered when image proposals reveal missing instances from the propagated masks, and (ii) a \emph{degradation event}, triggered when a track's occlusion score falls below a threshold, showing potentially unreliable propagation.
We react to an event by injecting a validated proposal as a new prompt (gap) or as a refreshed prompt for only the affected track (degradation).
The following sections formalize the problem, motivate and present our failure-aware prompting mechanism, and describe our consistency-based proposal validation that supports reliable prompt updates.\looseness=-1
\subsection{Problem Formulation}
We denote the time index of a video sequence by $t \in \{1,\dots,T\}$ and the input frame by $\mathbf{I}_t$. Our goal is to produce a set of $K_t$ temporally consistent instance masks $\mathcal{M}_t=\{\mathbf{m}_t^k\}_{k=1}^{K_t}$, where each $\mathbf{m}_t^k \in \{0,1\}^{H\times W}$ is a binary mask for instance $k$. Intermediate mask hypotheses may overlap. Conflicts are resolved via logit-based mask fusion, after which we enforce $\mathbf{m}_t^i \cap \mathbf{m}_t^j=\emptyset$ for $i\neq j$ so that each pixel is assigned to a single instance. 

We use a pretrained image segmentation model $\mathcal{S}(\cdot)$ for object discovery. Given a frame $\mathbf{I}_t$, it produces $N_t$ per-frame instance proposals $\mathcal{S}_t=\mathcal{S}(\mathbf{I}_t)=\{\mathbf{s}_t^j\}_{j=1}^{N_t}$, where each $\mathbf{s}_t^j$ is a binary mask. The model $\mathcal{S}$ can be any off-the-shelf image segmenter for the task at hand.
In addition, we rely on SAM~2's propagation and prompt-based refinement. The image-level prediction is denoted by $\mathbf{M}^{SAM}=\text{SAM}_{\text{img}}(\mathbf{I};\mathbf{Z})$, where $\mathbf{Z}$ are input prompts (point coordinates). For video inference, the SAM~2 video predictor propagates tracked masks as $\mathcal{M}_t^{\text{prop}}=\text{SAM}_{\text{vid}}(\mathbf{I}_t,\mathcal{M}_{t-1})$ via a memory bank. Here, $\mathcal{M}_{t-1}$ denotes the active track/prompt set carried into propagation that can be updated online by injecting masks for newly appearing objects or refreshed masks for degraded tracks.\looseness=-1

\begin{table}[t]
\caption{\small
Comparison of prompt-update policies using the same image segmenter
and SAM~2 propagator within each dataset.
Periodic Fusion uses fixed-interval updates without denoising.
DEVA adds three-frame semi-online denoising to Periodic Fusion,
while ``+ SAM check'' adds our consistency-based proposal validation.
\name{} combines failure-aware updates with proposal validation.
Here, Prec. and Rec. denote precision and recall, respectively.}

\centering
\scriptsize
\setlength{\tabcolsep}{1.5pt}
\renewcommand{\arraystretch}{1.08}

\begin{tabular*}{\columnwidth}{@{\extracolsep{\fill}}ll*{6}{c}@{}}
\toprule
\multirow{2}{*}{Method}
& \multirow{2}{*}{Interval}
& \multicolumn{3}{c}{VIPEntitySeg}
& \multicolumn{3}{c}{FaceParse-Video} \\
\cmidrule(lr){3-5}\cmidrule(lr){6-8}
& & VEQ & VEQ$^{\mathrm{SQ}}$ & VEQ$^{\mathrm{RQ}}$
& VEQ & Prec. & Rec. \\

\midrule

\multirow{3}{*}{Periodic Fusion}
& 5 frames
& 49.7 & 84.0 & 59.2 & 43.4 & 26.2 & 62.6 \\
& 3 frames
& 47.2 & 83.6 & 56.5 & 40.4 & 19.4 & 62.9 \\
& Every frame
& 39.9 & 83.4 & 47.8 & 33.7 & 9.4 & 64.2 \\

\midrule

\multirow{3}{*}{DEVA~\cite{deva}}
& 5 frames
& 52.9 & 84.2 & 62.9 & 51.3 & 38.2 & 64.2 \\
& 3 frames
& 51.3 & 84.2 & 60.9 & 50.5 & 31.8 & 65.3 \\
& Every frame
& 48.1 & 84.2 & 57.1 & 49.6 & 19.8 & 67.4 \\

\midrule

\multirow{3}{*}{\shortstack[l]{Periodic Fusion\\+ SAM check}}
& 5 frames
& 53.9 & 85.2 & 63.3 & 53.8 & 63.0 & 56.3 \\
& 3 frames
& 53.0 & 85.4 & 62.0 & 53.5 & 60.0 & 56.2 \\
& Every frame
& 48.1 & \textbf{86.1} & 55.9 & 50.7 & 52.9 & 53.4 \\

\midrule

\textbf{\name{}} (ours) & Adaptive
& \textbf{56.1} & 84.8 & \textbf{66.2}
& \textbf{66.4} & \textbf{81.1} & \textbf{74.3} \\

\bottomrule
\end{tabular*}
\label{tab:update_policy}
\vspace{-18pt}
\end{table}
{\subsection{Limitations of Periodic Prompt Updates}
\label{sec:periodic-motivation}

A natural way to combine image segmentation with video propagation is to fuse image proposals into propagated tracks at fixed intervals~\cite{cheng2023segmenttrack, deva}, a baseline strategy we call \emph{periodic fusion}. 
DEVA~\cite{deva} extends this by applying temporal in-clip consensus (semi-online mask denoising across a short window of frames) to filter proposals before fusion. 
Both approaches schedule fixed-interval updates without explicit propagation failure conditioning.\looseness=-1

Table~\ref{tab:update_policy} compares these policies on VIPEntitySeg and FaceParse-Video, with the image segmenter and SAM~2 propagator fixed within each dataset. More frequent updates can harm tracking, since image proposals are noisy. On VIPEntitySeg, moving from five-frame to every-frame periodic fusion reduces VEQ from 49.7 to 39.9, despite minor changes in mask quality (VEQ$^{\text{SQ}}$). On FaceParse-Video, precision falls from 26.2 to 9.4, while recall increases only from 62.6 to 64.2. Even with DEVA's denoising, updating every frame instead of every five frames on FaceParse-Video raises recall by only 3.2 points (64.2 to 67.4) but lowers precision by 18.4 points (38.2 to 19.8). Frequent updates can introduce duplicate tracks, as illustrated in Figure~\ref{fig:teaser}(c), while longer intervals can delay detection or miss objects that appear briefly between updates. This tradeoff calls for a prompting policy that decides \textit{when} to intervene.}

\subsection{Failure-Aware Prompting}

To address this, \name{} monitors propagation and intervenes only when it detects failures. We initialize SAM~2 using validated image proposals from the first frame (Sec.~\ref{sec:proposal_validation}) and propagate these masks across the video. During inference, we adaptively update the prompt set using two failure-aware mechanisms: (1) \textit{Gap-driven prompt injection}, which creates new tracks when previously uncovered regions appear, and (2) \textit{Confidence-guided prompt correction}, which refreshes prompts for tracks flagged as degraded by low occlusion scores. These two mechanisms form the core of our failure-aware prompting strategy. We first describe gap-driven prompt injection for mid-video object discovery, and then confidence-guided prompt correction for reliable tracking. \looseness=-1

\subsubsection{Gap-Driven Prompt Injection.}

To detect potential object emergence during propagation, we first compute
the set of propagated masks at frame $t$:
$\mathcal{M}_t^{\text{prop}}
=
\text{SAM}_{\text{vid}}(\mathbf{I}_t, \mathcal{M}_{t-1})
=
\{ \mathbf{m}_t^{k,\text{prop}} \}_{k=1}^{K_{t-1}}$.
These masks are aggregated into a unified prediction map:
\begin{equation}
\mathbf{M}_t^{\text{agg}}
=
\bigvee\nolimits_{k=1}^{K_{t-1}} \mathbf{m}_t^{k,\text{prop}},
\qquad
\mathbf{U}_t
=
1-\mathbf{M}_t^{\text{agg}},
\end{equation}
where $\vee$ denotes a pixel-wise logical OR operation.

If gap region $\mathbf{U}_t$ is non-empty, we query the image segmentation model to obtain per-frame proposals
$\mathcal{S}_t = \{ \mathbf{s}_t^j \}_{j=1}^{N_t}$.
Rather than evaluating all proposals, we only consider instances whose pixels intersect the gap region. To avoid unnecessary computation and suppress small boundary artifacts, we first preselect candidates at reduced resolution: we downsample $\mathbf{U}_t$ and the proposal masks by a factor of 4 and retain only the instances that remain.
Finally, we evaluate candidates at full resolution.
Mathematically speaking, we define the candidate set as
\begin{equation}
\mathcal{C}_t
=
\left\{
\mathbf{s}_t^j \in \mathcal{S}_t
\;\middle|\;
|\mathbf{s}_t^j \cap \mathbf{U}_t| > 0
\right\}.
\end{equation}
Each candidate mask is evaluated using an overlap criterion, i.e.,
$r_t^{g,j}
=|\mathbf{s}_t^j \cap \mathbf{U}_t| / {|\mathbf{s}_t^j|}$.
Given a gap-overlap threshold $\tau_g$, only instances that satisfy $r_t^{g,j} \ge \tau_g$ and pass the consistency-based proposal validation are injected as new prompts and added to the active mask set, as follows:
\begin{equation}
\mathcal{M}_t
=
\mathcal{M}_t^{\text{prop}} \cup
\left\{
\mathbf{s}_t^j \in \mathcal{C}_t
\;\middle|\;
r_t^{g,j} \ge \tau_g
\right\}.
\end{equation}
This mechanism enables the model to dynamically discover and track objects absent from earlier frames. However, beyond object emergence, the propagation itself may degrade over time due to occlusions, large pose or viewpoint changes, or confusion between similar-looking entities. Next, we address these propagation failures through a prompt correction strategy to keep reliable tracking throughout the video.

\subsubsection{Confidence-Guided Prompt Correction.}
SAM~2 maintains an occlusion score for each tracked instance during propagation. The sign indicates if the object is present, while the magnitude shows the confidence level.
Lower signed scores indicate the target is likely missing, potentially reflecting occlusion or ambiguous tracking.
We thus use this score as a cue for potentially unreliable propagation to trigger corrective re-prompting. Let $\mathcal{M}_t^{\text{prop}}=\{ \mathbf{m}_t^{k,\text{prop}} \}_{k=1}^{K_{t-1}}$
and $o_t^k$ denote the propagated masks at frame $t$ and the raw occlusion score (logit) for instance $k$, respectively. If $o_t^k < \tau_o$, the track is flagged as degraded, where $\tau_o$ is the occlusion threshold.
We then recondition only the degraded instance by re-prompting SAM~2 with a matching image proposal from the current frame.\looseness=-1

We use the occlusion score as a reliability metric, akin to SAM2Long~\cite{ding2025sam2long}. However, unlike SAM2Long, which exploits it internally to improve memory-based propagation for a fixed set of tracks, we utilize it to trigger external prompt correction, refreshing likely unreliable tracks with matching image-segmenter proposals.
For each degraded instance, we search for a replacement mask among the image proposals
$\mathcal{S}_t = \{ \mathbf{s}_t^j \}_{j=1}^{N_t}$
that share the same semantic class as the propagated mask.
Among these candidates, we choose the proposal with maximum overlap:
\begin{equation}
j^* =
\arg\max_j
\mathrm{IoU}(\mathbf{s}_t^j, \mathbf{m}_t^{k,\text{prop}}).
\end{equation}
If such a candidate exists, the propagated mask is replaced, i.e., $\mathbf{m}_t^k \leftarrow \mathbf{s}_t^{j^*}$.
The updated mask is injected as a refreshed prompt into $\text{SAM}_{\text{vid}}$, reconditioning only the degraded instance's memory while leaving the rest unchanged.

\subsubsection{Logit-Based Mask Fusion.}
After gap injection and prompt correction, overlapping mask hypotheses may occur. Instead of using hard binary merging, we use SAM~2’s raw logits to determine the final segmentation. Let $\ell_t^k(x)$ denote the logit at pixel $x$ for instance $k$.
The final assignment is as follows:
\begin{equation}
y_t(x) = \arg\max_k \ell_t^k(x),
\end{equation}
where $y_t(x)$ denotes the instance ID assigned to pixel $x$ at frame $t$. 
This resolves overlapping masks by assigning each pixel to the highest-confidence instance.

\subsection{Consistency-Based Proposal Validation}
\label{sec:proposal_validation}

\begin{figure}[t]
    \centering

    \begin{minipage}{0.48\columnwidth}
        \centering
        \scriptsize Noisy Masks\\ [0.5pt]
        \includegraphics[width=\linewidth]{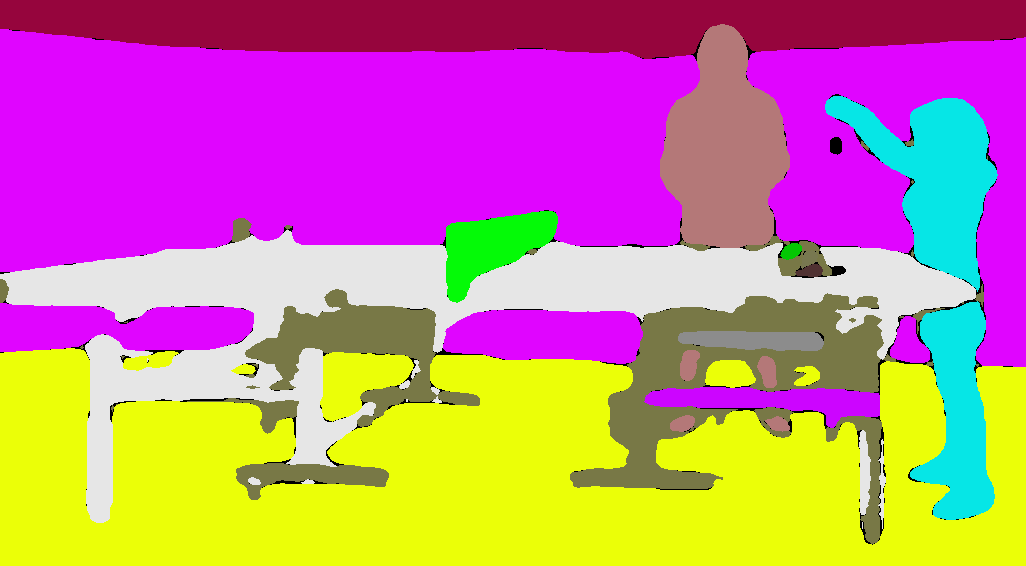}
    \end{minipage}\hfill
    \begin{minipage}{0.48\columnwidth}
        \centering
        \scriptsize Consistency-based Proposal Validation\\[1pt]
        \includegraphics[width=\linewidth]{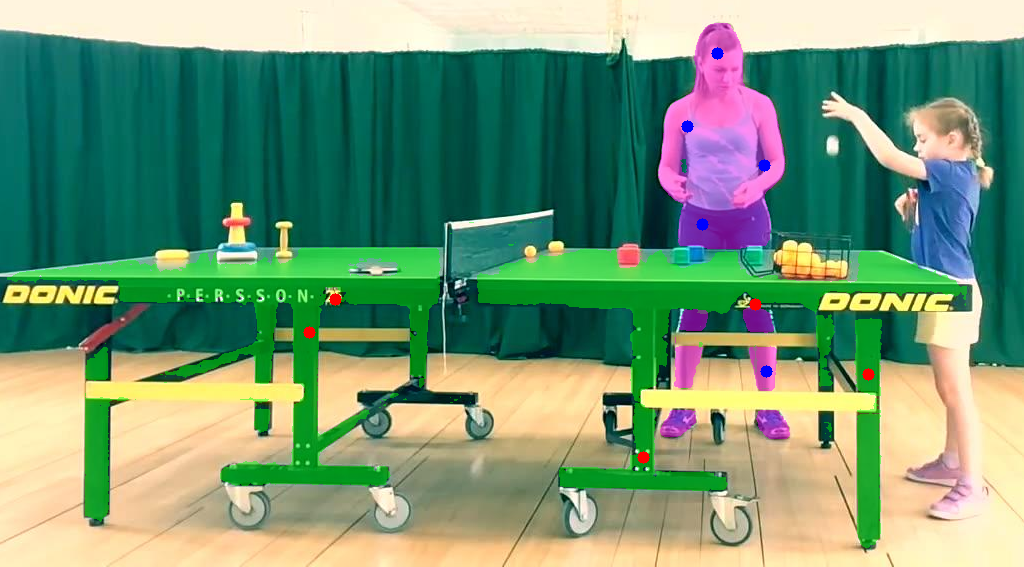}
    \end{minipage}

    \caption{\small
    Consistency-based proposal validation.
    \textit{Left:} Noisy per-frame proposals from the image segmenter. \textit{Right:} RGB frame with the $\mathrm{SAM}_{\mathrm{img}}$ refined mask overlaid.
    The olive-green proposal captures only a small part of the table tennis object. Prompting SAM with points sampled from this region produces a table mask that covers only a small fraction of the original proposal, so the proposal is discarded. In contrast, the mask for the person in the background aligns well with the proposal and is retained.
    }
    \label{fig:denoiser}
    \vspace{-8pt}
\end{figure}

Reliable prompt updates depend on the quality of instance proposals $\mathbf{s}_t^j \in \mathcal{S}_t$ generated by the image segmentation model. These proposals may be noisy, as illustrated in Figure~\ref{fig:denoiser}, resulting in objects split into disconnected fragments. To validate candidate proposals, we employ the strong boundary localization capability of the SAM image predictor $\text{SAM}_{\text{img}}$.
For each proposal $\mathbf{s}_t^j$, 
we sample
a set of $P$ point prompts $\mathbf{Z}_t^j = \{\mathbf{p}_1, \dots, \mathbf{p}_P\}
\; \mathbf{p}_i \in \mathbf{s}_t^j$, where $\mathbf{p}_i$ are pixel coordinates inside the mask. Finally, we obtain a refined mask using SAM, i.e.,
$\mathbf{M}_t^{j, \text{SAM}} =
\text{SAM}_{\text{img}}(\mathbf{I}_t; \mathbf{Z}_t^j)$.

To assess structural consistency, we compute the overlap ratio between the image model's segmentation proposal and the SAM-generated mask:

\begin{equation}
	r_t^{v,j} =|\mathbf{s}_t^j \cap \mathbf{M}_t^{j, \text{SAM}}| \ / \
     |\mathbf{s}_t^j|.
\end{equation}

We use this overlap ratio rather than IoU because SAM only validates the proposal and does not replace it (see Section~\ref{sec:supp_overlap_iou}). We further utilize the SAM confidence score $c_t^j$ to reject uncertain refinements, especially small noisy proposals that may still have some mild overlap with the original mask.
A proposal passes validation only if $r_t^{v,j} \ge \tau_v$ and $c_t^j \ge \tau_c$, where $\tau_v$ is the overlap threshold and $\tau_c$ is the mask confidence threshold.
This validation step ensures that injected masks correspond to coherent object regions and prevents fragmented or inconsistent proposals from corrupting the propagation process, as shown in Figure~\ref{fig:denoiser}. Furthermore, this validation strategy is compatible with different image segmenters, since SAM validates the original proposals through independently generated masks without requiring task-specific retraining.

{
Our consistency-based proposal validation improves periodic fusion across almost all reported metrics,
with substantial precision gains, using only the current frame rather than the future frames, as DEVA's denoising requires (see Table~\ref{tab:update_policy}).
Our unified framework combines this validation with failure-aware prompting, initializing or correcting tracks only upon detected failures.
On both datasets, our strategy achieves the highest VEQ and the best precision and recall on FaceParse-Video.\looseness=-1
}

\section{FaceParse-Video Dataset}
\label{sec:dataset}

Inspired by the synthetic data generation framework of~\cite{wood2021fake}, we develop an enhanced procedural synthesis and rendering pipeline to generate a fully controlled large-scale face analysis dataset with boosted appearance and occlusion diversity. The dataset targets fine-grained video segmentation under rapid pose changes, where new facial regions progressively appear. Combined with small facial components (e.g., eyes, lips) and ambiguous boundaries (e.g., nose and skin), this dataset makes reliable tracking particularly challenging.
Our pipeline incorporates a parametric 3D human model for precise control over facial geometry, as in~\cite {wood2021fake}. To improve photorealism, we employ physically based skin materials, strand-based hair, clothing, and facial accessories. We render using environment lighting in \emph{Cycles} \cite{cycles2011}, a physically based path tracer. Our key contribution lies in substantially expanding the combinatorial appearance space through rapid pose changes, diverse accessories, and realistic occlusions. The asset library includes 61 masks, 56 hats, 126 glasses, 512 headphone variants, and 36 categories of external occluders. We also introduce a procedural fitting pipeline to align facial accessories with the underlying face geometry. See Section~\ref{sec:supp_synth} for further details.\looseness=-1

\section{Experiments}
\label{sec:results}
 
{\noindent\textbf{Datasets.}
Following prior work~\cite{Ye2025EntitySAMSE,zhang2025dvis++},
we evaluate zero-shot COCO-to-video transfer across three tasks without any target-dataset fine-tuning:
video instance segmentation on OVIS~\cite{ovis}, video entity segmentation on VIPEntitySeg~\cite{Ye2025EntitySAMSE}, i.e., class-agnostic VIPSeg, and video panoptic segmentation on VIPSeg~\cite{vipseg}.
In addition, we assess fine-grained video semantic segmentation of faces (using an image segmenter trained on face frames) on the 330 synthetic validation videos of FaceParse-Video, densely annotated with 22 semantic classes. Finally, we evaluate on the 300-VW test set~\cite{wang2019face} to validate our prompting strategy on in-the-wild facial videos. Additional results on BURST and VSPW are provided in Section~\ref{sec:add_quant_res}.
}

\noindent\textbf{Implementation Details.} For zero-shot evaluation, we pair COCO-pretrained EoMT-B/L~\cite{eomt} image segmenters with SAM~2.1 ViT-S/L without fine-tuning. We follow EntitySAM~\cite{Ye2025EntitySAMSE} for post-hoc semantic labeling and merging using GPT-5.1 unless otherwise stated. Our zero-shot EntitySAM reproductions use the official implementation and the same labeler. For FaceParse-Video, we train a lightweight 22-class head on a frozen C-RADIOv3-B~\cite{radio} backbone. SAM~2, DEVA, and \name{} share this image segmenter, trained on annotated training frames. EntitySAM is trained on the same training split using its official implementation. We keep both SAM~2 predictors frozen in all of our experiments, and our framework requires no additional video-level training. We use $P=5$ point prompts per object proposal for consistency-based proposal validation.
We use fixed thresholds, set empirically, for our event-driven updates.
A proposal is injected when its overlap with the gap region exceeds $\tau_g=0.70$ and it passes consistency-based proposal validation, using an overlap and mask confidence threshold of $\tau_v=0.9$ and $\tau_c=0.8$, respectively. For prompt correction, we set $\tau_o = 4$ in zero-shot settings and $\tau_o = 10$ otherwise. 

\subsection{Quantitative Comparisons}

\begin{table}[t]
\caption{\small
Zero-shot video instance segmentation on COCO $\rightarrow$ OVIS.
LLM denotes the semantic track labeler.
$\dagger$ marks EntitySAM reproduction. DEVA and \name{} use EoMT-B segmenter and SAM~2.1 ViT-S propagator.
In the bottom block, SAM~3 is prompted with the 80 COCO class names, and \name{} uses EoMT-L proposals with SAM~3 for propagation and proposal validation.}
\centering
\scriptsize
\setlength{\tabcolsep}{2pt}
\renewcommand{\arraystretch}{1.08}

\begin{tabular*}{\columnwidth}{@{\extracolsep{\fill}}lcc*{5}{c}@{}}
\toprule
\multirow{2}{*}{Method}
& \multirow{2}{*}{Backbone}
& \multirow{2}{*}{LLM}
& \multicolumn{5}{c}{OVIS} \\
\cmidrule(lr){4-8}
& & & AP & AP$_{50}$ & AP$_{75}$ & AR$_{1}$ & AR$_{10}$ \\
\midrule

DEVA~\cite{deva} & ViT-S & GPT-5.1
& 28.1 & 46.1 & 28.5 & 13.0 & 39.2 \\

EntitySAM~\cite{Ye2025EntitySAMSE}
& ViT-S & GPT-4o
& 21.0 & 35.8 & 20.8 & 12.3 & 36.0 \\

EntitySAM\textsuperscript{\textdagger}~\cite{Ye2025EntitySAMSE}
& ViT-S & GPT-5.1
& 21.6 & 36.8 & 21.8 & 13.0 & 36.5 \\

\textbf{\name{}} (ours) & ViT-S & GPT-4o
& 31.4 & 49.8 & 31.7 & \textbf{14.3} & \textbf{41.5} \\

\textbf{\name{}} (ours) & ViT-S & GPT-5.1
& \textbf{31.7} & \textbf{49.9} & \textbf{32.2} & 14.2 & 41.2 \\

\midrule

SAM~3~\cite{carion2025sam} & ViT-L & GPT-5.1
& 36.0 & 48.7 & 40.4 & 13.8 & 39.8 \\

\textbf{\name{}} + SAM~3 (ours) & ViT-L & GPT-5.1
& \textbf{40.3} & \textbf{56.7} & \textbf{43.0} & \textbf{16.3} & \textbf{50.5} \\

\bottomrule
\end{tabular*}
\label{tab:ovis}
\end{table}

\noindent\textbf{OVIS Dataset.}
Table~\ref{tab:ovis} shows results on the challenging OVIS benchmark for video instance segmentation. \name{} substantially improves both average precision and recall. For instance, when using GPT-5.1 for semantic labeling of tracks after segmentation, \name{} improves over EntitySAM by 10.1 AP and 4.7 AR$_{10}$. The choice of LLM has little impact on \name{}, which shows similar gains with GPT-4o. With the same segmenter and propagator, \name{} also improves over DEVA by 3.6 AP and 2.0 AR$_{10}$. With SAM~3 as our propagator, \name{} improves over SAM~3 under the same protocol by 4.3 AP and 10.7 AR$_{10}$, showing that our prompting policy carries over to a stronger foundation model. These results support the effectiveness of failure-aware prompting under heavy occlusion.

\noindent\textbf{VIPEntitySeg Dataset.} For class-agnostic video entity segmentation, Table~\ref{tab:vipseg} (left) shows that \name{} achieves the highest VEQ, VEQ$^{\mathrm{RQ}}$, and STQ$^{\mathrm{EN}}$ with both backbone configurations. SAM~2 and SAM2Long, initialized with the same first-frame EoMT masks as \name{}, cannot discover new entities appearing mid-video. SAM~3, prompted with the COCO class vocabulary, produces accurate masks (85.1 VEQ$^{\mathrm{SQ}}$) but recovers far fewer entities (46.3 VEQ$^{\mathrm{RQ}}$), likely because many VIPSeg entities are not covered by its text prompts. Compared with EntitySAM, \name{} improves VEQ by at least 2.5, VEQ$^{\mathrm{RQ}}$ by at least 3.2, and STQ$^{\mathrm{EN}}$ by at least 4.1 with either ViT backbone, supporting the effectiveness of explicit failure-aware prompting without additional video-level training.

\begin{table}[t]
\caption{\small
Zero-shot transfer from COCO to VIPSeg for class-agnostic video entity segmentation (VIPEntitySeg, left) and video panoptic segmentation (VIPSeg, right).
``Auto'' denotes SAM's built-in automatic mask generator, while SAM~3 uses the COCO class vocabulary as text prompts.
For VIPSeg, ``--'' denotes methods without an open-vocabulary classification module.
$\dagger$ marks results reproduced using the official implementation.
}
\centering
\scriptsize
\setlength{\tabcolsep}{2.2pt}
\renewcommand{\arraystretch}{0.95}

\newcommand{\rot}[1]{\rotatebox[origin=c]{90}{\strut #1}}

\begin{tabular}{ll*{8}{c}}
\toprule
\multirow{2}{*}[-1.5em]{Method}
& \multirow{2}{*}[-1.5em]{Backbone}
& \multicolumn{4}{c}{VIPEntitySeg}
& \multicolumn{4}{c}{VIPSeg} \\
\cmidrule(lr){3-6}
\cmidrule(lr){7-10}
& &
\rot{VEQ} &
\rot{VEQ$^{\text{SQ}}$} &
\rot{VEQ$^{\text{RQ}}$} &
\rot{STQ$^{\text{EN}}$} &
\rot{VPQ} &
\rot{VPQ$^{\text{Th}}$} &
\rot{VPQ$^{\text{St}}$} &
\rot{STQ} \\
\midrule

SAM~2.1 (Auto)~\cite{Ravi2024SAM2S} & ViT-S
& 26.9 & 82.5 & 32.6 & 38.7
& \multicolumn{4}{c}{--} \\

SAM~2.1~\cite{Ravi2024SAM2S} & ViT-S
& 51.2 & 84.1 & 60.8 & 43.5
& \multicolumn{4}{c}{--} \\

SAM2.1Long~\cite{ding2025sam2long} & ViT-S
& 51.1 & 84.2 & 60.8 & 43.6
& \multicolumn{4}{c}{--} \\

DEVA ~\cite{deva} & ResNet-50
& 49.0 & 83.6 & 58.6 & 42.4
& \multicolumn{4}{c}{--} \\

FC-CLIP~\cite{yu2023fcclip} & ResNet-50
& 41.5 & 84.0 & 49.4 & 29.7
& 22.3 & 25.5 & 19.1 & 19.7 \\

OV-DVIS++~\cite{zhang2025dvis++} & ResNet-50
& 46.7 & 82.8 & 56.3 & 35.6
& 23.8 & 26.4 & 21.4 & 24.4 \\

EntitySAM\textsuperscript{\textdagger}~\cite{Ye2025EntitySAMSE} & ViT-S
& 51.4 & \textbf{84.7} & 60.7 & 41.2
& 30.0 & \textbf{34.8} & 25.9 & 32.1 \\

\addlinespace[2pt]
\hdashline[2pt/2pt]
\addlinespace[2pt]

\textbf{\name{}} (ours) & ViT-S
& \textbf{53.9} & 84.1 & \textbf{64.1} & \textbf{45.3}
& \textbf{30.7} & \textbf{34.8} & \textbf{27.1} & \textbf{35.4} \\

\midrule

SAM~2.1 (Auto)~\cite{Ravi2024SAM2S} & ViT-L
& 30.5 & 83.1 & 36.7 & 41.7
& \multicolumn{4}{c}{--} \\

SAM~3.1 ~\cite{carion2025sam} & ViT-L
& 39.4 & \textbf{85.1} & 46.3 & 36.0
& \multicolumn{4}{c}{--} \\

SAM~2.1~\cite{Ravi2024SAM2S} & ViT-L
& 53.5 & 84.9 & 63.1 & 45.5
& \multicolumn{4}{c}{--} \\

SAM2.1Long~\cite{ding2025sam2long} & ViT-L
& 53.3 & 84.4 & 63.1 & 45.4
& \multicolumn{4}{c}{--} \\

DEVA ~\cite{deva} & Swin-L
& 50.8 & 83.8 & 60.6 & 45.3
& \multicolumn{4}{c}{--} \\

FC-CLIP~\cite{yu2023fcclip} & ConvNeXt-L
& 43.4 & 84.8 & 51.2 & 32.4
& 27.9 & 30.9 & 25.0 & 24.2 \\

OV-DVIS++~\cite{zhang2025dvis++} & ConvNeXt-L
& 49.0 & 83.1 & 59.0 & 40.0
& 30.4 & 31.9 & \textbf{29.1} & 32.2 \\

EntitySAM\textsuperscript{\textdagger}~\cite{Ye2025EntitySAMSE} & ViT-L
& 53.5 & 84.8 & 63.0 & 43.0
& 31.0 & \textbf{36.5} & 26.2 & 33.5 \\

\addlinespace[2pt]
\hdashline[2pt/2pt]
\addlinespace[2pt]

\textbf{\name{}} (ours) & ViT-L
& \textbf{56.1} & 84.8 & \textbf{66.2} & \textbf{48.2}
& \textbf{32.3} & \textbf{36.5} & 28.6 & \textbf{38.0} \\

\bottomrule
\end{tabular}
\label{tab:vipseg}
\end{table}

\noindent\textbf{VIPSeg Dataset.} Table~\ref{tab:vipseg} (right) shows that \name{} improves over EntitySAM by at least 0.7 on VPQ and over 3.3 on STQ when using either ViT backbone, demonstrating stronger panoptic segmentation and temporal tracking.

\noindent\textbf{FaceParse-Video Dataset.} We evaluate fine-grained video semantic segmentation on FaceParse-Video. The dataset covers 22 facial classes, including salient regions (e.g., skin, hair, occluders) and fine-grained parts (e.g., eyes, lips, eyebrows). We report class-agnostic track quality before semantic merging using precision, recall, and VEQ, where a predicted track is considered a true positive if its spatiotemporal IoU with ground truth exceeds 0.5. We also report semantic segmentation performance using mIoU (overall and fine-grained) and $m\mathrm{VC}_{16}$~\cite{vspw}. Unlike EntitySAM, \name{} introduces no additional trainable modules on top of SAM~2. On a single H100, \name{} reduces average peak GPU memory from 24.4 to 5.1~GB, running at 1.2 FPS versus EntitySAM's 1.8 FPS (Section~\ref{sec:runtime}). SAM~3 is evaluated using the semantic class names as text prompts.

Table~\ref{tab:faceparse} shows that \name{} achieves the best class-agnostic tracking and mIoU, while EntitySAM attains the highest $m\mathrm{VC}_{16}$, consistent with its video-level training. EntitySAM and SAM~3 lack explicit failure detection and often miss small or newly visible regions, resulting in lower recall. \name{} explicitly detects missing or degraded tracks and updates prompts accordingly. This improves recall and tracking quality and produces substantially higher mIoU, particularly on fine-grained facial components. Figure~\ref{fig:teaser}(c) qualitatively illustrates these improvements.

\noindent\textbf{300-VW.} We evaluate on the public 300-VW~\cite{wang2019face} test set using its five-class protocol, complementing the richer 22-class coverage of FaceParse-Video with real facial videos. We use landmark-derived ground-truth masks as oracle image proposals to examine propagation and prompt-update behavior independently of image-segmentation quality. Table~\ref{tab:300vw} shows that \name{} improves over DEVA on overall mIoU (97.4 vs.~75.5) and fine-grained mIoU (97.3 vs.~64.2) by a large margin. This shows the benefits of failure-aware prompting even when accurate proposals are available. \looseness=-1

\begin{table}[t]
\caption{\small
FaceParse-Video comparisons. SAM~2, DEVA, and \name{}
use C-RADIOv3-B image segmenter for a fair
comparison.
\name{} achieves the best tracking scores and segmentation
mIoU, with particularly strong gains on fine-grained facial components.}
\centering
\scriptsize
\setlength{\tabcolsep}{2pt}
\renewcommand{\arraystretch}{1.05}
\resizebox{\columnwidth}{!}{%
\begin{tabular}{lc*{6}{c}}
\toprule
\multirow{2}{*}{Method}
& \multirow{2}{*}{Video Backbone}
& \multicolumn{3}{c}{Class-Agnostic Tracking}
& \multicolumn{3}{c}{Semantic Segmentation} \\
\cmidrule(lr){3-5}\cmidrule(lr){6-8}
& & VEQ & Precision & Recall
& $m\mathrm{IoU}$ & $m\mathrm{IoU}_{\text{fine}}$
& $m\mathrm{VC}_{16}$ \\
\midrule

SAM~2.1~\cite{Ravi2024SAM2S} & ViT-S
& 49.2 & 68.8 & 43.1
& 48.9 & 17.3 & 95.5 \\

SAM~3.1~\cite{carion2025sam} & ViT-L
& 39.5 & 69.3 & 27.4
& 29.6 & 9.4 & 94.4 \\

DEVA~\cite{deva} & ViT-S
& 51.3 & 38.2 & 64.2
& 68.3 & 48.2 & 96.5 \\

EntitySAM~\cite{Ye2025EntitySAMSE} & ViT-S
& 62.7 & 79.9 & 58.6
& 23.8 & 9.5 & \textbf{97.8} \\

\midrule

\textbf{\name{}} (ours) & ViT-S
& \textbf{66.4} & \textbf{81.1} & \textbf{74.3}
& \textbf{76.2} & \textbf{62.1} & 96.6 \\

\bottomrule
\end{tabular}%
}
\label{tab:faceparse}
\end{table}

\begin{table}[t]
\caption{\small
Face segmentation on 300-VW with oracle proposals.
mIoU$_{\text{fine}}$ averages over eyes, outer mouth, and inner mouth.}
\centering
\scriptsize
\setlength{\tabcolsep}{4pt}
\renewcommand{\arraystretch}{1.1}
\begin{tabular}{@{}lcccc@{}}
\toprule
Method & Video Backbone & mIoU & mIoU$_{\text{fine}}$ & $m\mathrm{VC}_{16}$ \\
\midrule
SAM~2.1~\cite{Ravi2024SAM2S}
& ViT-S & 60.4 & 41.8 & 94.0 \\
DEVA~\cite{deva}
& ViT-S & 75.5 & 64.2 & 94.4 \\
\midrule
\textbf{\name{}} (ours)
& ViT-S & \textbf{97.4} & \textbf{97.3} & \textbf{98.8} \\
\bottomrule
\end{tabular}
\label{tab:300vw}
\vspace{-5pt}
\end{table}

\subsection{Analysis}

\begin{table}[t]
\caption{Effect of explicit failure handling.
We compare reproduced EntitySAM with \name{} using EntitySAM
as its per-frame proposal generator.
Both use the ViT-S backbone.}
\label{tab:failure_handling}
\centering
\scriptsize
\setlength{\tabcolsep}{3.5pt}
\renewcommand{\arraystretch}{1.15}
\begin{tabular*}{\columnwidth}{@{\extracolsep{\fill}}lccccccc@{}}
\toprule
\multirow{2}{*}{Method}
& \multicolumn{2}{c}{VIPEntitySeg}
& \multicolumn{5}{c}{OVIS (with GPT-5.1 semantic labeler)} \\
\cmidrule(lr){2-3}\cmidrule(l){4-8}
& VEQ & STQ$^{\mathrm{EN}}$
& AP & AP$_{50}$ & AP$_{75}$ & AR$_1$ & AR$_{10}$ \\
\midrule
EntitySAM~\cite{Ye2025EntitySAMSE}
& 51.4 & 41.2
& 21.6 & 36.8 & 21.8 & 13.0 & 36.5 \\
\textbf{\name{}} (ours)
& \textbf{52.5} & \textbf{44.8}
& \textbf{32.2} & \textbf{49.7} & \textbf{33.5} & \textbf{15.8} & \textbf{41.3} \\
\bottomrule
\end{tabular*}
\vspace{-1mm}
\end{table}

\noindent\textbf{Effect of Explicit Failure Handling.} EntitySAM learns automatic prompting but does not explicitly detect propagation failures. We therefore use EntitySAM as the per-frame image proposal generator within \name{}, applying our failure-aware prompting and proposal validation. Table~\ref{tab:failure_handling} shows improvements over standalone EntitySAM on both VIPEntitySeg and OVIS. The gains are particularly pronounced on occlusion-heavy OVIS, highlighting the benefit of explicit failure handling in challenging videos prone to propagation errors.

\noindent \textbf{Effect of Different Stages of Failure-Aware Prompting.}
Table \ref{tab:dynamic_prompting} shows the effect of prompt injection and prompt correction. Both components improve performance, 
though their effect varies across datasets.
On FaceParse-Video, which contains extreme pose changes and frequent self-occlusions, prompt correction provides the largest gain. On VIPEntitySeg, prompt injection yields the largest improvement by discovering entities that appear mid-video. Overall, this ablation highlights the complementary roles of the two stages and demonstrates how our failure-aware prompting framework generalizes across different tasks.
\begin{table}[t]
\centering
\begin{minipage}[t]{0.48\linewidth}
\caption{\small Sequential ablation of failure-aware prompting on FaceParse-Video and VIPEntitySeg.
Prompt injection and correction are added cumulatively to SAM~2.
We use a ViT-S backbone for the results.\looseness=-1
}
\label{tab:dynamic_prompting}
\end{minipage}
\hfill
\begin{minipage}[t]{0.48\linewidth}
\caption{\small Effect of SAM proposal verification on VIPEntitySeg.
We report VEQ with and without verification for each image model.
Verification consistently improves performance across all four configurations.}
\label{tab:sam_verification_effect}
\end{minipage}

\par\medskip

\begin{minipage}[t]{0.48\linewidth}
\centering
\scriptsize
\setlength{\tabcolsep}{1.5pt}
\renewcommand{\arraystretch}{1.05}
\begin{tabular*}{\linewidth}{@{\extracolsep{\fill}}lcc@{}}
\toprule
Component & FaceParse & VIPEntity \\
 & (mIoU) & (VEQ) \\
\midrule
SAM~2.1      & 48.9 & 51.2 \\
+ Injection  & 53.3 & 53.4 \\
+ Correction & 76.2 & 53.9 \\
\bottomrule
\end{tabular*}
\end{minipage}
\hfill
\begin{minipage}[t]{0.48\linewidth}
\centering
\scriptsize
\setlength{\tabcolsep}{1.5pt}
\renewcommand{\arraystretch}{1.05}
\begin{tabular*}{\linewidth}{@{\extracolsep{\fill}}lcc@{}}
\toprule
Image model & w/o Verif. & w/ Verif. \\
\midrule
ViT-S  & 50.7 & 52.5 \\
EoMT-B & 52.7 & 53.9 \\
ViT-L  & 52.5 & 54.1 \\
EoMT-L & 54.8 & 56.1 \\
\bottomrule
\end{tabular*}
\end{minipage}
\end{table}

\noindent\textbf{Effect of Proposal Verification with SAM.}
Table~\ref{tab:sam_verification_effect} illustrates the effect of our consistency-based proposal verification. Applying proposal verification consistently improves VEQ across all image models, indicating that it effectively suppresses noisy mask proposals.

\section{Conclusion}
\label{sec:conclusion}

We proposed \name, a failure-aware prompting framework that narrows the reliability gaps of SAM~2, turning image segmenters into robust and effective video segmenters without additional expensive video-level training. \name\ monitors propagation and decides \textit{when} to intervene from explicit gap and degradation events and \textit{what} to prompt through consistency-based proposal validation, enabling robust mid-video object discovery and prompt correction. Furthermore, we introduce FaceParse-Video, a benchmark for fine-grained segmentation under fast pose changes and self-occlusion. Extensive experiments across entity, instance, panoptic, and fine-grained semantic face segmentation demonstrate our method's broad applicability and state-of-the-art performance on the VIPEntitySeg, VIPSeg, OVIS, and FaceParse-Video datasets. \looseness=-1

\section{LLM Usage Statement}
For zero-shot class-aware evaluation and for EntitySAM on FaceParse-Video, GPT-5.1 assigns semantic labels to predicted tracks using EntitySAM's prompt design~\cite{Ye2025EntitySAMSE}. We also evaluate GPT-4o on OVIS to assess sensitivity to the labeler. Full prompts are provided in the supplementary material. LLMs label tracks after segmentation and do not affect mask generation, tracking, or prompt updates. No LLMs or generative AI tools were used in writing or editing the text, producing figures, or writing code.

{\small
\bibliographystyle{ieeenat_fullname}
\bibliography{main}

@String(CVPR= {IEEE Conf. Comput. Vis. Pattern Recog.})

@String(ICCV= {Int. Conf. Comput. Vis.})

@String(ECCV= {Eur. Conf. Comput. Vis.})

@String(AAAI = {AAAI})

@String(CVPR  = {CVPR})

@String(ICCV  = {ICCV})

@String(ECCV  = {ECCV})

@article{Ravi2024SAM2S,
  title={SAM 2: Segment Anything in Images and Videos},
  author={Nikhila Ravi and Valentin Gabeur and Yuan-Ting Hu and Ronghang Hu and Chaitanya K. Ryali and Tengyu Ma and Haitham Khedr and Roman R{\"a}dle and Chlo{\'e} Rolland and Laura Gustafson and Eric Mintun and Junting Pan and Kalyan Vasudev Alwala and Nicolas Carion and Chao-Yuan Wu and Ross B. Girshick and Piotr Doll{\'a}r and Christoph Feichtenhofer},
  journal={ArXiv},
  year={2024},
  volume={abs/2408.00714},
  url={https://api.semanticscholar.org/CorpusID:271601113}
}

@article{Ye2025EntitySAMSE,
  title={EntitySAM: Segment Everything in Video},
  author={Mingqiao Ye and Seoung Wug Oh and Lei Ke and Joon-Young Lee},
  journal={2025 IEEE/CVF Conference on Computer Vision and Pattern Recognition (CVPR)},
  year={2025},
  pages={24234-24243},
  url={https://api.semanticscholar.org/CorpusID:280060263}
}

@InProceedings{Kirillov_2023_ICCV,
    author    = {Kirillov, Alexander and Mintun, Eric and Ravi, Nikhila and Mao, Hanzi and Rolland, Chloe and Gustafson, Laura and Xiao, Tete and Whitehead, Spencer and Berg, Alexander C. and Lo, Wan-Yen and Dollar, Piotr and Girshick, Ross},
    title     = {Segment Anything},
    booktitle = {Proceedings of the IEEE/CVF International Conference on Computer Vision (ICCV)},
    month     = {October},
    year      = {2023},
    pages     = {4015-4026}
}

@inproceedings{Wu2021SeqFormerST,
  title={Seqformer: Sequential transformer for video instance segmentation},
  author={Wu, Junfeng and Jiang, Yi and Bai, Song and Zhang, Wenqing and Bai, Xiang},
  booktitle={European Conference on Computer Vision},
  pages={553--569},
  year={2022},
  organization={Springer}
}

@inproceedings{li2022video,
  title={Video k-net: A simple, strong, and unified baseline for video segmentation},
  author={Li, Xiangtai and Zhang, Wenwei and Pang, Jiangmiao and Chen, Kai and Cheng, Guangliang and Tong, Yunhai and Loy, Chen Change},
  booktitle={Proceedings of the IEEE/CVF Conference on Computer Vision and Pattern Recognition},
  pages={18847--18857},
  year={2022}
}

@inproceedings{wang2021max,
  title={Max-deeplab: End-to-end panoptic segmentation with mask transformers},
  author={Wang, Huiyu and Zhu, Yukun and Adam, Hartwig and Yuille, Alan and Chen, Liang-Chieh},
  booktitle={Proceedings of the IEEE/CVF conference on computer vision and pattern recognition},
  pages={5463--5474},
  year={2021}
}

@article{zhang2023dvis,
  title={DVIS: Decoupled Video Instance Segmentation Framework},
  author={Tao Zhang and Xingye Tian and Yuehua Wu and Shunping Ji and Xuebo Wang and Yuan Zhang and Pengfei Wan},
  journal={2023 IEEE/CVF International Conference on Computer Vision (ICCV)},
  year={2023},
  pages={1282-1291},
  url={https://api.semanticscholar.org/CorpusID:259089082}
}

@article{Kim2022TubeFormerDeepLabVM,
  title={TubeFormer-DeepLab: Video Mask Transformer},
  author={Dahun Kim and Jun Xie and Huiyu Wang and Siyuan Qiao and Qihang Yu and Hong-Seok Kim and Hartwig Adam and In-So Kweon and Liang-Chieh Chen},
  journal={2022 IEEE/CVF Conference on Computer Vision and Pattern Recognition (CVPR)},
  year={2022},
  pages={13904-13914},
  url={https://api.semanticscholar.org/CorpusID:249210105}
}

@inproceedings{VPS,
  title={Video panoptic segmentation},
  author={Kim, Dahun and Woo, Sanghyun and Lee, Joon-Young and Kweon, In So},
  booktitle={Proceedings of the IEEE/CVF conference on computer vision and pattern recognition},
  pages={9859--9868},
  year={2020}
}

@inproceedings{mdqe,
  title={Mdqe: Mining discriminative query embeddings to segment occluded instances on challenging videos},
  author={Li, Minghan and Li, Shuai and Xiang, Wangmeng and Zhang, Lei},
  booktitle={Proceedings of the IEEE/CVF conference on computer vision and pattern recognition},
  pages={10524--10533},
  year={2023}
}

@inproceedings{lee2025lomm,
  title={LOMM: Latest Object Memory Management for Temporally Consistent Video Instance Segmentation},
  author={Lee, Seunghun and Seo, Jiwan and Choi, Minwoo and Han, Kiljoon and Jeong, Jahoon and Durante, Zane and Adeli, Ehsan and Park, Sang Hyun and Im, Sunghoon},
  booktitle={Proceedings of the IEEE/CVF International Conference on Computer Vision},
  pages={13719--13729},
  year={2025}
}

@inproceedings{fang2024unified,
  title={Unified embedding alignment for open-vocabulary video instance segmentation},
  author={Fang, Hao and Wu, Peng and Li, Yawei and Zhang, Xinxin and Lu, Xiankai},
  booktitle={European Conference on Computer Vision},
  pages={225--241},
  year={2024},
  organization={Springer}
}

@article{zhang2025dvis++,
  title={Dvis++: Improved decoupled framework for universal video segmentation},
  author={Zhang, Tao and Tian, Xingye and Zhou, Yikang and Ji, Shunping and Wang, Xuebo and Tao, Xin and Zhang, Yuan and Wan, Pengfei and Wang, Zhongyuan and Wu, Yu},
  journal={IEEE Transactions on Pattern Analysis and Machine Intelligence},
  year={2025},
  publisher={IEEE}
}

@article{huang2022minvis,
  title={Minvis: A minimal video instance segmentation framework without video-based training},
  author={Huang, De-An and Yu, Zhiding and Anandkumar, Anima},
  journal={Advances in Neural Information Processing Systems},
  volume={35},
  pages={31265--31277},
  year={2022}
}

@inproceedings{idol,
  title={In defense of online models for video instance segmentation},
  author={Wu, Junfeng and Liu, Qihao and Jiang, Yi and Bai, Song and Yuille, Alan and Bai, Xiang},
  booktitle={European Conference on Computer Vision},
  pages={588--605},
  year={2022},
  organization={Springer}
}

@inproceedings{cheng2022xmem,
  title={Xmem: Long-term video object segmentation with an atkinson-shiffrin memory model},
  author={Cheng, Ho Kei and Schwing, Alexander G},
  booktitle={European conference on computer vision},
  pages={640--658},
  year={2022},
  organization={Springer}
}

@inproceedings{videnovic2025distractor,
  title={A distractor-aware memory for visual object tracking with sam2},
  author={Videnovic, Jovana and Lukezic, Alan and Kristan, Matej},
  booktitle={Proceedings of the Computer Vision and Pattern Recognition Conference},
  pages={24255--24264},
  year={2025}
}

@inproceedings{ding2025sam2long,
  title={Sam2long: Enhancing sam 2 for long video segmentation with a training-free memory tree},
  author={Ding, Shuangrui and Qian, Rui and Dong, Xiaoyi and Zhang, Pan and Zang, Yuhang and Cao, Yuhang and Guo, Yuwei and Lin, Dahua and Wang, Jiaqi},
  booktitle={Proceedings of the IEEE/CVF International Conference on Computer Vision},
  pages={13614--13624},
  year={2025}
}

@article{yang2024samurai,
  title={Samurai: Adapting segment anything model for zero-shot visual tracking with motion-aware memory},
  author={Yang, Cheng-Yen and Huang, Hsiang-Wei and Chai, Wenhao and Jiang, Zhongyu and Hwang, Jenq-Neng},
  journal={arXiv preprint arXiv:2411.11922},
  year={2024}
}

@article{carion2025sam,
  title={Sam 3: Segment anything with concepts},
  author={Carion, Nicolas and Gustafson, Laura and Hu, Yuan-Ting and Debnath, Shoubhik and Hu, Ronghang and Suris, Didac and Ryali, Chaitanya and Alwala, Kalyan Vasudev and Khedr, Haitham and Huang, Andrew and others},
  journal={arXiv preprint arXiv:2511.16719},
  year={2025}
}

@inproceedings{burst,
  title={Burst: A benchmark for unifying object recognition, segmentation and tracking in video},
  author={Athar, Ali and Luiten, Jonathon and Voigtlaender, Paul and Khurana, Tarasha and Dave, Achal and Leibe, Bastian and Ramanan, Deva},
  booktitle={2023 IEEE/CVF Winter Conference on Applications of Computer Vision (WACV)},
  pages={1674--1683},
  year={2023},
  organization={IEEE}
}

@inproceedings{Cheng2021RethinkingSN,
  title={Rethinking Space-Time Networks with Improved Memory Coverage for Efficient Video Object Segmentation},
  author={Ho Kei Cheng and Yu-Wing Tai and Chi-Keung Tang},
  booktitle={Neural Information Processing Systems},
  year={2021},
  url={https://api.semanticscholar.org/CorpusID:235376958}
}

@inproceedings{Liu2021OpeningUO,
  title={Opening up open world tracking},
  author={Liu, Yang and Zulfikar, Idil Esen and Luiten, Jonathon and Dave, Achal and Ramanan, Deva and Leibe, Bastian and O{\v{s}}ep, Aljo{\v{s}}a and Leal-Taix{\'e}, Laura},
  booktitle={2022 IEEE/CVF Conference on Computer Vision and Pattern Recognition (CVPR)},
  pages={19023--19033},
  year={2022},
  organization={IEEE}
}

@article{Bergmann2019TrackingWB,
  title={Tracking Without Bells and Whistles},
  author={Philipp Bergmann and Tim Meinhardt and Laura Leal-Taix{\'e}},
  journal={2019 IEEE/CVF International Conference on Computer Vision (ICCV)},
  year={2019},
  pages={941-951},
  url={https://api.semanticscholar.org/CorpusID:76665153}
}

@article{Garg2021MaskSA,
  title={Mask Selection and Propagation for Unsupervised Video Object Segmentation},
  author={Shubhika Garg and Vidit Goel},
  journal={2021 IEEE Winter Conference on Applications of Computer Vision (WACV)},
  year={2021},
  pages={1679-1689},
  url={https://api.semanticscholar.org/CorpusID:231837323}
}

@article{cheng2023segmenttrack,
  title={Segment and Track Anything},
  author={Cheng, Yangming and Li, Liulei and Xu, Yuanyou and Li, Xiaodi and Yang, Zongxin and Wang, Wenguan and Yang, Yi},
  journal={arXiv preprint arXiv:2305.06558},
  year={2023}
}

@article{Yang2023TrackAS,
  title={Track Anything: Segment Anything Meets Videos},
  author={Jinyu Yang and Mingqi Gao and Zhe Li and Shanghua Gao and Fang Wang and Fengcai Zheng},
  journal={ArXiv},
  year={2023},
  volume={abs/2304.11968},
  url={https://api.semanticscholar.org/CorpusID:258298171}
}

@inproceedings{lapa,  
  title={A New Dataset and Boundary-Attention Semantic Segmentation for Face Parsing.},  
  author={Liu, Yinglu and Shi, Hailin and Shen, Hao and Si, Yue and Wang, Xiaobo and Mei, Tao},  
  booktitle={AAAI},  
  pages={11637--11644},  
  year={2020}  
}

@inproceedings{CelebAMask-HQ,
  title={MaskGAN: Towards Diverse and Interactive Facial Image Manipulation},
  author={Lee, Cheng-Han and Liu, Ziwei and Wu, Lingyun and Luo, Ping},
  booktitle={IEEE Conference on Computer Vision and Pattern Recognition (CVPR)},
  year={2020}
}

@inproceedings{wood2021fake,
  title={Fake it till you make it: face analysis in the wild using synthetic data alone},
  author={Wood, Erroll and Baltru{\v{s}}aitis, Tadas and Hewitt, Charlie and Dziadzio, Sebastian and Cashman, Thomas J and Shotton, Jamie},
  booktitle={Proceedings of the IEEE/CVF international conference on computer vision},
  pages={3681--3691},
  year={2021}
}

@article{wang2019face,
  title={Face mask extraction in video sequence},
  author={Wang, Yujiang and Luo, Bingnan and Shen, Jie and Pantic, Maja},
  journal={International Journal of Computer Vision},
  volume={127},
  number={6},
  pages={625--641},
  year={2019},
  publisher={Springer}
}

@inproceedings{vipseg,

  title={Large-scale Video Panoptic Segmentation in the Wild: A Benchmark},

  author={Miao, Jiaxu and Wang, Xiaohan and  Wu, Yu and Li, Wei and Zhang, Xu and Wei, Yunchao and Yang, Yi},

  booktitle={Proceedings of the {IEEE} Conference on Computer Vision and Pattern Recognition},

  year={2022}

}

@inproceedings{vspw,
  title={Vspw: A large-scale dataset for video scene parsing in the wild},
  author={Miao, Jiaxu and Wei, Yunchao and Wu, Yu and Liang, Chen and Li, Guangrui and Yang, Yi},
  booktitle={Proceedings of the IEEE/CVF Conference on Computer Vision and Pattern Recognition},
  pages={4133--4143},
  year={2021}
}

@inproceedings{lee2025cavis,
  title={CAVIS: Context-Aware Video Instance Segmentation},
  author={Lee, Seunghun and Seo, Jiwan and Han, Kiljoon and Choi, Minwoo and Im, Sunghoon},
  booktitle={Proceedings of the IEEE/CVF International Conference on Computer Vision},
  pages={4507--4517},
  year={2025}
}

@inproceedings{radio,
  title={{AM-RADIO}: Agglomerative Vision Foundation Model Reduce All Domains Into One},
  author={Ranzinger, Mike and Heinrich, Greg and Kautz, Jan and Molchanov, Pavlo},
  booktitle={Proceedings of the IEEE/CVF Conference on Computer Vision and Pattern Recognition},
  pages={12490--12500},
  year={2024}
}

@inproceedings{eomt,
  author    = {Kerssies, Tommie and Cavagnero, Niccol\`{o} and Hermans, Alexander and Norouzi, Narges and Averta, Giuseppe and Leibe, Bastian and Dubbelman, Gijs and {de Geus}, Daan},
  title     = {{Your ViT is Secretly an Image Segmentation Model}},
  booktitle = {Proceedings of the IEEE/CVF Conference on Computer Vision and Pattern Recognition (CVPR)},
  year      = {2025},
}

@inproceedings{yu2023fcclip,
  title     = {Convolutions Die Hard: Open-Vocabulary Segmentation with Single Frozen Convolutional CLIP},
  author    = {Yu, Qihang and He, Ju and Deng, Xueqing and Shen, Xiaohui and Chen, Liang-Chieh},
  booktitle = {Advances in Neural Information Processing Systems},
  volume    = {36},
  year      = {2023},
  url       = {https://proceedings.neurips.cc/paper_files/paper/2023/hash/661caac7729aa7d8c6b8ac0d39ccbc6a-Abstract-Conference.html}
}

@inproceedings{le2012interactive,
  title={Interactive facial feature localization},
  author={Le, Vuong and Brandt, Jonathan and Lin, Zhe and Bourdev, Lubomir and Huang, Thomas S},
  booktitle={European conference on computer vision},
  pages={679--692},
  year={2012},
  organization={Springer}
}

@inproceedings{vos,
  title={Youtube-vos: Sequence-to-sequence video object segmentation},
  author={Xu, Ning and Yang, Linjie and Fan, Yuchen and Yang, Jianchao and Yue, Dingcheng and Liang, Yuchen and Price, Brian and Cohen, Scott and Huang, Thomas},
  booktitle={Proceedings of the European conference on computer vision (ECCV)},
  pages={585--601},
  year={2018}
}

@article{zhang2021shuffle,
  title={Shuffle Transformer with Feature Alignment for Video Face Parsing},
  author={Zhang, Rui and Han, Yang and Huang, Zilong and Cheng, Pei and Luo, Guozhong and Yu, Gang and Fu, Bin},
  journal={arXiv preprint arXiv:2106.08650},
  year={2021}
}

@inproceedings{chen2025solve,
  title={Solve: Synergy of language-vision and end-to-end networks for autonomous driving},
  author={Chen, Xuesong and Huang, Linjiang and Ma, Tao and Fang, Rongyao and Shi, Shaoshuai and Li, Hongsheng},
  booktitle={Proceedings of the Computer Vision and Pattern Recognition Conference},
  pages={12068--12077},
  year={2025}
}

@inproceedings{li2025object,
  title={Object-centric prompt-driven vision-language-action model for robotic manipulation},
  author={Li, Xiaoqi and Xu, Jingyun and Zhang, Mingxu and Liu, Jiaming and Shen, Yan and Ponomarenko, Iaroslav and Xu, Jiahui and Heng, Liang and Huang, Siyuan and Zhang, Shanghang and others},
  booktitle={Proceedings of the IEEE/CVF Conference on Computer Vision and Pattern Recognition},
  pages={27638--27648},
  year={2025}
}

@inproceedings{wang2026detectorinthelooptrackingactivememory,
  title={Detector-in-the-Loop Tracking: Active Memory Rectification for Stable Glottic Opening Localization},
  author={Wang, Huayu and Alattar, Bahaa and Yang, Cheng-Yen and Huang, Hsiang-Wei and Kim, Jung Heon and Shapiro, Linda and White, Nathan J and Hwang, Jenq-Neng},
  booktitle={Medical Imaging with Deep Learning},
  year={2026}
}

@inproceedings{kim2026bootstrapping,
  title={Bootstrapping Video Semantic Segmentation Model via Distillation-assisted Test-Time Adaptation},
  author={Kim, Jihun and Kwon, Hoyong and Kweon, Hyeokjun and Yoon, Kuk-Jin},
  booktitle={Proceedings of the IEEE/CVF Conference on Computer Vision and Pattern Recognition},
  pages={10766--10777},
  year={2026}
}

@inproceedings{cheng2024putting,
  title={Putting the object back into video object segmentation},
  author={Cheng, Ho Kei and Oh, Seoung Wug and Price, Brian and Lee, Joon-Young and Schwing, Alexander},
  booktitle={Proceedings of the IEEE/CVF Conference on Computer Vision and Pattern Recognition},
  pages={3151--3161},
  year={2024}
}

@inproceedings{deva,
  title={Tracking anything with decoupled video segmentation},
  author={Cheng, Ho Kei and Oh, Seoung Wug and Price, Brian and Schwing, Alexander and Lee, Joon-Young},
  booktitle={Proceedings of the IEEE/CVF International Conference on Computer Vision},
  pages={1316--1326},
  year={2023}
}

@article{su2026toward,
  title   = {Toward Open-World Video Segmentation over Long Horizons},
  author  = {Su, Qing and Li, Kaiyang and Zhuang, Yuan and Miao, Fei and Ji, Shihao},
  journal = {arXiv preprint arXiv:2606.15632},
  year    = {2026}
}

@article{holmberg2026selective,
  title   = {Selective Mask Propagation for Multi-Object Tracking},
  author  = {Holmberg, Alexander},
  journal = {arXiv preprint arXiv:2606.13033},
  year    = {2026}
}

@article{zhu2026generalizing,
  title   = {Generalizing Universal Image Segmentation to Online Video Segmentation via a Bridging Matcher},
  author  = {Zhu, Xingliang and Yu, Weiwei and Dong, Xiaoyu and Kong, Bin},
  journal = {IEEE Signal Processing Letters},
  volume  = {33},
  pages   = {3541--3545},
  year    = {2026},
  doi     = {10.1109/LSP.2026.3725977}
}

@article{heo2025autoregressive,
  title   = {Autoregressive Universal Video Segmentation Model},
  author  = {Heo, Miran and Hwang, Sukjun and Chen, Min-Hung and Wang, Yu-Chiang Frank and Gu, Albert and Kim, Seon Joo and Hachiuma, Ryo},
  journal = {arXiv preprint arXiv:2508.19242},
  year    = {2025}
}

@article{rocky2026towards,
  title   = {Towards Automatic Video Annotation with {ASH}: Zero-Shot Open-Vocabulary Multi-Object Tracking and Segmentation},
  author  = {Rocky, Arash and Wu, Q. M. Jonathan},
  journal = {arXiv preprint arXiv:2610.01022},
  year    = {2026}
}

@inproceedings{xu2022reliable,
 title={Reliable propagation-correction modulation for video object segmentation},
 author={Xu, Xiaohao and Wang, Jinglu and Li, Xiao and Lu, Yan},
 booktitle={Proceedings of the AAAI Conference on Artificial Intelligence},
 volume={36},
 number={3},
 pages={2946--2954},
 year={2022}
}

@article{ovis,
  title={Occluded video instance segmentation: A benchmark},
  author={Qi, Jiyang and Gao, Yan and Hu, Yao and Wang, Xinggang and Liu, Xiaoyu and Bai, Xiang and Belongie, Serge and Yuille, Alan and Torr, Philip HS and Bai, Song},
  journal={International Journal of Computer Vision},
  volume={130},
  number={8},
  pages={2022--2039},
  year={2022},
  publisher={Springer}
}

@inproceedings{yang2026live,
  author       = {Xinyu Yang and
                  Haozheng Yu and
                  Yihong Sun and
                  Bharath Hariharan and
                  Jennifer J. Sun},
  title        = {Live Interactive Training for Video Segmentation},
  booktitle    = {{IEEE/CVF} Conference on Computer Vision and Pattern Recognition,
                  {CVPR} 2026, Denver, CO, USA, June 3-7, 2026},
  pages        = {39827--39837},
  publisher    = {Computer Vision Foundation},
  year         = {2026},
  url          = {https://openaccess.thecvf.com/content/CVPR2026/html/Yang\_Live\_Interactive\_Training\_for\_Video\_Segmentation\_CVPR\_2026\_paper.html},
  bibsource    = {dblp computer science bibliography, https://dblp.org}
}

@inproceedings{norouzi2026videomt,
  author       = {Narges Norouzi and
                  Idil Esen Zulfikar and
                  Niccol{\`{o}} Cavagnero and
                  Tommie Kerssies and
                  Bastian Leibe and
                  Gijs Dubbelman and
                  Daan de Geus},
  title        = {VidEoMT: Your ViT is Secretly Also a Video Segmentation Model},
  booktitle    = {{IEEE/CVF} Conference on Computer Vision and Pattern Recognition,
                  {CVPR} 2026, Denver, CO, USA, June 3-7, 2026},
  pages        = {35177--35186},
  publisher    = {Computer Vision Foundation},
  year         = {2026},
  url          = {https://openaccess.thecvf.com/content/CVPR2026/html/Norouzi\_VidEoMT\_Your\_ViT\_is\_Secretly\_Also\_a\_Video\_Segmentation\_Model\_CVPR\_2026\_paper.html},
  bibsource    = {dblp computer science bibliography, https://dblp.org}
}

@article{ma2025medsam2,
    title={MedSAM2: Segment Anything in 3D Medical Images and Videos},
    author={Ma, Jun and Yang, Zongxin and Kim, Sumin and Chen, Bihui and Baharoon, Mohammed and Fallahpour, Adibvafa and Asakereh, Reza and Lyu, Hongwei and Wang, Bo},
    journal={arXiv preprint arXiv:2504.03600},
    year={2025}
}

@software{cycles2011,
  author   = {{Blender Foundation}},
  title    = {Blender Cycles Render Engine},
  year     = {2011},
  url      = {https://www.cycles-renderer.org/},
  note     = {Version 5.0}
}

@inproceedings{jiang2026sam2mot,
  title     = {{SAM2MOT}: A Novel Paradigm of Multi-Object Tracking by Segmentation},
  author    = {Jiang, Junjie and Wang, Zelin and Zhao, Manqi and Li, Yin and Jiang, DongSheng},
  booktitle = {Proceedings of the AAAI Conference on Artificial Intelligence},
  volume    = {40},
  number    = {7},
  pages     = {5388--5396},
  year      = {2026},
  doi       = {10.1609/aaai.v40i7.37455}
}

@article{samidare,
  title   = {{SAMIDARE}: Advanced Tracking-by-Segmentation for Dense Scenarios},
  author  = {Hirano, Shozaburo and Ukita, Norimichi},
  journal = {arXiv preprint arXiv:2604.22162},
  year    = {2026}
}

@article{matthews2004template,
  author  = {Matthews, Iain and Ishikawa, Takahiro and Baker, Simon},
  title   = {The Template Update Problem},
  journal = {IEEE Transactions on Pattern Analysis and Machine Intelligence},
  volume  = {26}, number = {6}, pages = {810--815}, year = {2004}}

@inproceedings{astrom2002riemann,
  author    = {{\AA}str{\"o}m, Karl Johan and Bernhardsson, Bo},
  title     = {Comparison of {Riemann} and {Lebesgue} Sampling for First Order Stochastic Systems},
  booktitle = {IEEE Conference on Decision and Control},
  volume    = {2}, pages = {2011--2016}, year = {2002}}

@article{lin2021roi,
  title   = {RoI Tanh-polar Transformer Network for Face Parsing in the Wild},
  author  = {Lin, Yiming and Shen, Jie and Wang, Yujiang and Pantic, Maja},
  journal = {Image and Vision Computing},
  year    = {2021}
}

@article{kvanchiani2023easyportrait,
  title   = {{EasyPortrait} -- Face Parsing and Portrait Segmentation Dataset},
  author  = {Kvanchiani, Karina and Petrova, Elizaveta and Efremyan, Karen and Sautin, Alexander and Kapitanov, Alexander},
  journal = {arXiv preprint arXiv:2304.13509},
  year    = {2023}
}

@inproceedings{tao,
  title     = {{TAO}: A Large-Scale Benchmark for Tracking Any Object},
  author    = {Dave, Achal and Khurana, Tarasha and Tokmakov, Pavel and Schmid, Cordelia and Ramanan, Deva},
  booktitle = {European Conference on Computer Vision (ECCV)},
  year      = {2020}
}
}

\clearpage
\maketitlesupplementary
\appendix

\setcounter{section}{0}
\renewcommand{\thesection}{\Alph{section}}
\setcounter{figure}{0}
\renewcommand{\thefigure}{S\arabic{figure}}

\setcounter{table}{0}
\renewcommand{\thetable}{S\arabic{table}}
\setcounter{equation}{0}
\renewcommand{\theequation}{S\arabic{equation}}

\section{Introduction}
This supplementary material provides the following.
Sec.~\ref{sec:supp_novelty} compares \name{} with SAM2MOT and SAM~3. Sec.~\ref{sec:supp_intuitions} discusses the design rationale behind failure-aware prompting. Sec.~\ref{sec:supp_interventions} analyzes when and how \name{} intervenes compared with periodic prompting. Sec.~\ref{sec:add_quant_res} reports results on BURST and VSPW, along with an efficiency and runtime comparison. Sec.~\ref{sec:supp_overlap_iou} analyzes coverage and IoU for proposal validation. Sec.~\ref{sec:supp_sensitivity} examines the sensitivity to the main hyperparameters. Sec.~\ref{sec:add_qual_res} shows additional qualitative results and proposal-validation examples. Sec.~\ref{sec:supp_synth} describes the FaceParse-Video dataset. Secs.~\ref{sec:impl_details}-\ref{sec:track_label} provide implementation details, a mask-fusion comparison, limitations, and the track-labeling procedure for the zero-shot setting.

\section{Relation to SAM2MOT and SAM~3}
\label{sec:supp_novelty}
SAM2MOT~\cite{jiang2026sam2mot} is a multi-object tracker that prompts SAM~2 with detection boxes. It is meant for box tracking, not for segmentation. It starts a track from a detection box that existing tracks do not cover, and re-prompts a track only while its SAM~2 score lies in a fixed band. To compare only the update rules, we run SAM2MOT's rules with our proposals, propagator, and consistency-based proposal validation (see Table~\ref{tab:supp_sam2mot}). Even with our proposal validation, SAM2MOT underperforms \name{} on both datasets, by 1.1 VEQ on VIPEntitySeg and 10.1 VEQ on FaceParse-Video.
Its fixed band fails to correct low-scoring tracks;
on FaceParse-Video, this covers 36\% of track-frames, and recall drops from 74.3 to 56.9.

SAM~3~\cite{carion2025sam} segments objects from concept prompts, e.g., noun phrases, and tracks them with its own policy. When prompted with the 133 COCO class names on VIPEntitySeg, it reaches 39.4 VEQ. To isolate the update policy, \name{} in Table~\ref{tab:supp_sam3} uses SAM~3's per-frame detections for the same class names as proposals and SAM~3 as the propagator, so the two methods differ only in how they start and update tracks. \name{} reaches 49.7 VEQ, a gain of 10.3. Most of the gain comes from VEQ$^{\mathrm{RQ}}$, which rises from 46.3 to 59.3, while VEQ$^{\mathrm{SQ}}$ stays close, and STQ improves from 36.0 to 41.1. SAM~3 segments each object well, but its text-prompted tracking cannot maintain consistent tracks over a large vocabulary with many entities per frame. Moreover, specializing SAM~3 to a new domain requires fine-tuning a large model, whereas \name{} only needs an image segmenter trained on images.

\begin{table}[t]
\caption{\small SAM2MOT's update rules and \name{} in the same pipelines: VIPEntitySeg with EoMT-B and SAM~2.1 ViT-S, FaceParse-Video with C-RADIOv3-B and SAM~2.1 ViT-S. Both rows use our proposal validation.}
\label{tab:supp_sam2mot}
\centering
\scriptsize
\setlength{\tabcolsep}{3pt}
\begin{tabular}{@{}lcccccc@{}}
\toprule
& \multicolumn{3}{c}{VIPEntitySeg} & \multicolumn{3}{c}{FaceParse-Video} \\
\cmidrule(lr){2-4}\cmidrule(l){5-7}
Method & VEQ & VEQ$_{\text{SQ}}$ & VEQ$_{\text{RQ}}$ & VEQ & Prec. & Rec. \\
\midrule
SAM2MOT~\cite{jiang2026sam2mot} & 52.8 & 83.5 & 63.3 & 56.3 & 72.4 & 56.9 \\
\name{} & \textbf{53.9} & \textbf{84.1} & \textbf{64.1} & \textbf{66.4} & \textbf{81.1} & \textbf{74.3} \\
\bottomrule
\end{tabular}
\end{table}

\begin{table}[t]
\caption{\small SAM~3 alone and \name{} with SAM~3 detections as proposals and SAM~3 as the propagator, on VIPEntitySeg.}
\label{tab:supp_sam3}
\centering
\scriptsize
\setlength{\tabcolsep}{4pt}
\begin{tabular}{@{}lcccc@{}}
\toprule
Method & VEQ & VEQ$_{\text{SQ}}$ & VEQ$_{\text{RQ}}$ & STQ \\
\midrule
SAM~3.1~\cite{carion2025sam} & 39.4 & \textbf{85.1} & 46.3 & 36.0 \\
\name{} (SAM~3 proposals) & \textbf{49.7} & 83.8 & \textbf{59.3} & \textbf{41.1} \\
\bottomrule
\end{tabular}
\end{table}

\section{Design Rationale}
\label{sec:supp_intuitions}

\noindent\textbf{Occlusion Score as a Failure Cue.} SAM~2 propagates a track by matching the current frame against the track's features stored in memory. Because attention weights sum to one, attention must assign its full weight to some memory tokens even when the target is hidden. Its weight goes to the most similar tokens, usually the occluder or a nearby object of the same kind, and the mask can follow them. SAM~2 is trained for this case. Its occlusion head predicts whether the target is present in the current frame~\cite{Ravi2024SAM2S}, and when this logit drops below zero, SAM~2 suppresses the mask and writes a learned no-object embedding into memory. Thus, the occlusion score is the model's own estimate of whether the frame still holds reliable evidence for the target. By labeling every logged check against the ground truth, with a track counted as drifted when its target is present but its mask has IoU below 0.5, the occlusion score separates drifted from healthy tracks with an AUC of 0.96 on FaceParse-Video and 0.86 on VIPEntitySeg. We compare it with two other per-frame confidence signals of SAM~2. Predicted mask IoU is the decoder's estimate of the IoU between its output mask and the target. Mask stability is the area of the mask at logit threshold $+1$ divided by its area at $-1$, as in SAM's stability score~\cite{Kirillov_2023_ICCV}. The occlusion score is on par with predicted mask IoU (0.96 and 0.85) and above mask stability (0.89 and 0.80).

\noindent\textbf{Error Accumulation in Memory.}
Each propagated mask is written back into memory and conditions later frames, so one corrupted mask becomes evidence for the next. Tracking calls this the template update problem~\cite{matthews2004template}. Updating the template on every frame accumulates small errors into drift, while never updating it fails under appearance change. A common remedy is to update conditionally, accepting the model's own output only while it is reliable. \name{} applies this to SAM~2's memory. When a low occlusion score marks a track's mask as unreliable, \name{} resets that track's memory and re-prompts it with the matching proposal, so the corrupted masks no longer condition later frames.

\noindent\textbf{Event-Triggered vs. Periodic Updates.}
For simple stochastic systems, sampling when the signal changes (Lebesgue sampling) performs better than sampling at fixed times (Riemann sampling) at the same average rate~\cite{astrom2002riemann}. \name{} applies this principle to video, re-prompting on degradation and gap events rather than on a clock. In Table~\ref{tab:supp_budget}, it outperforms every periodic interval at a similar or smaller update budget (see Sec.~\ref{sec:supp_when}).

\section{When and How \name{} Intervenes}
\label{sec:supp_interventions}

We analyze how often and in what form \name{} intervenes, compared with
periodic prompting. Within each dataset, all policies share the same image
segmenter, SAM~2 propagator, consistency-based proposal validation, and
validated first-frame initialization. Thus, only their update policy differs.
We measure the intervention budget as the number of new tracks plus refreshed tracks per 100 ground-truth object-frames, where each annotated object counts once in every frame in which it is visible, so budgets are comparable across videos of different lengths and object counts. For a fair comparison across
datasets, \name{} uses a common threshold $\tau_o{=}4$ on both, which is also
the main-paper setting for VIPEntitySeg. The effect of $\tau_o$, including the
main-paper FaceParse-Video setting, is analyzed in Sec.~\ref{sec:supp_tau}. \looseness=-1

\begin{table}[t]
\caption{\small
Accuracy versus intervention budget, using the same image segmenter,
SAM~2 propagator, proposal validation, and first-frame initialization
within each dataset. No update propagates the first-frame tracks without
further prompts. Periodic Fusion + SAM check updates at fixed intervals
with our consistency-based proposal validation. \name{} uses
$\tau_o{=}4$ on both datasets. Upd. denotes new and refreshed tracks per
100 ground-truth object-frames.
The best periodic interval is underlined.}

\centering
\scriptsize
\setlength{\tabcolsep}{1.5pt}
\renewcommand{\arraystretch}{1.08}

\begin{tabular*}{\columnwidth}{@{\extracolsep{\fill}}ll*{4}{c}@{}}
\toprule
\multirow{2}{*}{Method}
& \multirow{2}{*}{Interval}
& \multicolumn{2}{c}{VIPEntitySeg}
& \multicolumn{2}{c}{FaceParse-Video} \\
\cmidrule(lr){3-4}\cmidrule(lr){5-6}
& & VEQ & Upd. & VEQ & Upd. \\

\midrule

No update & -- & 53.5 & 0 & 49.2 & 0 \\

\midrule

\multirow{6}{*}{\shortstack[l]{Periodic Fusion\\+ SAM check}}
& 30 frames & 53.8 & 0.45 & 50.9 & 1.07 \\
& 20 frames & 54.0 & 1.15 & 52.4 & 1.97 \\
& 10 frames & \underline{54.4} & 3.62 & 53.5 & 3.93 \\
& 5 frames & 53.9 & 8.01 & \underline{53.8} & 8.70 \\
& 3 frames & 53.0 & 14.30 & 53.5 & 14.43 \\
& Every frame & 48.1 & 45.28 & 50.7 & 45.15 \\

\midrule

\textbf{\name{}} (ours) & Adaptive
& \textbf{56.1} & 2.04 & \textbf{55.1} & 9.86 \\

\bottomrule
\end{tabular*}
\label{tab:supp_budget}
\end{table}

\subsection{Intervening When Needed}
\label{sec:supp_when}

Table~\ref{tab:supp_budget} sweeps the update interval of periodic prompting
from every frame to every 30 frames. Periodic prompting peaks at an
intermediate interval (10 frames on VIPEntitySeg, 5 frames on
FaceParse-Video). More frequent updates reduce accuracy, while longer
intervals approach the no-update baseline. No interval reaches \name{} on
either dataset. On VIPEntitySeg, the best periodic policy obtains 54.4 VEQ with
3.62 updates per 100 object-frames, whereas \name{} attains 56.1 VEQ with 2.04 updates, 
i.e., higher accuracy with 44\% fewer updates. On FaceParse-Video,
\name{} attains 55.1 VEQ with 9.86 updates, outperforming both neighboring
periodic budgets: 5 frames (53.8 VEQ, 8.70 updates) and 3 frames (53.5 VEQ,
14.43 updates). \name{} concentrates interventions around failure cues rather 
than spreading its budget evenly over time.

\begin{table}[t]
\caption{\small
Intervention type per 100 ground-truth object-frames, using the same setup
as Table~\ref{tab:supp_budget}. Inj. denotes new tracks started (gap events
for \name{}), and Ref. denotes existing tracks refreshed (degradation events
for \name{}).}

\centering
\scriptsize
\setlength{\tabcolsep}{1.5pt}
\renewcommand{\arraystretch}{1.08}

\begin{tabular*}{\columnwidth}{@{\extracolsep{\fill}}ll*{4}{c}@{}}
\toprule
\multirow{2}{*}{Method}
& \multirow{2}{*}{Interval}
& \multicolumn{2}{c}{VIPEntitySeg}
& \multicolumn{2}{c}{FaceParse-Video} \\
\cmidrule(lr){3-4}\cmidrule(lr){5-6}
& & Inj. & Ref. & Inj. & Ref. \\

\midrule

\multirow{2}{*}{\shortstack[l]{Periodic Fusion\\+ SAM check}}
& 10 frames & 0.67 & 2.95 & 1.18 & 2.75 \\
& 5 frames & 1.04 & 6.97 & 2.13 & 6.57 \\

\midrule

\textbf{\name{}} (ours) & Adaptive
& 1.14 & 0.90 & 0.47 & 9.40 \\

\bottomrule
\end{tabular*}
\label{tab:supp_type}
\end{table}

\subsection{Failure-Aware Intervention}
\label{sec:supp_how}

Table~\ref{tab:supp_type} shows how often and how \name{} intervenes. A fixed interval intervenes in roughly the same way on both datasets, mostly by refreshing tracks. In contrast, using the same threshold on both datasets and a similar or smaller budget, \name{} starts more new tracks and refreshes less on VIPEntitySeg, where entities enter mid-video, and does the opposite on FaceParse-Video, where large pose changes degrade propagation. It thus adapts to the dominant failure of each dataset. This analysis agrees with the component ablation in the main paper, where prompt injection contributes most on VIPEntitySeg and prompt correction on FaceParse-Video. \looseness=-1

\begin{table}[t]
\caption{\small
Update policies on 300-VW with the ground truth as the image segmenter, so
every proposal is correct, and the policies differ only in when and how they
use them. Updates denote masks taken from the segmenter per 100 ground-truth
object-frames.}

\centering
\scriptsize
\setlength{\tabcolsep}{1.5pt}
\renewcommand{\arraystretch}{1.08}

\begin{tabular*}{\columnwidth}{@{\extracolsep{\fill}}llcccc@{}}
\toprule
Method & Interval & Updates & mIoU & Fine mIoU & mVC$_{16}$ \\
\midrule
DEVA & 5 frames & 20.0 & 75.5 & 64.2 & 94.4 \\
DEVA & Every frame & 100.0 & 83.3 & 75.9 & 95.9 \\
\midrule
\textbf{\name{}} (ours) & Adaptive & 82.9 & \textbf{97.4} & \textbf{97.3} & \textbf{98.8} \\
\bottomrule
\end{tabular*}
\label{tab:supp_300vw}
\end{table}

\paragraph{Failure-aware Prompting with Perfect Proposals.}
To isolate the update policy, Table~\ref{tab:supp_300vw} uses the ground truth as the image segmenter, so every proposal is correct, and DEVA uses the same SAM~2.1 ViT-S propagator as \name{}. Prompting DEVA on every frame instead of every 5 frames raises mIoU from 75.5 to 83.3, which is still far below \name{}. With 17\% fewer updates, \name{} gets 97.4 mIoU (+14.1), 97.3 fine mIoU (+21.4), and 98.8 mVC$_{16}$ (+2.9). More prompts alone do not close the gap. What matters is when and how they are used. \name{} leaves a track alone when SAM~2 is confident and updates the mask only when it degrades.
On the other hand, DEVA merges every detection into its existing tracks and accumulates duplicates, up to 20 segments per frame for only 5 classes.

\section{Additional Results}
\label{sec:add_quant_res}

\subsection{BURST Dataset.}
BURST~\cite{burst} extends TAO~\cite{tao} with pixel-accurate masks for long videos from seven sources and a long-tailed class vocabulary. We evaluate on the open-world task, which scores tracks without class labels, separately for common (COCO) and uncommon classes. For a fair comparison with DEVA~\cite{deva}, \name{} uses DEVA's released Mask2Former detections as proposals, and DEVA's frame set (every third frame plus all annotated frames).

Table~\ref{tab:burst} summarizes the results. \name{} improves OWTA over the best DEVA mode by 4.3 overall and 13.1 on uncommon classes. Most gains come from association, with AssA up 7.2 overall and 17.7 on uncommon classes, while DetRe on common classes is similar. \name{} also outperforms DEVA with open-world EntitySeg proposals on uncommon classes (55.4 vs.\ 50.5 OWTA).

\begin{table}[t]
\centering
\scriptsize
\caption{Open-world results on BURST val. All methods use the Mask2Former image segmenter. DEVA (on) and DEVA (semi) are its online and semi-online modes. Baseline numbers are as reported by DEVA~\cite{deva}.}
\setlength{\tabcolsep}{2.5pt}
\begin{tabular}{lccccccccc}
\toprule
& \multicolumn{3}{c}{OWTA} & \multicolumn{3}{c}{DetRe} & \multicolumn{3}{c}{AssA} \\
\cmidrule(lr){2-4}\cmidrule(lr){5-7}\cmidrule(lr){8-10}
Method & All & Com. & Unc. & All & Com. & Unc. & All & Com. & Unc. \\
\midrule
Box tracker~\cite{burst} & 60.9 & 66.9 & 24.0 & 66.9 & 78.7 & 20.1 & 55.8 & 57.1 & 30.5 \\
STCN~\cite{burst}        & 64.6 & 71.0 & 25.0 & 67.0 & 78.8 & 20.0 & 62.6 & 64.1 & 33.3 \\
DEVA (on)~\cite{deva}    & 69.5 & 74.6 & 42.3 & 72.1 & 80.2 & 39.8 & 67.5 & 69.9 & 46.4 \\
DEVA (semi)~\cite{deva}  & 69.9 & 75.2 & 41.5 & 71.8 & \textbf{80.3} & 37.9 & 68.5 & 70.7 & 46.8 \\
\name{}                  & \textbf{74.2} & \textbf{78.2} & \textbf{55.4} & \textbf{73.0} & 79.6 & \textbf{48.2} & \textbf{75.7} & \textbf{77.1} & \textbf{64.5} \\
\bottomrule
\end{tabular}
\label{tab:burst}
\end{table}

\subsection{VSPW Dataset.} VSPW is a large-scale benchmark for video semantic segmentation, covering diverse in-the-wild scenes and object categories~\cite{vspw}. 
Table~\ref{tab:vspw} summarizes the results. We evaluate in the zero-shot setting using EoMT as the image segmenter, followed by LLM-based semantic classification and class merging. While EntitySAM achieves slightly better long-term temporal consistency due to video-level training, \name{} performs better on shorter temporal windows and achieves higher mIoU.

\begin{table}[t]
\caption{\small Zero-shot semantic segmentation on COCO $\rightarrow$ VSPW.} 
\centering
\scriptsize
\setlength{\tabcolsep}{1.5pt}
\begin{tabular}{llccc}
\toprule
\multirow{2}{*}{Method} & \multirow{2}{*}{Backbone}
& \multicolumn{3}{c}{VSPW} \\
\cmidrule(lr){3-5}
& & $m\mathrm{VC}_{8}$ & $m\mathrm{VC}_{16}$ & $m\mathrm{IoU}$ \\
\midrule
FC-CLIP \cite{yu2023fcclip} & ResNet-50   & 84.9 & 82.7 & 24.3 \\
OV-DVIS++ \cite{zhang2025dvis++} & ResNet-50   & 92.4 & 91.3 & 28.4 \\
EntitySAM \cite{Ye2025EntitySAMSE}     & ViT-S       & 94.0 & \textbf{93.0} & 34.6 \\
\midrule
\textbf{\name{}} (ours)                        & ViT-S       & \textbf{94.4} & 92.3 & \textbf{35.6} \\
\bottomrule
\end{tabular}%
\label{tab:vspw}
\end{table}

\begin{table}[h]
\centering
\scriptsize
\caption{Efficiency comparison on FaceParse-Video.}
\vspace{-0.03in}
\begin{tabular}{lcccc}
\toprule
Method & FPS $\uparrow$ & GPU Mem. & mIoU $\uparrow$ & Training Resources \\
\midrule
EntitySAM \cite{Ye2025EntitySAMSE} & \textbf{1.8} & 24.4 GB & 23.8 & $4\times$80GB GPUs \\
\name{} & 1.2 & \textbf{5.1 GB} & \textbf{76.2} & 1 GPU ($\sim$2 GB) \\
\bottomrule
\end{tabular}

\vspace{-0.08in}
\label{tab:runtime}
\end{table}

\subsection{Efficiency and Runtime.}
\label{sec:runtime}

Table~\ref{tab:runtime} summarizes the runtime and memory comparison on FaceParse-Video under the ViT-S setting on a single H100 GPU. On average, SAM~2 propagation takes 506.6~ms per frame, RADIO image segmentation takes 27.1~ms, SAM proposal validation takes 79.5~ms, gap detection and prompt injection take 188.3~ms, and prompt correction takes 8.0~ms, yielding 1.2 FPS with 5.1~GB average peak GPU memory. Propagation thus dominates the runtime, while the event-driven components add moderate overhead. Note that EntitySAM runs at 1.8 FPS but needs 24.4~GB of GPU memory and $4\times$80GB GPUs for training, and its accuracy is substantially lower. \name{} only trains a lightweight segmentation head on a single GPU (2GB), offering a favorable accuracy-efficiency tradeoff. \looseness=-1

\section{Coverage Ratio vs.\ IoU for Validation}
\label{sec:supp_overlap_iou}

We use coverage rather than IoU because tracks are initialized from the original proposal, not SAM's reference mask. IoU penalizes the parts of the reference mask that extend beyond the proposal, although these never enter the output. For example, if the reference mask contains the whole proposal but is twice its size, coverage is 1 but IoU is only 0.5. An IoU test would reject this consistent proposal, and such rejections lower recall. Coverage accepts it and still rejects proposals that the reference mask covers only partly.

Table~\ref{tab:supp_overlap_iou} shows that replacing coverage with IoU lowers STQ by 1.5 points for both backbones and reduces RQ, despite slightly higher SQ. VEQ differences are not statistically significant (paired bootstrap 95\% confidence intervals over 343 videos include zero).

\begin{table}[h]
\caption{\small Consistency-based proposal validation with the coverage ratio $r$ (ours) or IoU at the same thresholds on VIPEntitySeg.}
\label{tab:supp_overlap_iou}
\centering
\scriptsize
\setlength{\tabcolsep}{4pt}
\begin{tabular}{@{}llcccc@{}}
\toprule
Proposals & Validation & VEQ & SQ & RQ & STQ \\
\midrule
\multirow{2}{*}{EoMT-B} & $r$ (ours) & 53.9 & 84.1 & 64.1 & 45.3 \\
                        & IoU        & 53.6 & 84.7 & 63.3 & 43.8 \\
\midrule
\multirow{2}{*}{EoMT-L} & $r$ (ours) & 56.1 & 84.8 & 66.2 & 48.2 \\
                        & IoU        & 56.3 & 85.3 & 66.1 & 46.7 \\
\bottomrule
\end{tabular}
\end{table}

\section{Sensitivity Analysis}
\label{sec:supp_sensitivity}
We vary one hyperparameter of \name{} at a time and keep all other settings fixed.

\noindent\textbf{Occlusion Threshold.}
\label{sec:supp_tau}
Table~\ref{tab:supp_tau} reports VEQ for $\tau_o \in \{4, 6, 8, 10\}$. Since $\tau_o$ only controls refreshes, its effect depends on how frequently propagation degrades in a dataset. On VIPEntitySeg, degradation is infrequent, so VEQ varies by only 1.1 points, and the additional refreshes at higher thresholds reduce it slightly. On FaceParse-Video, rapid pose changes and self-occlusions frequently degrade propagation, so more frequent refreshes raise VEQ from 55.1 to 66.4. Despite this variation, \name{} outperforms the best periodic policy (53.8 VEQ) both on average over $\tau_o$ (61.0) and at its worst $\tau_o$ (55.1).

\noindent\textbf{Gap and Proposal Validation Thresholds.}
\label{sec:supp_thresholds}
Table~\ref{tab:supp_sensitivity} shows that \name{} remains largely stable across the tested thresholds and when using multiple prompt points, while single-point prompting reduces performance.

\begin{table}[t]
\caption{\small
Sensitivity of \name{} to the occlusion threshold $\tau_o$, using the same
image segmenter, SAM~2 propagator, and proposal validation as
Table~\ref{tab:supp_budget}. For reference, we report the best periodic
policy on each dataset (Periodic Fusion + SAM check, every 10 frames on
VIPEntitySeg and every 5 frames on FaceParse-Video).}

\centering
\scriptsize
\setlength{\tabcolsep}{1.5pt}
\renewcommand{\arraystretch}{1.08}

\begin{tabular*}{\columnwidth}{@{\extracolsep{\fill}}llcc@{}}
\toprule
Method & $\tau_o$ & VIPEntitySeg VEQ & FaceParse-Video VEQ \\

\midrule

Best periodic & -- & 54.4 & 53.8 \\

\midrule

\multirow{4}{*}{\textbf{\name{}} (ours)}
& 4 & \textbf{56.1} & 55.1 \\
& 6 & \textbf{56.1} & 59.2 \\
& 8 & 55.8 & 63.1 \\
& 10 & 55.0 & \textbf{66.4} \\

\bottomrule
\end{tabular*}
\label{tab:supp_tau}
\end{table}

\begin{table}[t]
\centering
\caption{\small Sensitivity analysis of (a) the gap threshold $\tau_g$, (b) the overlap threshold $\tau_v$ and (c) the confidence threshold $\tau_c$ of proposal validation, and (d) the number of points used in proposal validation. VIPEntitySeg with EoMT-B and SAM~2.1 ViT-S. Values used in main manuscript in bold. All results are reported in VEQ. \looseness=-1}
\label{tab:supp_sensitivity}
\scriptsize
\setlength{\tabcolsep}{2pt}
\renewcommand{\arraystretch}{1.05}
\vspace{-1mm}

\begin{tabular}{cccc}

\begin{minipage}[t]{0.23\linewidth}
\centering
\textbf{(a)}\\[3pt]
\begin{tabular}{cc}
\toprule
$\tau_g$ & VEQ \\
\midrule
0.50 & 53.86 \\
0.60 & 53.90 \\
\textbf{0.70} & 53.91 \\
0.80 & 53.89 \\
\bottomrule
\end{tabular}
\end{minipage}
&
\begin{minipage}[t]{0.23\linewidth}
\centering
\textbf{(b)}\\[3pt]
\begin{tabular}{cc}
\toprule
$\tau_v$ & VEQ \\
\midrule
0.70 & 54.09 \\
0.80 & 54.11 \\
\textbf{0.90} & 53.91 \\
0.95 & 53.38 \\
\bottomrule
\end{tabular}
\end{minipage}
&
\begin{minipage}[t]{0.23\linewidth}
\centering
\textbf{(c)}\\[3pt]
\begin{tabular}{cc}
\toprule
$\tau_c$ & VEQ \\
\midrule
0.60 & 53.50 \\
0.70 & 53.71 \\
\textbf{0.80} & 53.91 \\
0.90 & 52.93 \\
\bottomrule
\end{tabular}
\end{minipage}
&
\begin{minipage}[t]{0.23\linewidth}
\centering
\textbf{(d)}\\[3pt]
\begin{tabular}{cc}
\toprule
Points & VEQ \\
\midrule
1 & 52.08 \\
3 & 53.61 \\
\textbf{5} & 53.91 \\
9 & 53.69 \\
\bottomrule
\end{tabular}
\end{minipage}

\end{tabular}
\vspace{-2mm}
\end{table}

\section{Additional Qualitative Results}
\label{sec:add_qual_res}
\begin{figure*}[t]
  \centering
  \includegraphics[width=0.90\textwidth]{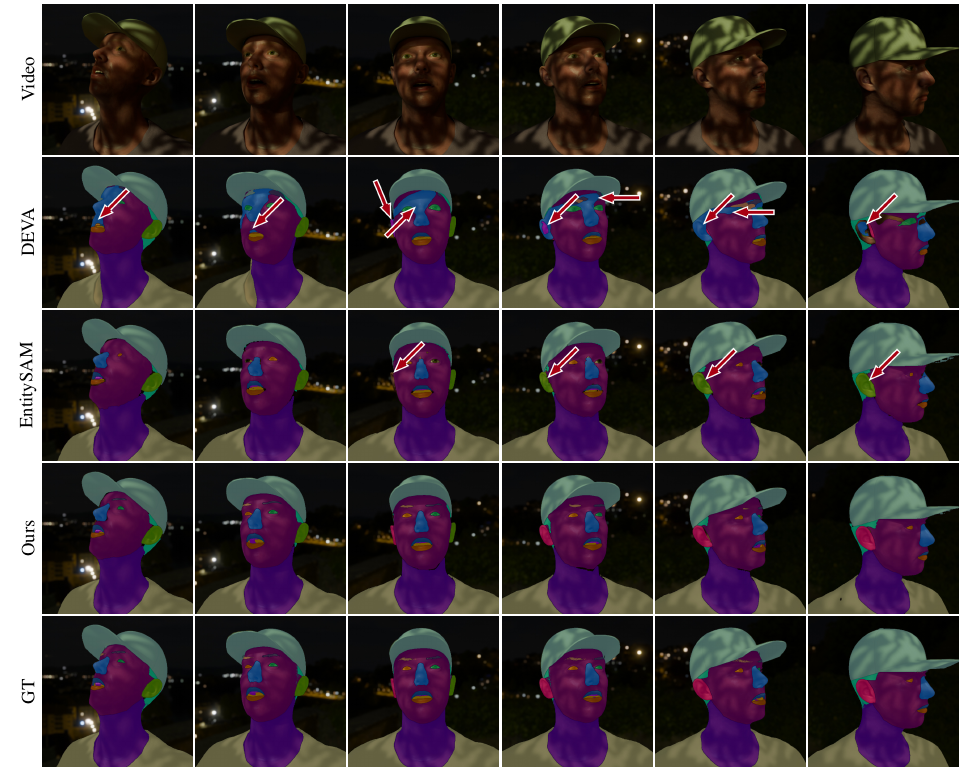}
  \caption{\textbf{Qualitative results on FaceParse-Video.} DEVA spreads the nose label over the cheeks and forehead and mislabels the lips and the right ear. EntitySAM drops the right ear and then labels it as the left ear. \name{} keeps the nose, lips and ears correct as the head turns. Arrows mark the errors.}
  \label{fig:supp_face_qual}
\end{figure*}

\begin{figure*}[t]
  \centering
  \includegraphics[width=\textwidth]{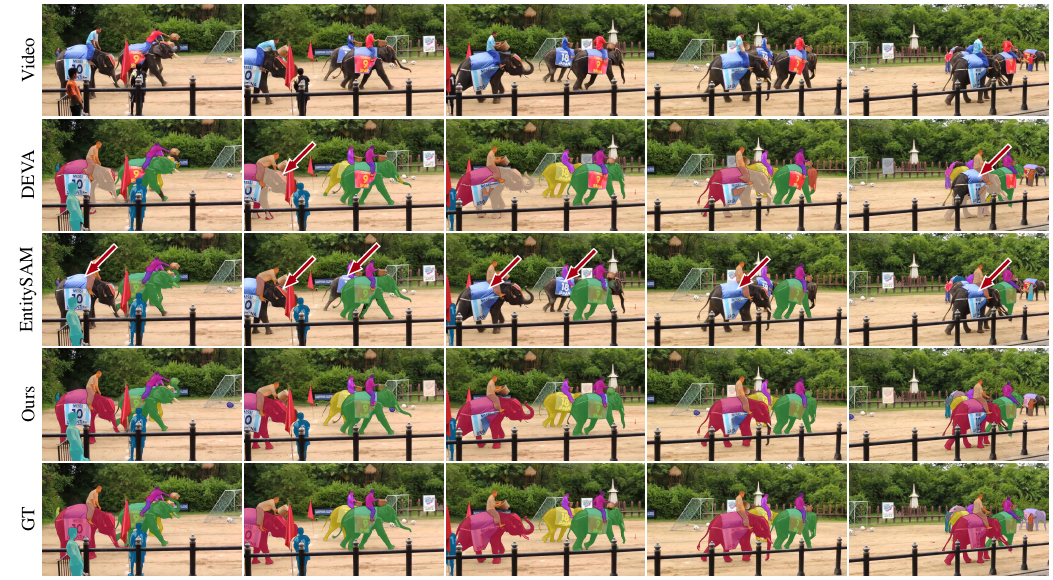}
  \caption{\textbf{Qualitative results on OVIS.} DEVA switches the identity of the front elephant, and EntitySAM misses it and the elephant behind it. \name{} follows both with a single track each through the occlusions. Arrows mark the errors.}
  \label{fig:supp_ovis_qual}
\end{figure*}

Figures~\ref{fig:supp_face_qual} and~\ref{fig:supp_ovis_qual} compare \name{} with DEVA and EntitySAM on the challenging FaceParse-Video and OVIS datasets. On FaceParse-Video, DEVA incorrectly extends the nose label across the face, while EntitySAM misses the right ear and later mislabels it as the left ear. On OVIS, DEVA switches the identity of the front elephant, while EntitySAM misses two elephants. \name{} maintains facial-part labels and instance identities consistent with the ground truth across the illustrated sequences.

\begin{figure*}[t]
  \centering
  \includegraphics[width=0.80\textwidth]{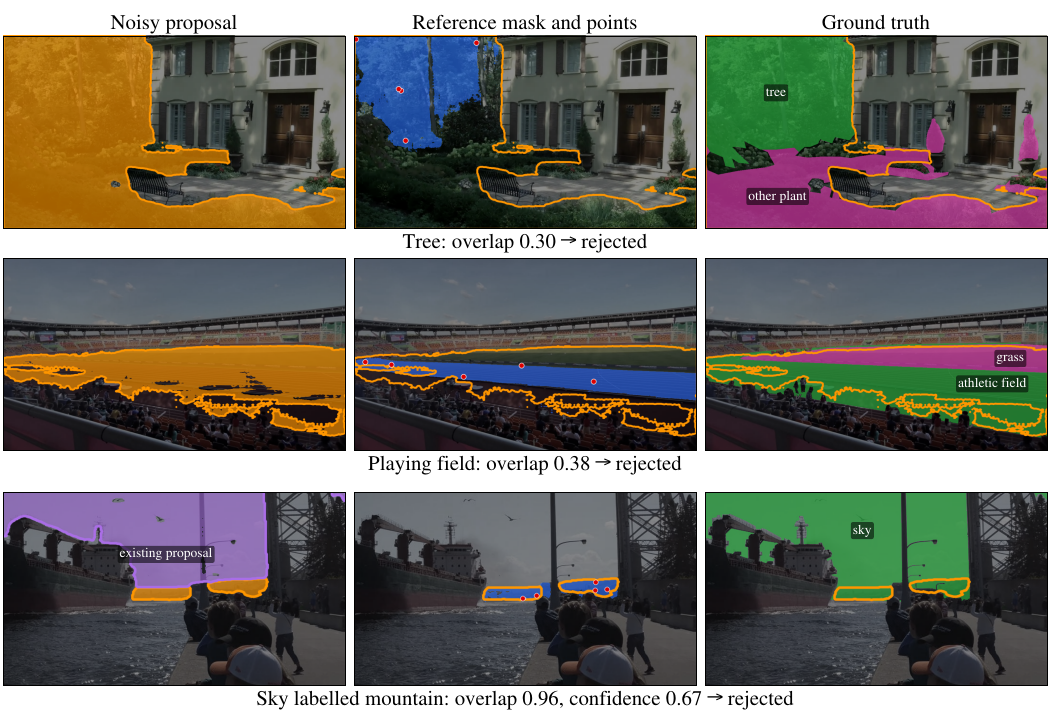}
    \caption{Proposals rejected by proposal validation. A proposal (orange) is kept only if the reference mask SAM$_\text{img}$ returns for its sampled points (blue, points in red) covers at least 90\% of it and SAM$_\text{img}$'s confidence is at least 0.8. The ground truth shows only the classes that cover the proposal. Top two rows: the proposal spans two classes and fails the overlap test. Bottom row: a fragment on top of an existing proposal (purple). SAM$_\text{img}$'s mask matches it and passes the overlap test, but its low confidence rejects it.}

  \label{fig:supp_validation}
\end{figure*}

\noindent\textbf{Proposal Validation Examples.}
Figure~\ref{fig:supp_validation} shows proposals rejected by each test of proposal validation. In the top two rows, a tree and a playing-field proposal bleed into the surrounding plants and grass, so the reference mask covers only 30\% and 38\% of them. In the bottom row, the segmenter labels a small patch of sky as mountain, next to an existing sky proposal. The reference mask covers 96\% of it, but SAM$_\text{img}$'s confidence is only 0.67, so it fails the confidence test. Thus, even when a noisy proposal passes the overlap test, the confidence test can still reject it. Without validation, each proposal would start a track that adds errors to every following frame.

\section{Synthetic Face Parsing Dataset}
\label{sec:supp_synth}

\noindent\textbf{Overview.} Our synthetic dataset contains 52{,}800 photorealistic rendered frames with one subject per frame (examples in Figure~\ref{fig:faceparse_samples}). Every frame and its label map are $1024\times1024$. Frames come in 1{,}100 shots of 48 consecutive frames. Within a shot, the head moves continuously (yaw, pitch and roll) while the camera, the lighting or both change (see the Video row of Figure~\ref{fig:supp_face_qual} for an example). Yaw reaches full profile and beyond, and pitch includes strong looking-up and looking-down poses. The face is animated with speech-like and expressive motion (mouth opening, blinking, lip movement around mouth-held objects). The renderer produces pixel-exact labels, so there is no manual annotation. Its 36 native labels (35 classes plus background) are merged into 21 classes plus background that match common face-parsing taxonomies (Table~\ref{tab:supp_taxonomy}). We split the shots into 770 for training (36{,}960 frames), released as single images with COCO-panoptic annotations, and 330 for validation (15{,}840 frames), released as 48-frame clips in the VSPW format.

\textbf{Comparison with Existing Datasets.} Table~\ref{tab:supp_comparison} compares our dataset with existing face-parsing datasets. Most existing datasets provide annotations for still images only. The two video datasets offer limited supervision: 300VW-Mask provides five classes derived from facial landmarks, and SFP annotates one frame per second. In contrast, our dataset provides dense, fine-grained annotations for every video frame and includes a dedicated class for hand-held and mouth-held occluders. Combined with occlusion controlled by design, this enables the evaluation of video segmentation under occlusion and large pose variation.
\begin{table}[t]
\centering
\scriptsize
\setlength{\tabcolsep}{3pt}
\caption{Our 21 classes plus background and the native renderer labels merged into each. The renderer also defines unsplit \texttt{EYEBROW\_HAIR} and \texttt{EYELASHES\_HAIR} labels, which never occur in the data.}
\label{tab:supp_taxonomy}
\begin{tabular}{@{}rll@{}}
\toprule
ID & Class & Native labels \\
\midrule
0      & background          & BACKGROUND \\
1      & skin                & SKIN, EAR\_SLIVER, \\
       &                     & LEFT/RIGHT\_EYELASHES\_HAIR \\
2      & nose                & NOSE \\
3, 4   & right, left eye     & RIGHT\_EYE, LEFT\_EYE \\
5, 6   & right, left ear     & RIGHT\_EAR, LEFT\_EAR \\
7      & teeth               & TEETH \\
8      & mouth               & MOUTH\_INTERIOR, GUMS\_TONGUE \\
9, 10  & upper, lower lip    & TOP\_LIP, BOTTOM\_LIP \\
11     & neck                & NECK\_\{SLIVER, UNDER, UPPER, \\
       &                     & \phantom{NECK\_\{}LOWER, BACK\} \\
12     & hair                & SCALP\_HAIR, HEADTOP, \\
       &                     & BACK\_SKIN, HEADBAND \\
13     & beard               & BEARD\_HAIR \\
14     & glasses             & GLASSES \\
15     & hat                 & HAT \\
16     & ext.\ occluder      & EXTERNAL \\
17     & cloth               & CLOTHING, BODY\_SKIN \\
18     & headphones          & HEADPHONES \\
19     & mask                & MASK \\
20, 21 & left, right eyebrow & LEFT/RIGHT\_EYEBROW\_HAIR \\
\bottomrule
\end{tabular}
\end{table}

\begin{table*}[t]
\centering
\scriptsize
\caption{Comparison with face-parsing datasets. \#Classes includes background, and \#Images counts annotated frames. 300VW-Mask labels are derived from facial landmarks. SFP labels one frame per second.}
\label{tab:supp_comparison}
\begin{tabular}{lrcccc l}
\toprule
Dataset & \#Images & Resolution & \#Classes & Source & Video & Accessory classes \\
\midrule
Helen~\cite{le2012interactive}                             & 2{,}330   & variable   & 11 & real      & \ding{55} & -- \\
CelebAMask-HQ~\cite{CelebAMask-HQ}             & 30{,}000  & $1024^2$   & 19 & real      & \ding{55} & glasses, hat, earring, necklace \\
LaPa~\cite{lapa}                               & 22{,}176  & variable   & 11 & real      & \ding{55} & -- \\
iBugMask~\cite{lin2021roi}                     & 22{,}866  & variable   & 11 & real      & \ding{55} & -- \\
FaceSynthetics~\cite{wood2021fake}             & 100{,}000 & $512^2$    & 19 & synthetic & \ding{55} & glasses, headwear, facewear \\
EasyPortrait~\cite{kvanchiani2023easyportrait} & 40{,}000  & mostly FHD & 9  & real      & \ding{55} & -- \\
300VW-Mask~\cite{wang2019face}                 & 207{,}803 & variable   & 5  & real      & \ding{51} & -- \\
SFP~\cite{zhang2021shuffle}                    & 24{,}713  & n/a        & 18 & real      & sparse    & n/a \\
\midrule
\textbf{Ours} & 52{,}800 & $1024^2$ & 22 (36 native) & synthetic & \ding{51} & glasses, hat, mask, headphones, ext.\ occluder \\
\bottomrule
\end{tabular}
\end{table*}

\noindent\textbf{Classes and Labeling Conventions.} {Table~\ref{tab:supp_taxonomy} lists the 21 classes and the native labels merged into each.} \emph{Left/right} follows the subject's anatomy, not the image, so \texttt{right eye} lies on the left of the image in frontal views. In addition, we adopt the following conventions.
{\setlength{\leftmargini}{1.4em}
\begin{enumerate}
  \item The scalp, including the skin of bald or shaved heads (\texttt{HEADTOP}, \texttt{BACK\_SKIN}, \texttt{HEADBAND}), is labeled \texttt{hair}, so hair labels stay consistent across hairstyles.
  \item Eyelashes and the thin skin band at the ear boundary are labeled \texttt{skin}.
  \item The five native neck sub-regions (sliver, under, upper, lower and back) are merged into a single \texttt{neck} class.
  \item Visible body skin below the neck is merged into \texttt{cloth}, which acts as a torso class.
  \item \texttt{external occluder} covers hand-held or mouth-held objects that are not worn, such as microphones, toothbrushes, straws, pens, phones and walkie-talkies.
\end{enumerate}}
We also release the native label maps with all 36 labels, so the dataset can be used at either granularity.

\begin{table}[t]
\centering
\scriptsize
\setlength{\tabcolsep}{2pt}
\caption{Class frequency on the training split. \textit{Img}: \% of frames that contain the class. \textit{Px}: \% of all pixels. \textit{Img}$_\text{val}$: \textit{Img} on the validation split.}
\label{tab:supp_classstats}
\begin{tabular}{rlrrr@{\hspace{7pt}}rlrrr}
\toprule
ID & Class & Img & Px & Img$_\text{val}$ & ID & Class & Img & Px & Img$_\text{val}$ \\
\midrule
0  & background & 100.0 & 54.14 & 100.0 & 11 & neck           & 99.6  & 7.21  & 99.8 \\
1  & skin       & 98.6  & 8.46  & 98.6  & 12 & hair           & 98.3  & 7.71  & 98.8 \\
2  & nose       & 93.4  & 0.61  & 93.0  & 13 & beard          & 26.5  & 1.54  & 28.2 \\
3  & right eye  & 53.8  & 0.025 & 52.7  & 14 & glasses        & 18.2  & 0.60  & 18.2 \\
4  & left eye   & 55.0  & 0.025 & 52.2  & 15 & hat            & 18.2  & 3.70  & 18.2 \\
5  & right ear  & 53.4  & 0.41  & 53.7  & 16 & ext.\ occluder & 62.8  & 1.73  & 62.9 \\
6  & left ear   & 54.5  & 0.41  & 53.5  & 17 & cloth          & 100.0 & 11.18 & 100.0 \\
7  & teeth      & 60.9  & 0.038 & 60.0  & 18 & headphones     & 16.1  & 0.63  & 16.4 \\
8  & mouth      & 56.5  & 0.027 & 56.2  & 19 & mask           & 18.2  & 1.18  & 18.2 \\
9  & upper lip  & 79.3  & 0.13  & 78.2  & 20 & left eyebrow   & 78.9  & 0.055 & 76.7 \\
10 & lower lip  & 81.9  & 0.16  & 81.6  & 21 & right eyebrow  & 78.2  & 0.054 & 77.3 \\
\bottomrule
\end{tabular}
\end{table}

\noindent\textbf{Per-Class Statistics.} Train and val have almost the same class distribution ({Table}~\ref{tab:supp_classstats}). No class differs by more than 2.8 percentage points in frame frequency. The class imbalance is typical of face parsing. Eyes, mouth, teeth and eyebrows each cover less than $0.06\%$ of pixels, while background, cloth, skin, hair and neck together cover about $89\%$. Eyes are visible in only ${\sim}54\%$ of frames because of closed eyes, extreme poses and occluders such as masks and visors, which makes the data harder than near-frontal benchmarks. A frame contains 13.0 of the 21 foreground classes on average. \looseness=-1

\noindent\textbf{Occlusion and Accessories.} Occlusion is controlled by design through ten \emph{accessory configurations}: an external occluder alone, an external occluder with a beard, and glasses, hat, headphones or mask, each with and without an external occluder. Each configuration has 70 train and 30 val shots (140 and 60 for the external occluder alone). Each accessory family has many assets. Glasses range from sunglasses and cat-eye frames to novelty glasses and goggles. Hats include caps, beanies, turbans, hard hats, motorcycle and football helmets and visors. Masks include surgical and cloth masks, FFP respirators, hockey-style masks and eye masks. Headphones include over-ear headphones, boom-microphone headsets and single-ear earpieces. External occluders include microphones, toothbrushes, straws, pens, cigars, phones, walkie-talkies and cups.

\noindent\textbf{Appearance and Illumination.} Subjects cover a wide range of skin tones, from very light (including albino-like) to very dark, and ages from young adults to elderly. Hairstyles range from bald and shaved to medium-length, in several colors. Backgrounds and lighting come from image-based environments, including outdoor (forests, beaches, streets, parks), indoor (halls, offices, theatres) and night scenes. Additional lights cast hard shadows and projected patterns such as dappled foliage and stripes.

\begin{figure*}[t]
\begin{lstlisting}[basicstyle=\ttfamily\scriptsize,breaklines=true,breakatwhitespace=true,breakindent=0pt,columns=fullflexible,keepspaces=true,frame=single,xleftmargin=2pt,xrightmargin=2pt]
System prompt:
You are a highly advanced image classification system. You have been trained on a vast array of visual data and can accurately identify objects, scenes, and concepts across a wide range of categories. You will be presented with 3 images for classification. Your task is to analyze each image carefully, considering multiple aspects such as shape, color, texture, context, and any distinguishing features. Note that if different parts are unconnected in the image, it might be a background/stuff category. Draw upon your extensive knowledge to determine the most accurate label for each image from the provided set of 26 classes.
Output your classifications in JSON format, with each image number as the key and the corresponding index of the class as the value. Be as precise and specific as possible in your classifications. You must only select from the provided classes, and any answer outside this set is incorrect and unacceptable. If you're unsure, choose the most likely class based on the visual information available. Here's the expected output format:
{"1": 1, "2": 2, ..., "3": "index value"}
Remember, only output the JSON object with your classifications. Do not include any explanations or additional text. Classes (index: label): 1: Person, 2: Bird, 3: Cat, 4: Dog, 5: Horse, 6: Sheep, 7: Cow, 8: Elephant, 9: Bear, 10: Zebra, 11: Giraffe, 12: Poultry, 13: Giant_panda, 14: Lizard, 15: Parrot, 16: Monkey, 17: Rabbit, 18: Tiger, 19: Fish, 20: Turtle, 21: Bicycle, 22: Motorcycle, 23: Airplane, 24: Boat, 25: Vehical, 41: background/stuff.

User message (once per image k = 1, 2, 3, each followed by the image):
Please identify the index of the class for the object in this image. Ignore the black empty region, the interested region has a red line as a bounding box. If the different parts are unconnected, the initial guess is a background/stuff class. Only classify the main object within this region. The class index must be one of the provided classes, strictly from the system prompt. Output the answer in a JSON format, with the key k.
\end{lstlisting}
\vspace{-6pt}
\caption{Prompt for labelling tracks in the zero-shot setting, shown for OVIS (25 classes plus background/stuff). For other datasets, only the class list and the number of classes change. ``Vehical'' is OVIS's spelling of the class name.}
\label{fig:llm_prompt}
\end{figure*}

\begin{figure*}[t]
\centering
\setlength{\tabcolsep}{2pt}
\renewcommand{\arraystretch}{1.0}

\begin{tabular}{c c @{\hspace{10pt}} c c @{\hspace{10pt}} c c}

\scriptsize Image & \scriptsize GT & \scriptsize Image & \scriptsize GT & \scriptsize Image & \scriptsize GT \\[1mm]

\includegraphics[width=0.13\textwidth]{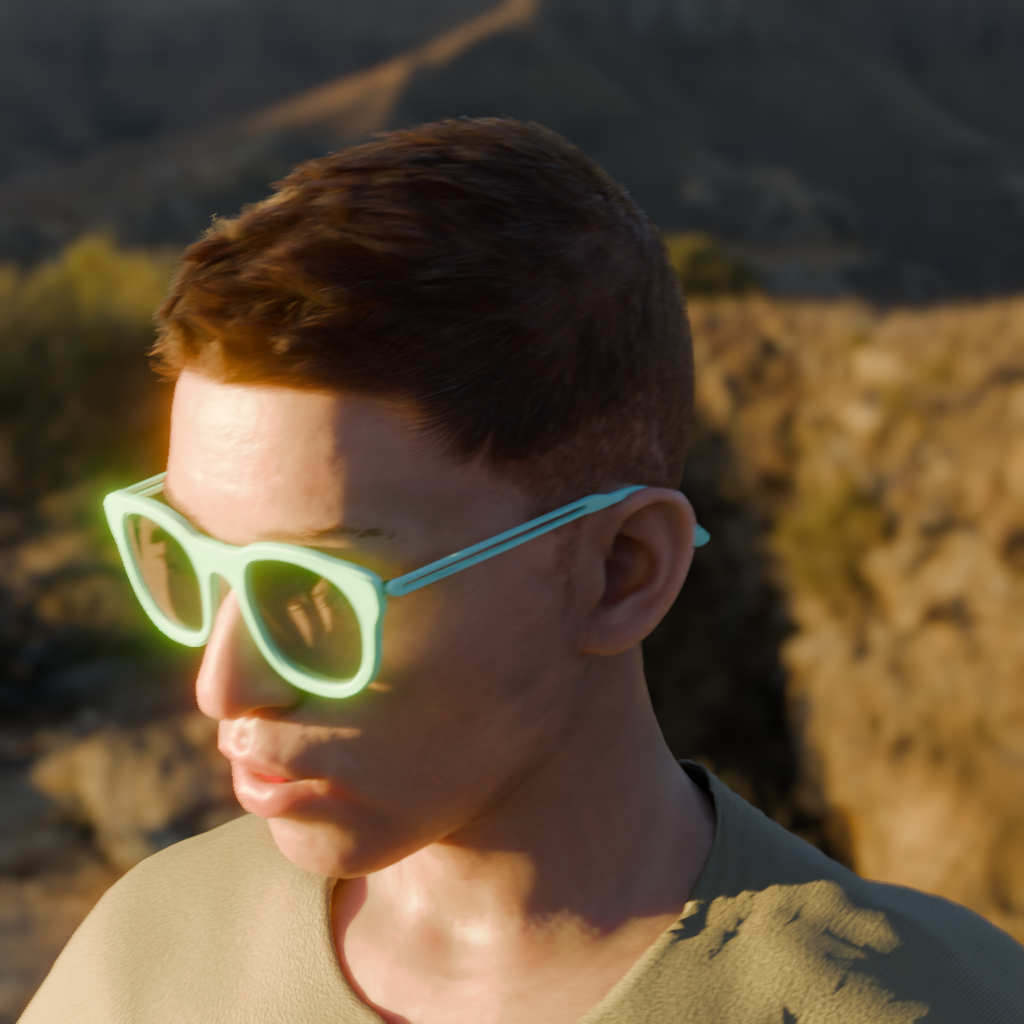} &
\includegraphics[width=0.13\textwidth]{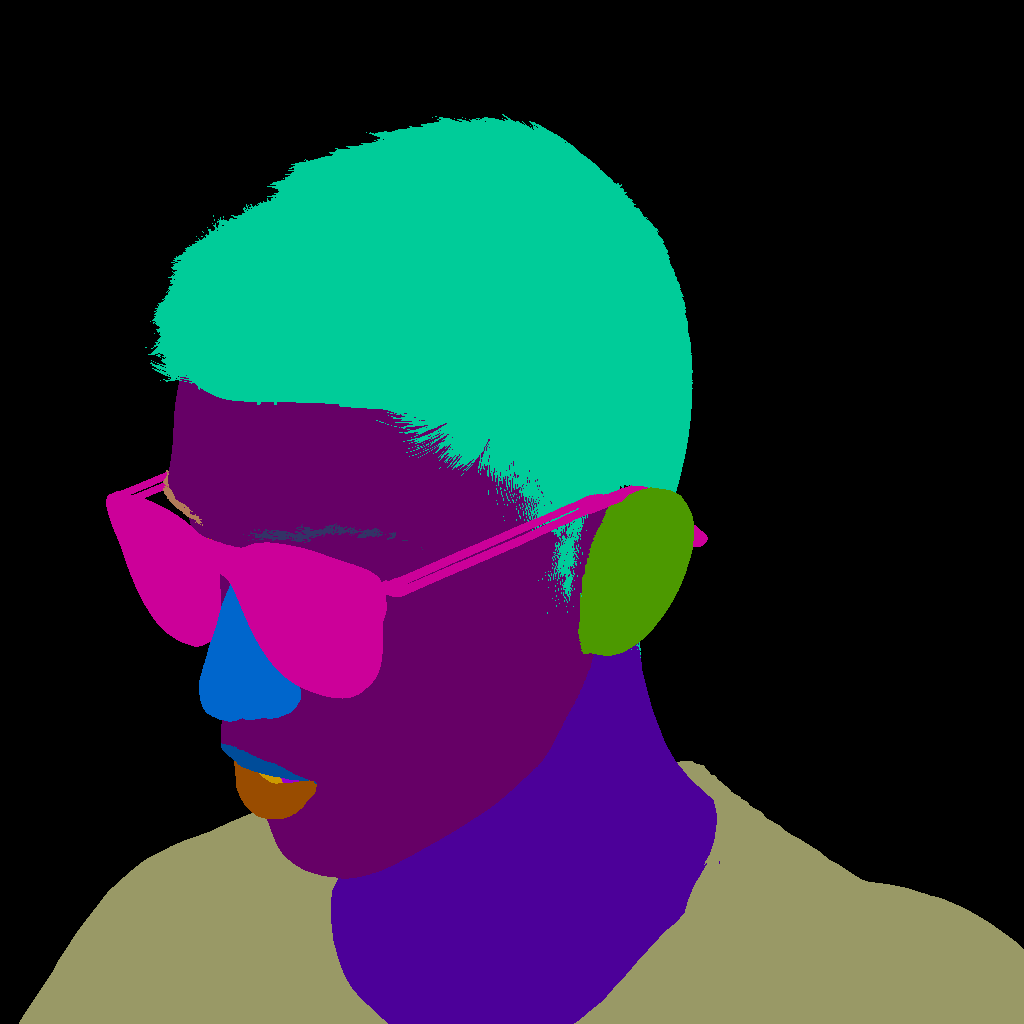} &
\includegraphics[width=0.13\textwidth]{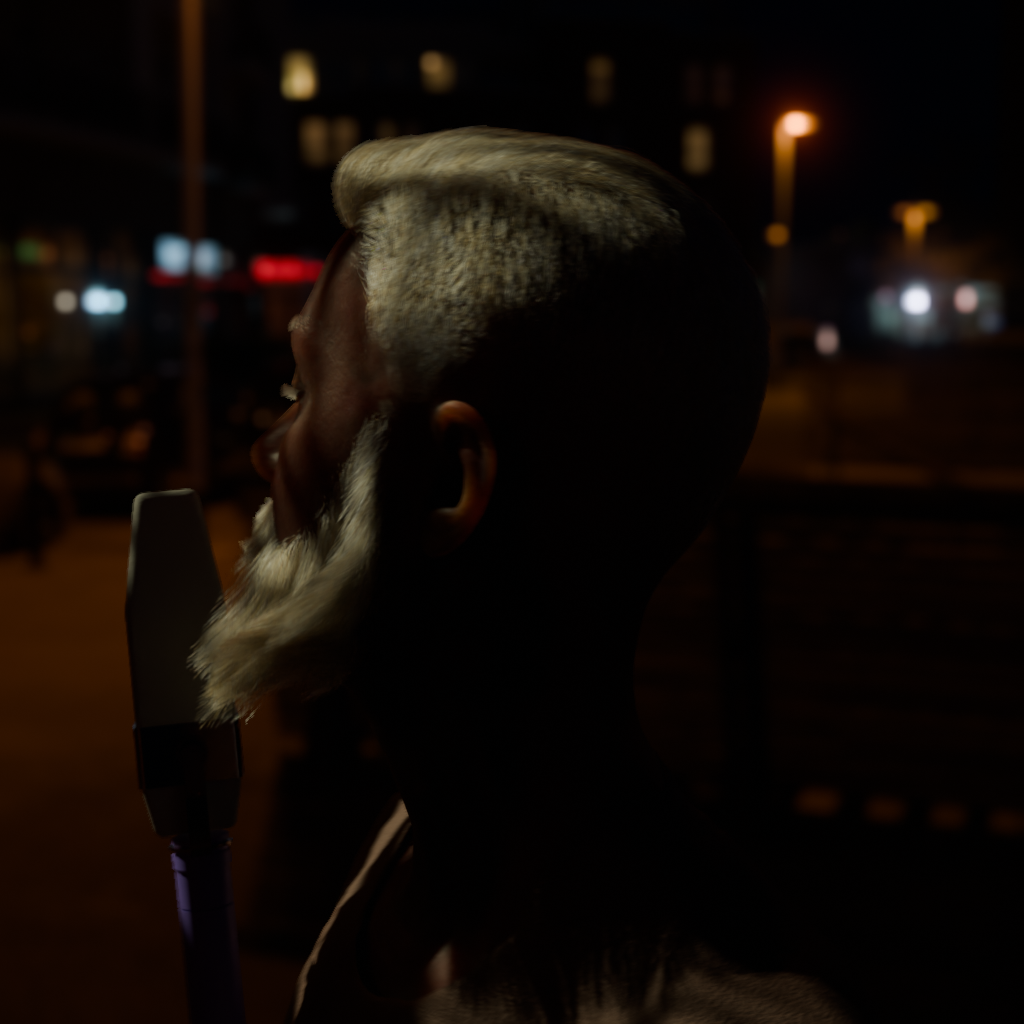} &
\includegraphics[width=0.13\textwidth]{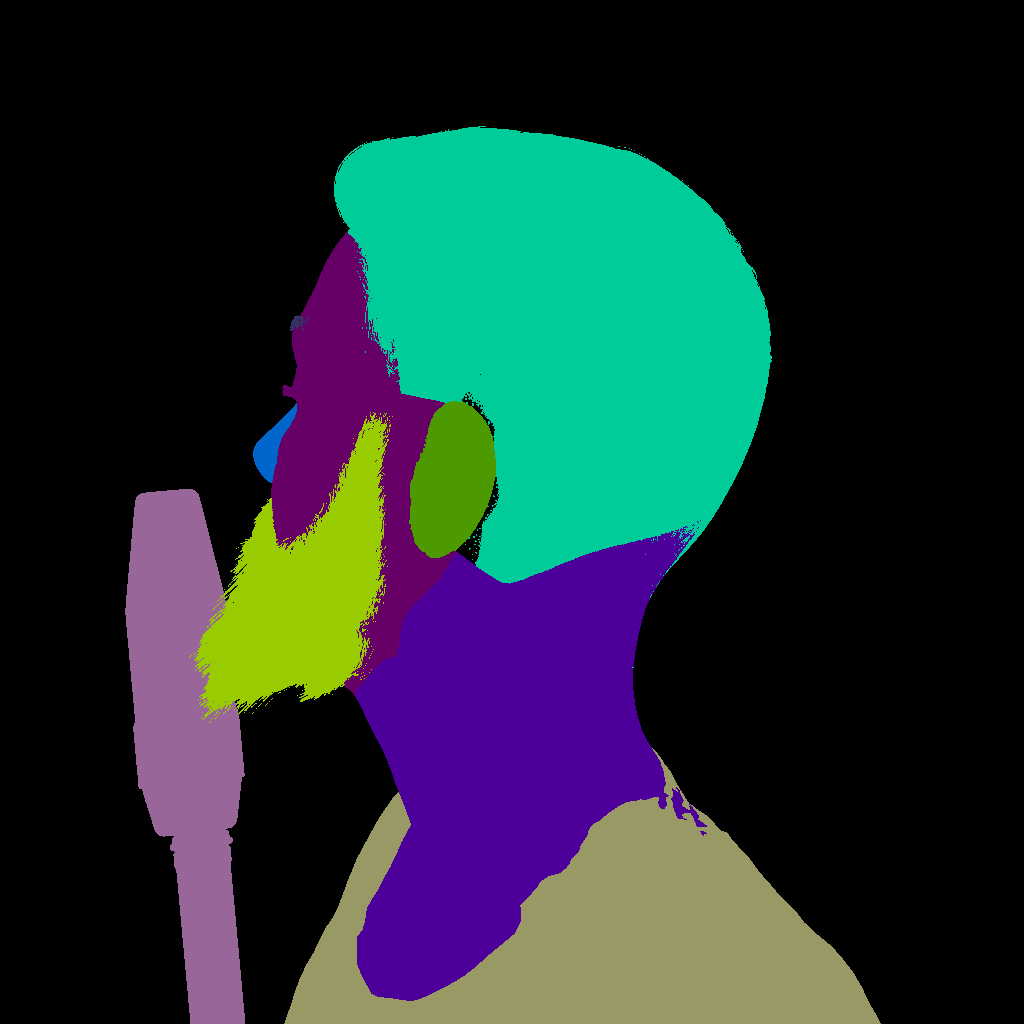} &
\includegraphics[width=0.13\textwidth]{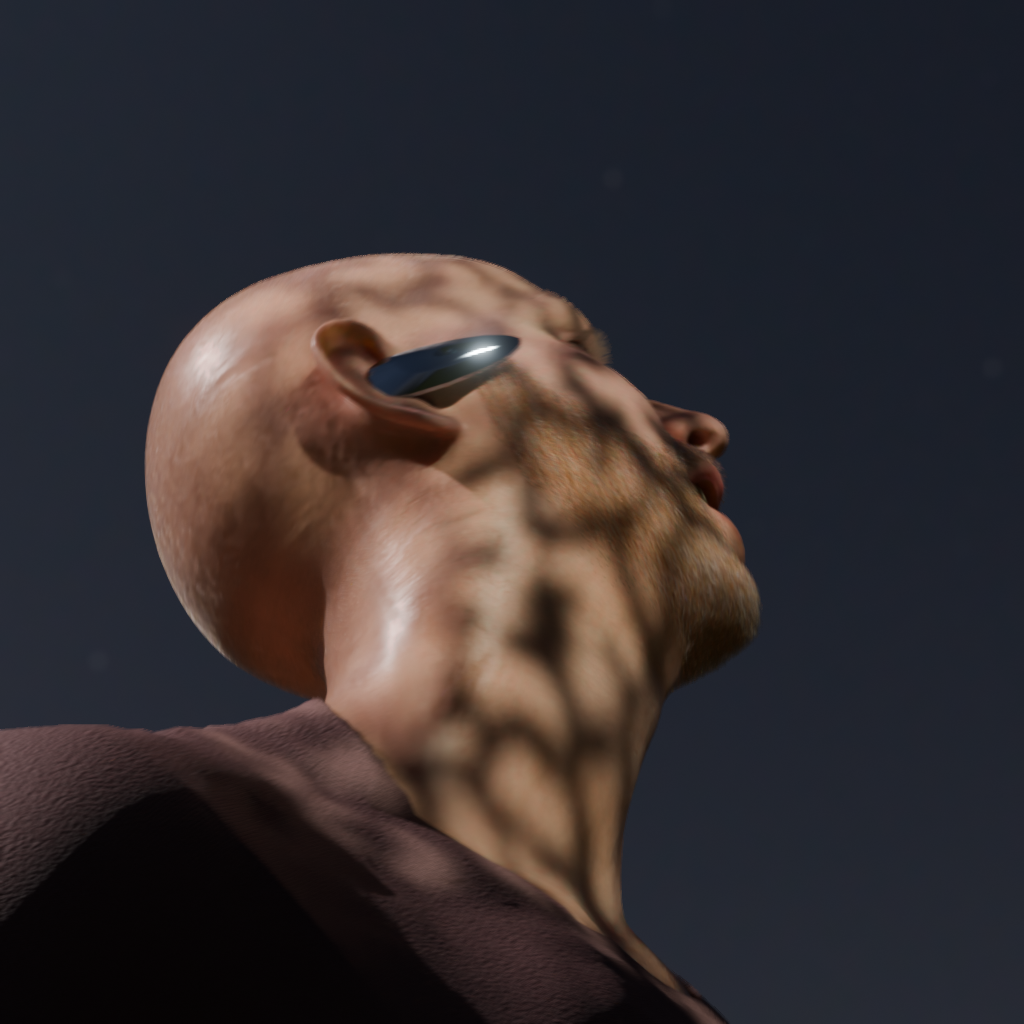} &
\includegraphics[width=0.13\textwidth]{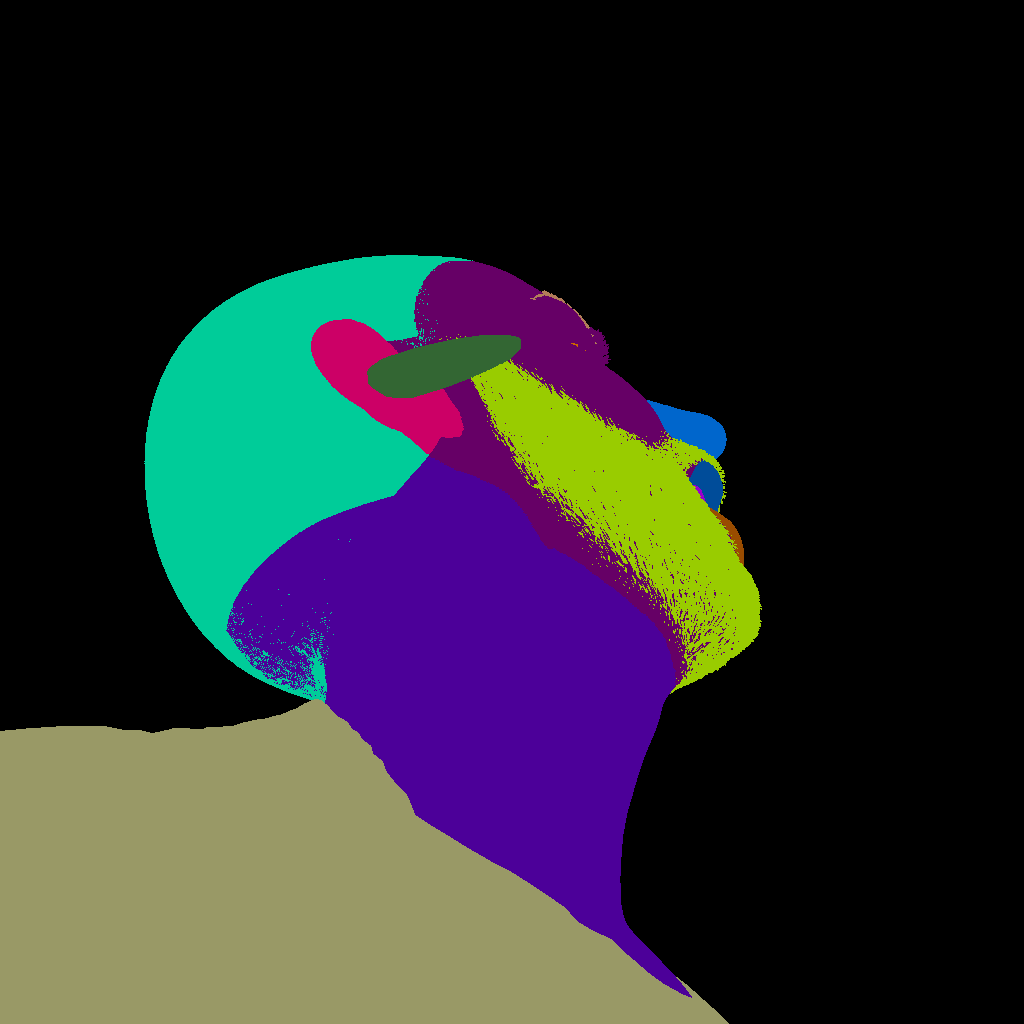} \\[-1mm]

\includegraphics[width=0.13\textwidth]{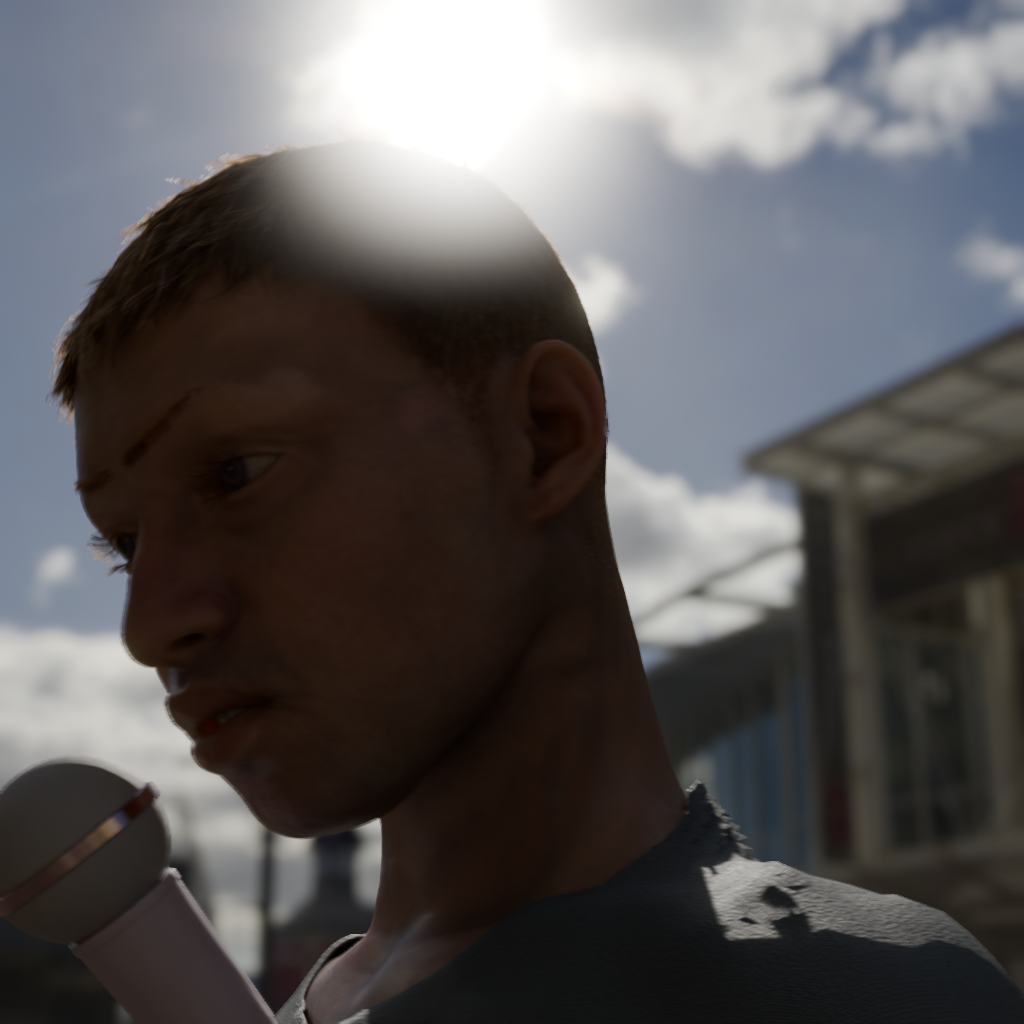} &
\includegraphics[width=0.13\textwidth]{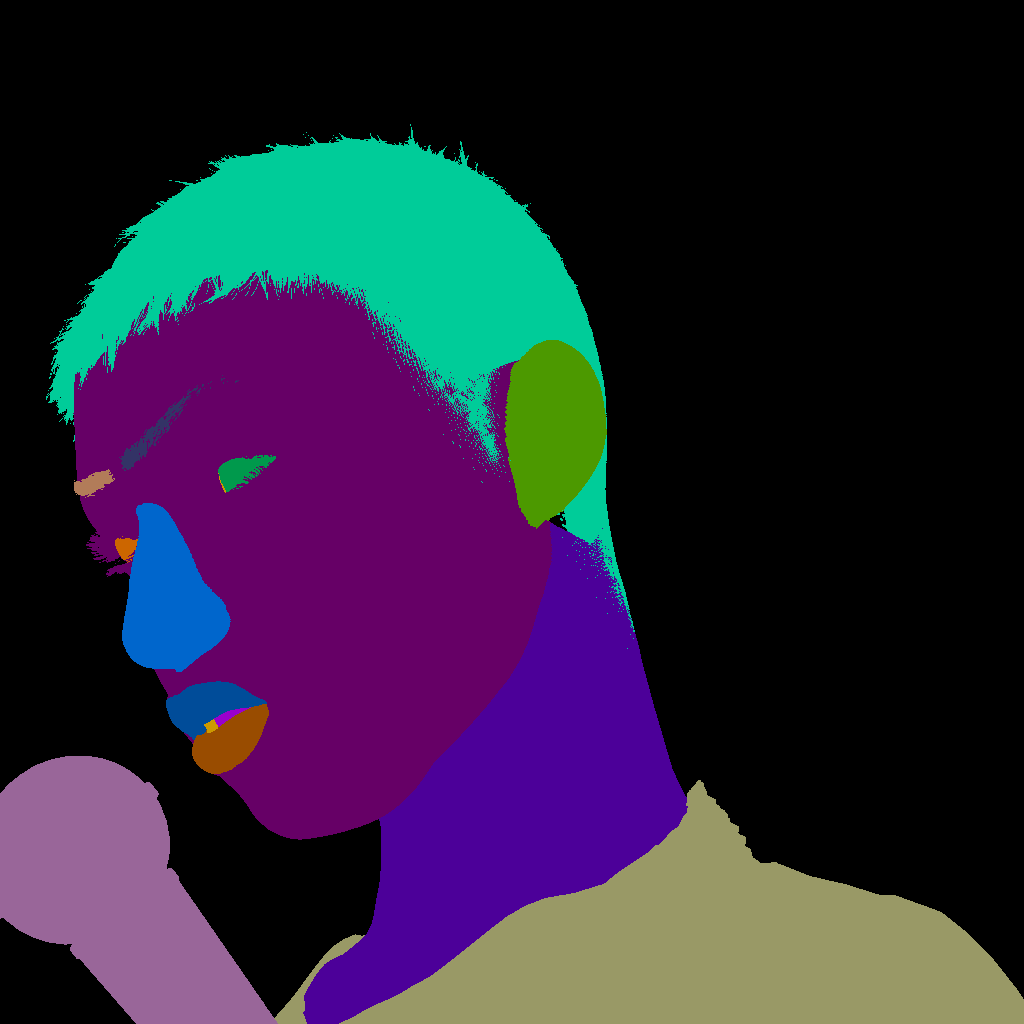} &
\includegraphics[width=0.13\textwidth]{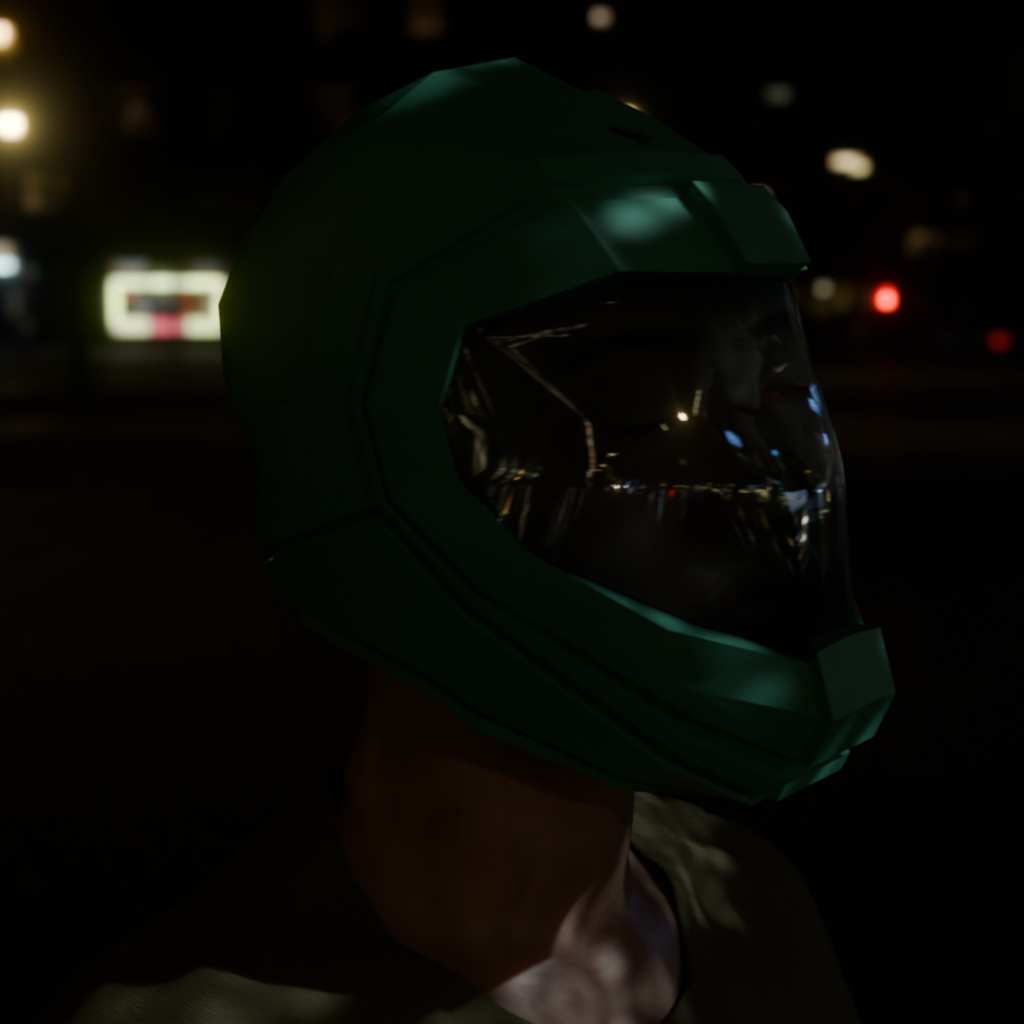} &
\includegraphics[width=0.13\textwidth]{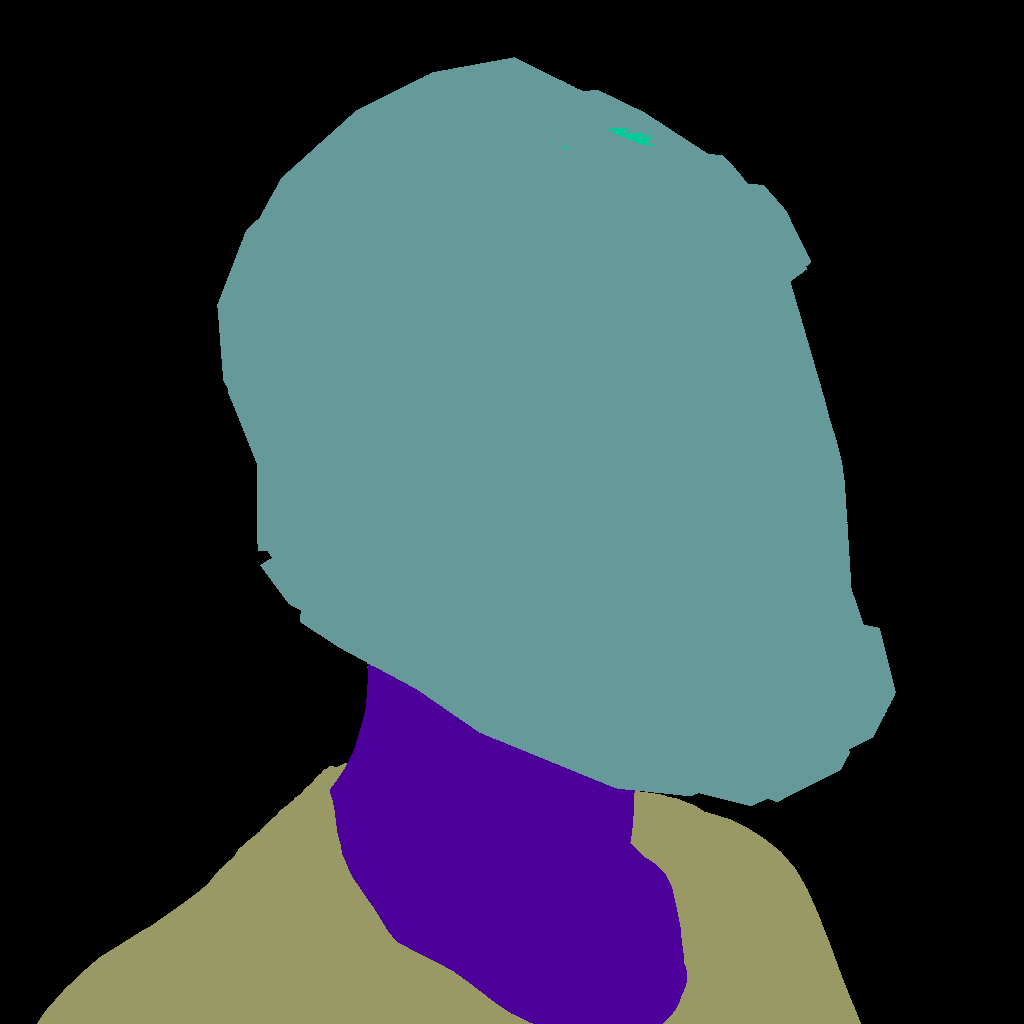} &
\includegraphics[width=0.13\textwidth]{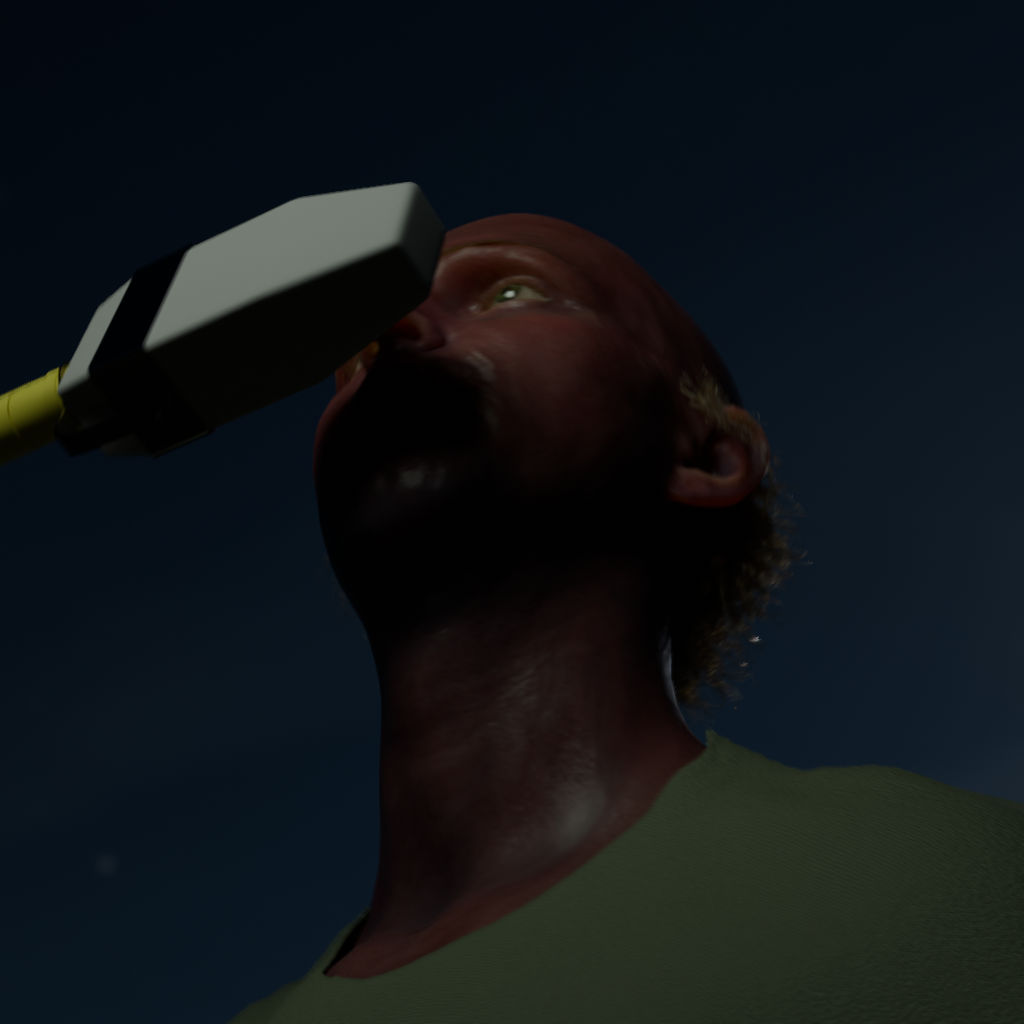} &
\includegraphics[width=0.13\textwidth]{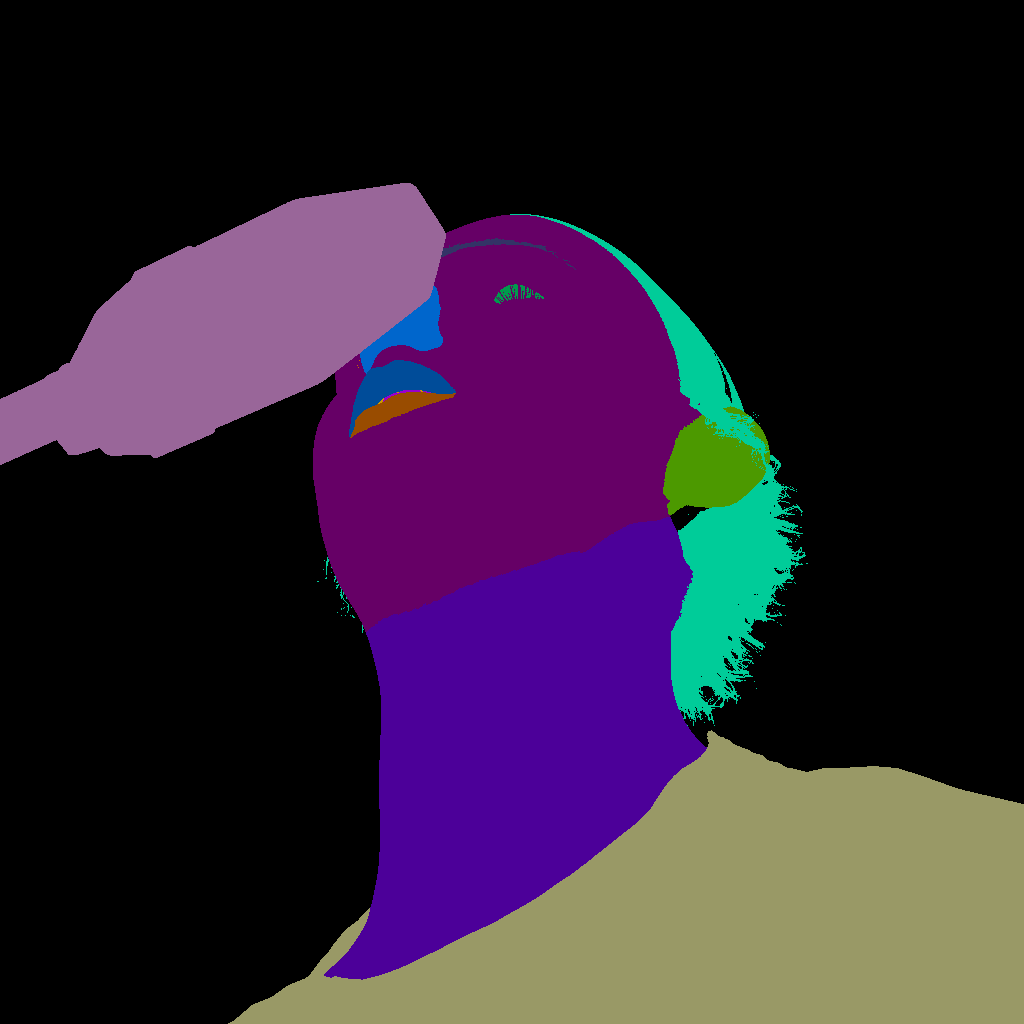} \\[-1mm]

\includegraphics[width=0.13\textwidth]{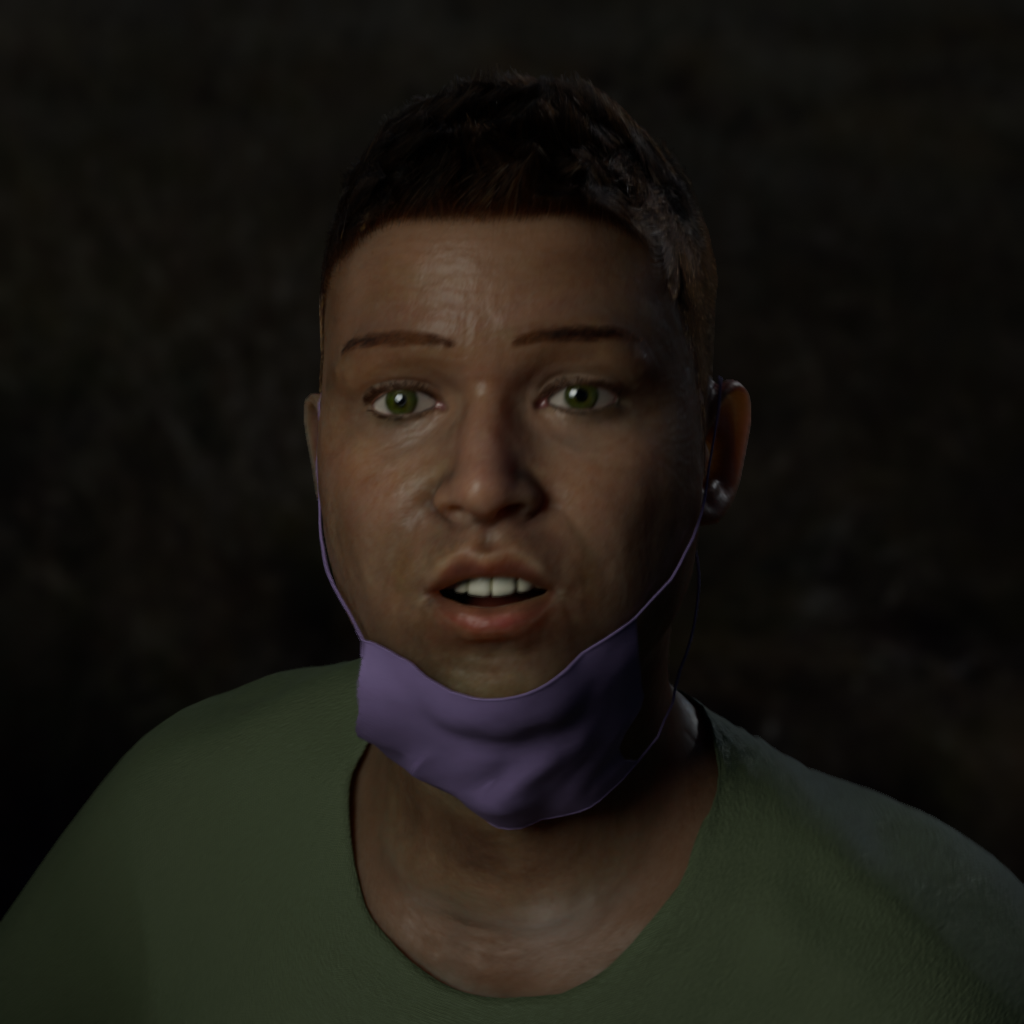} &
\includegraphics[width=0.13\textwidth]{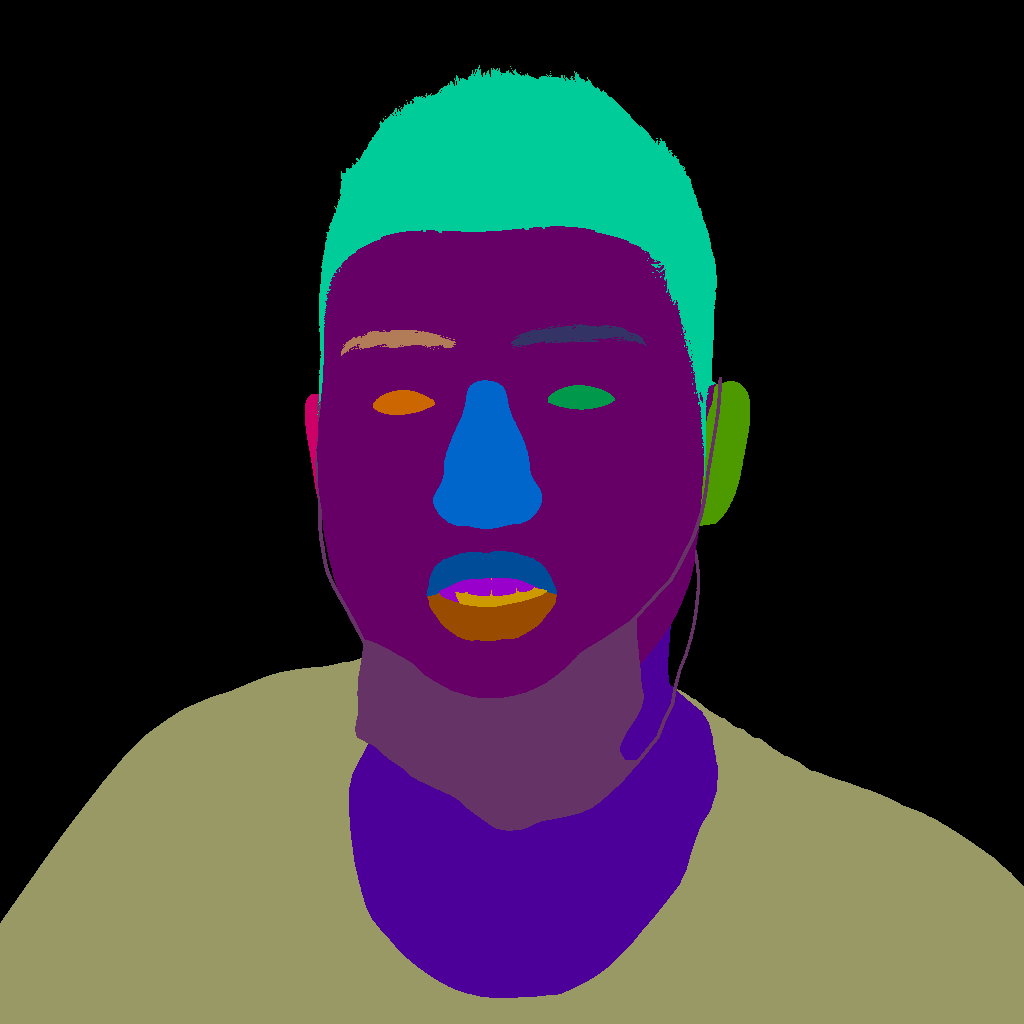} &
\includegraphics[width=0.13\textwidth]{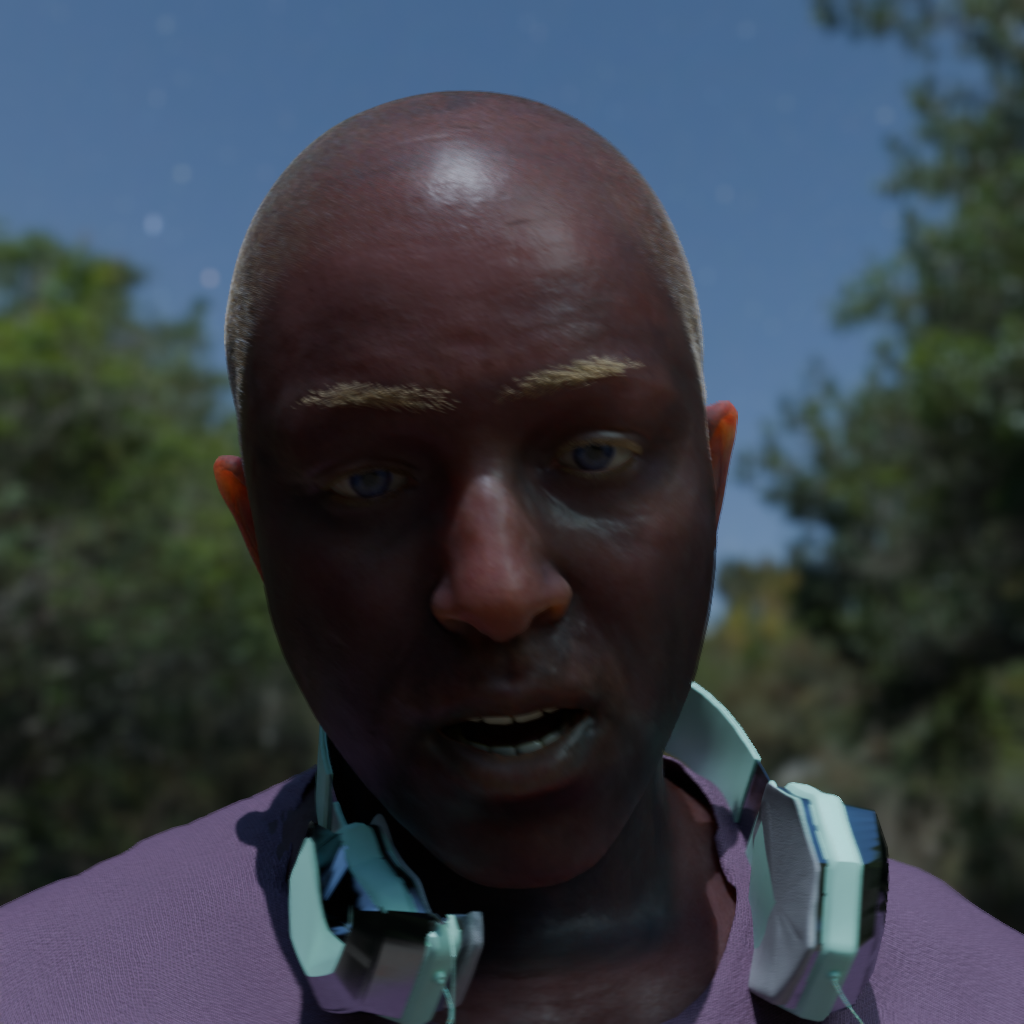} &
\includegraphics[width=0.13\textwidth]{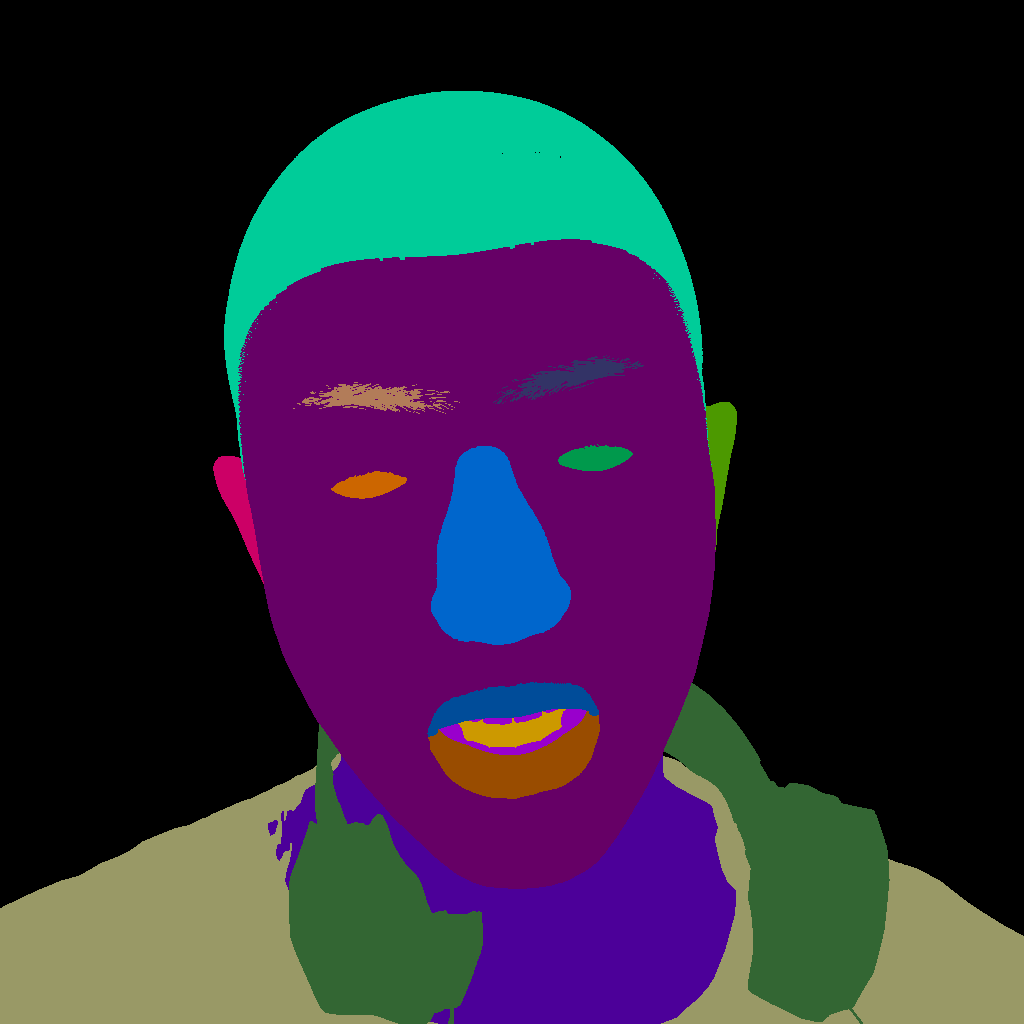} &
\includegraphics[width=0.13\textwidth]{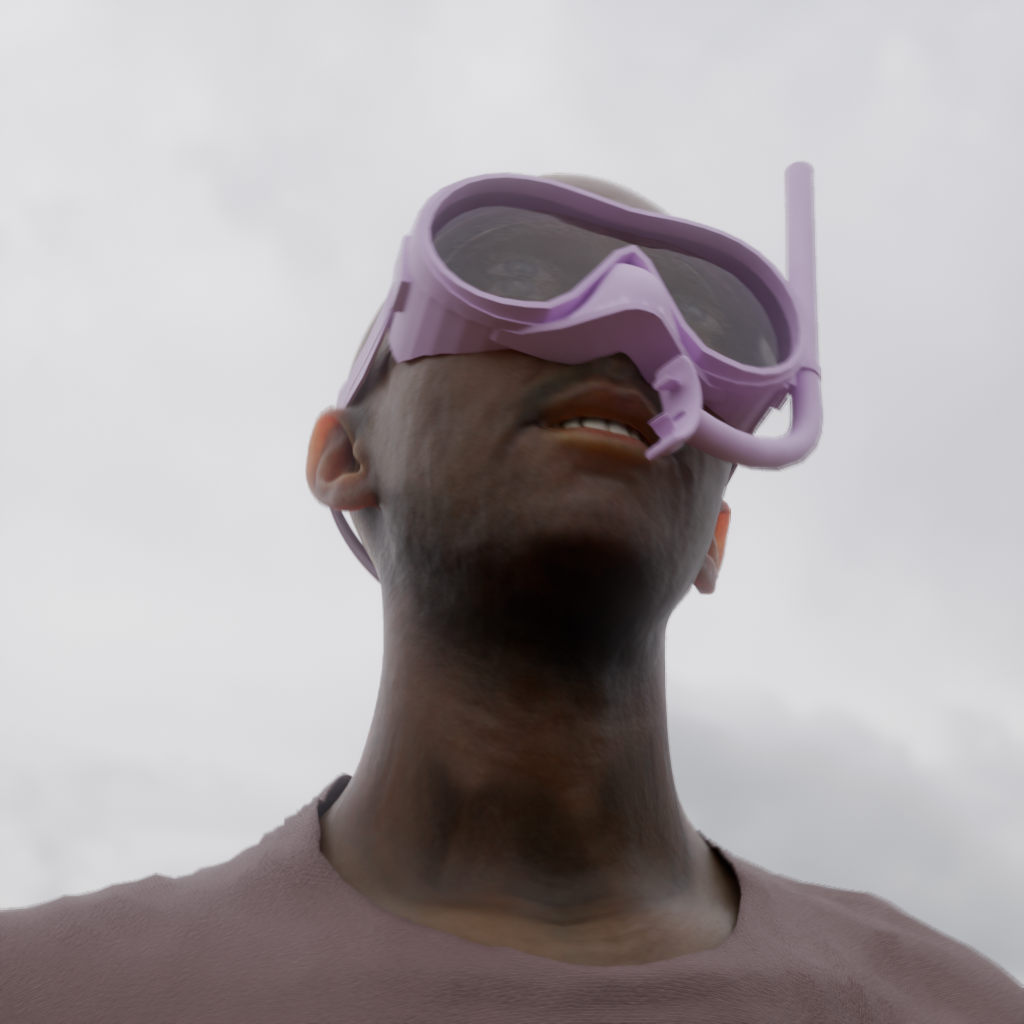} &
\includegraphics[width=0.13\textwidth]{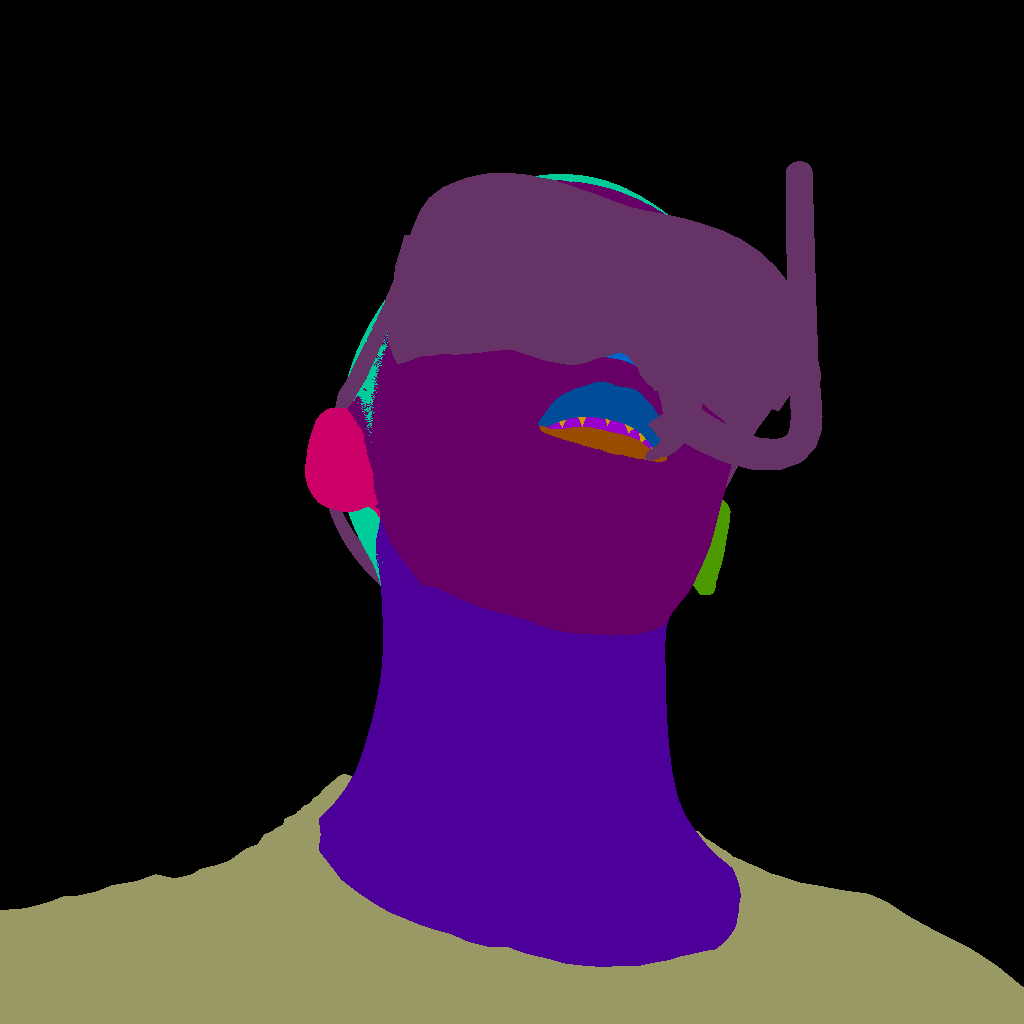} \\[-1mm]

\includegraphics[width=0.13\textwidth]{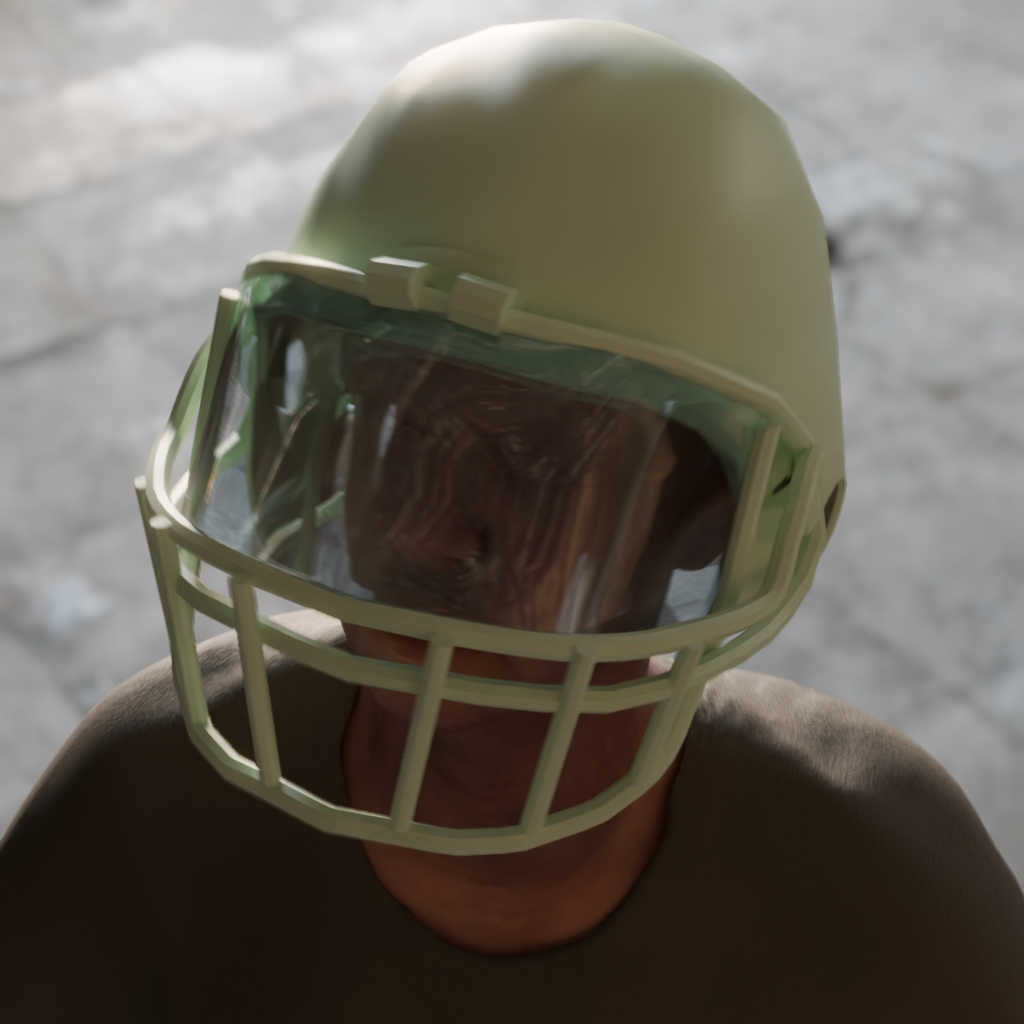} &
\includegraphics[width=0.13\textwidth]{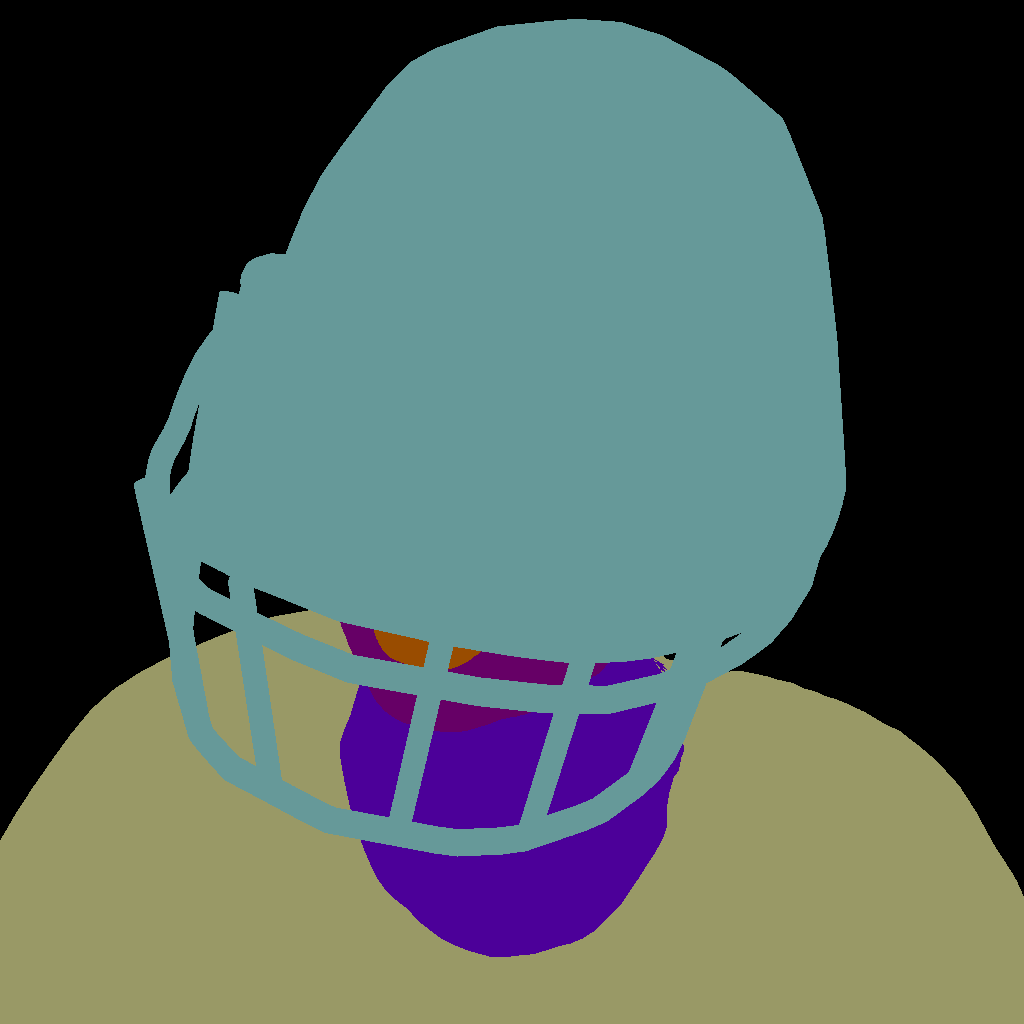} &
\includegraphics[width=0.13\textwidth]{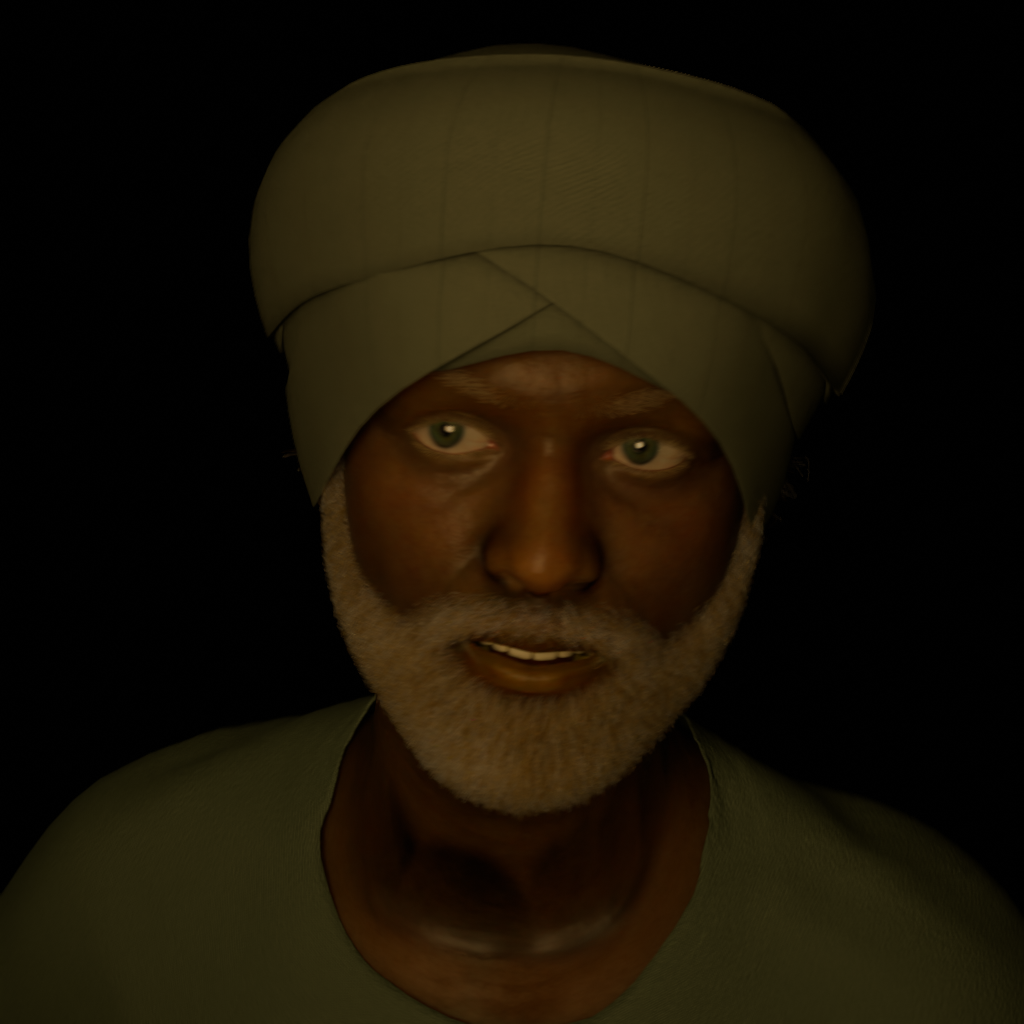} &
\includegraphics[width=0.13\textwidth]{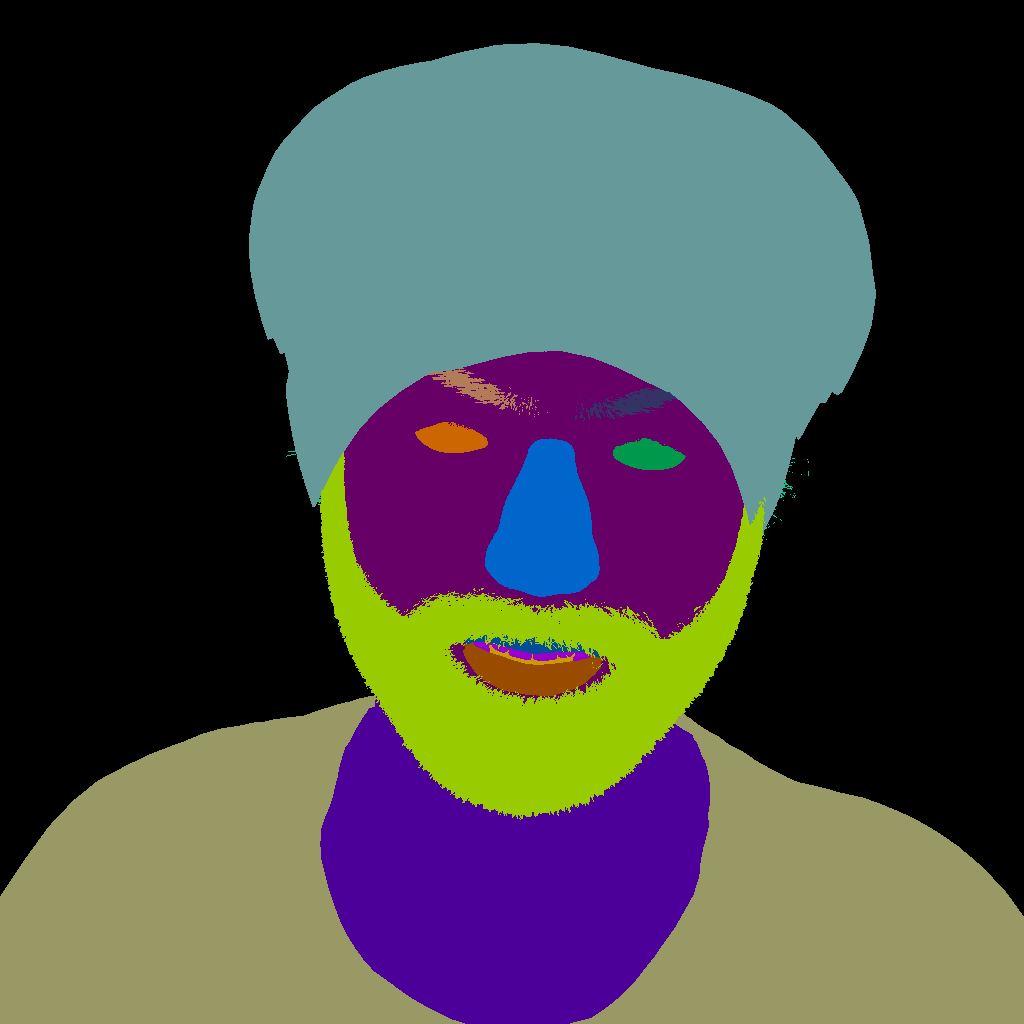} &
\includegraphics[width=0.13\textwidth]{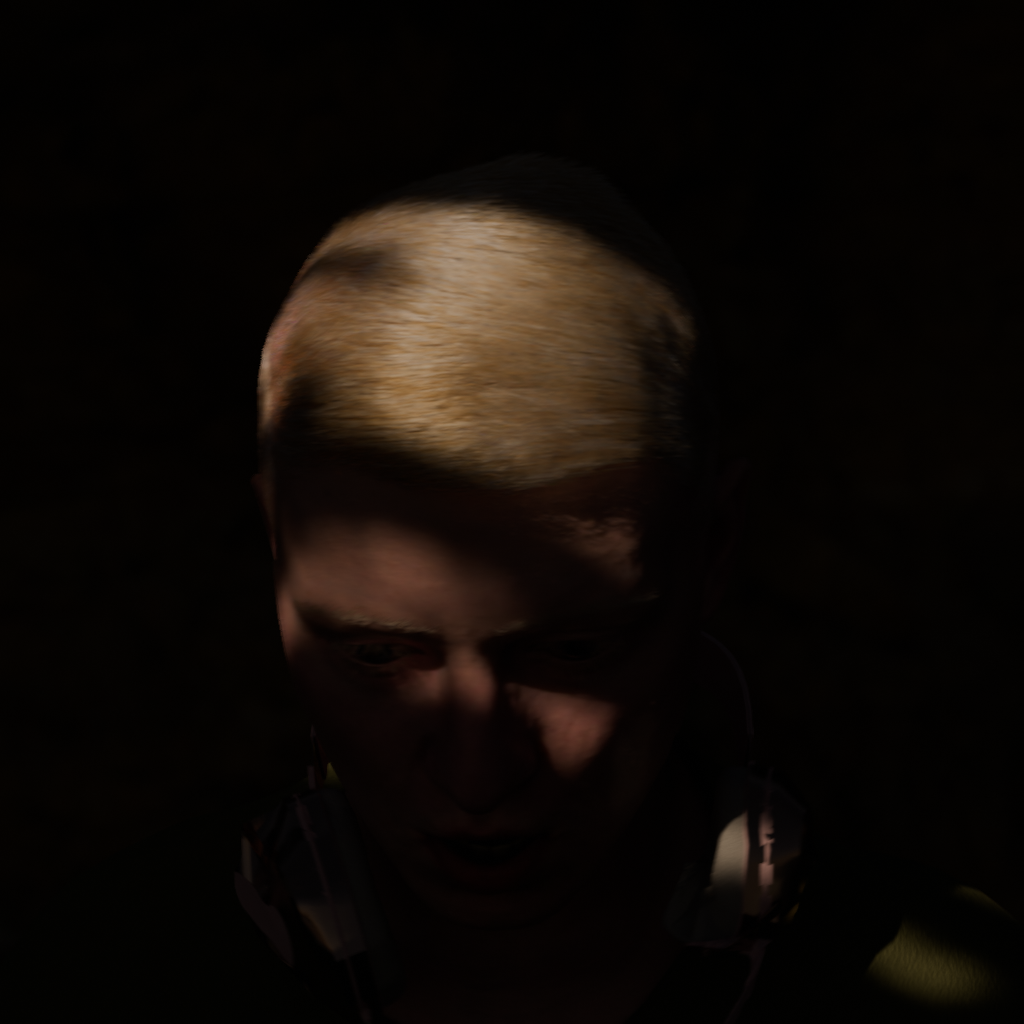} &
\includegraphics[width=0.13\textwidth]{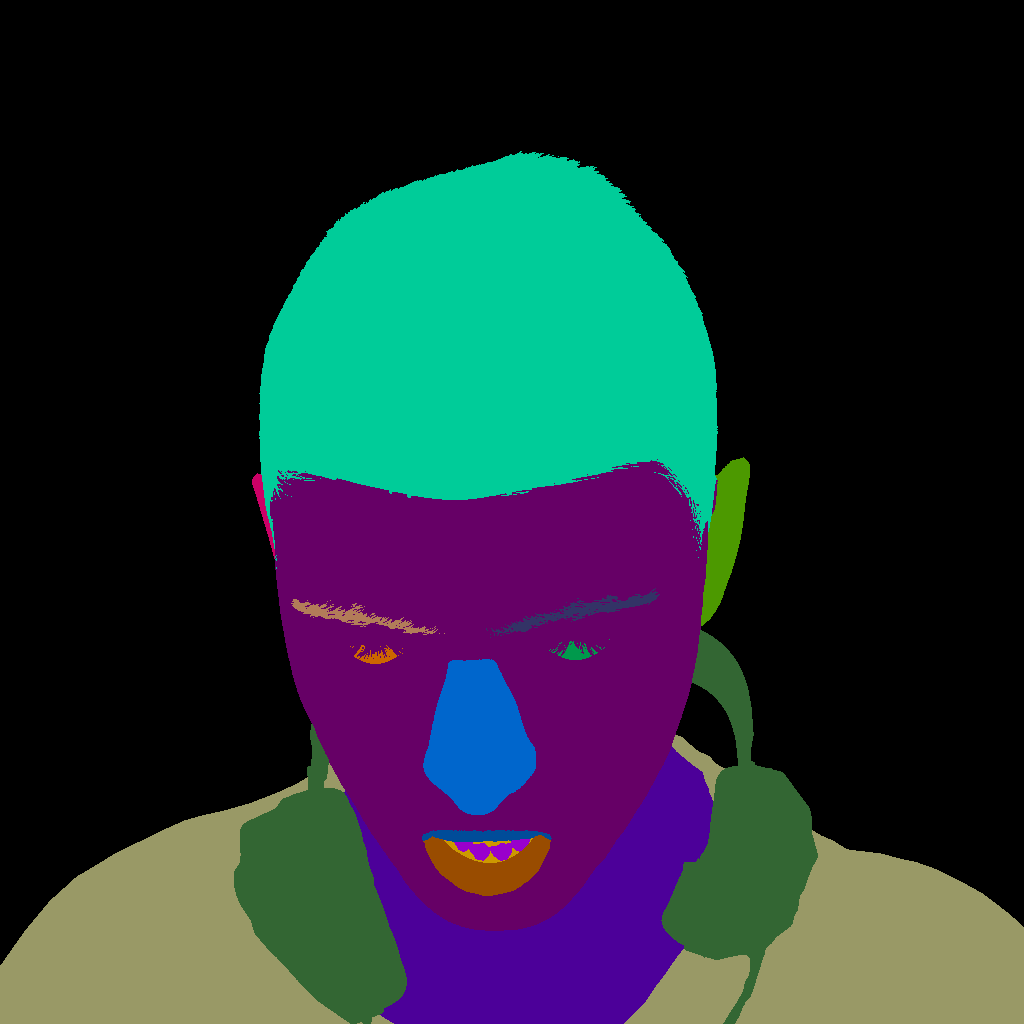} \\[-1mm]

\includegraphics[width=0.13\textwidth]{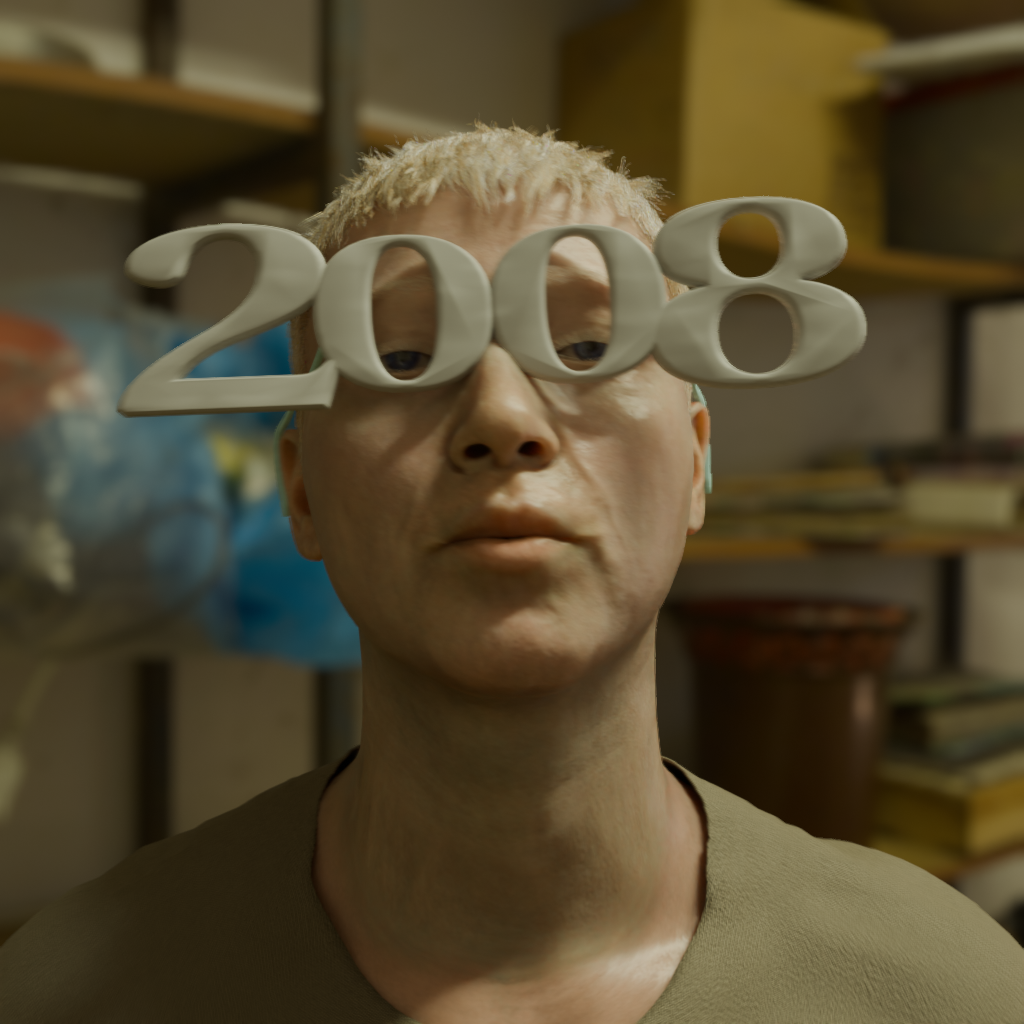} &
\includegraphics[width=0.13\textwidth]{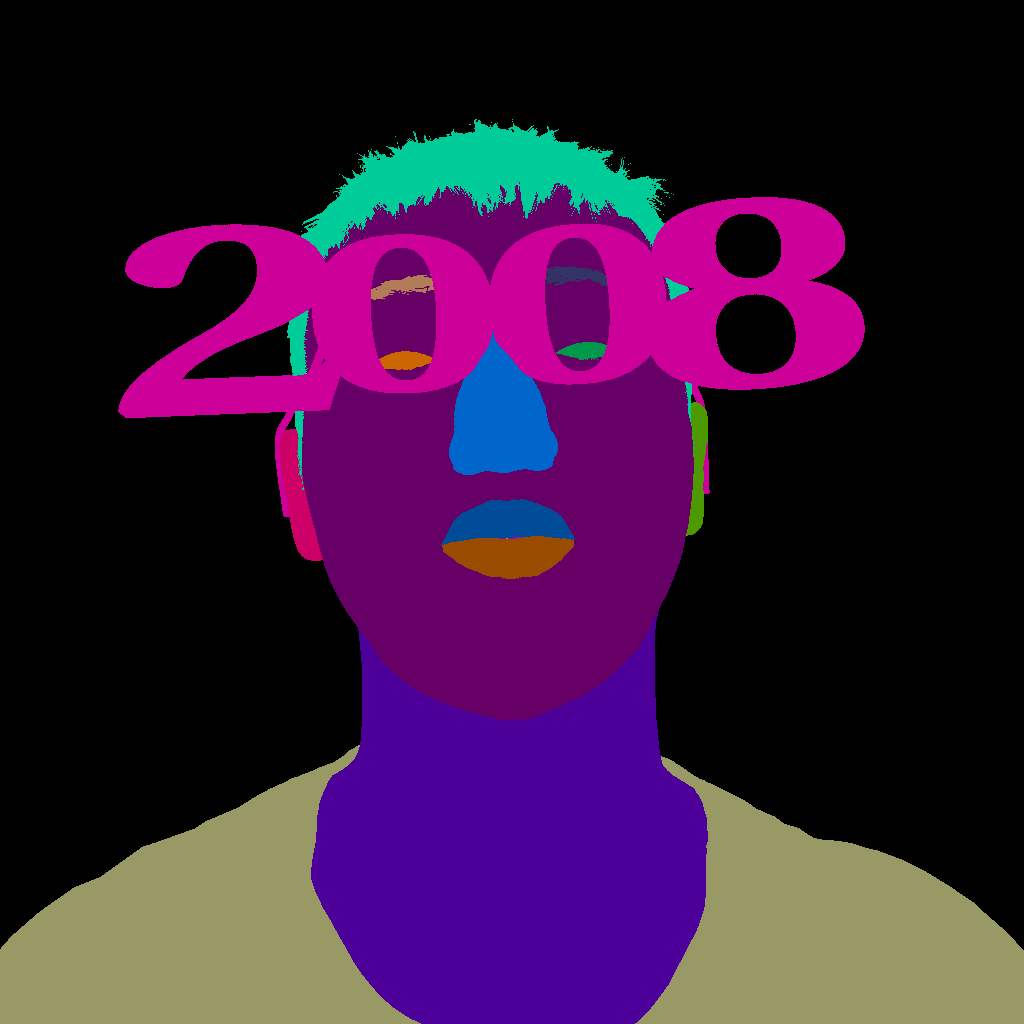} &
\includegraphics[width=0.13\textwidth]{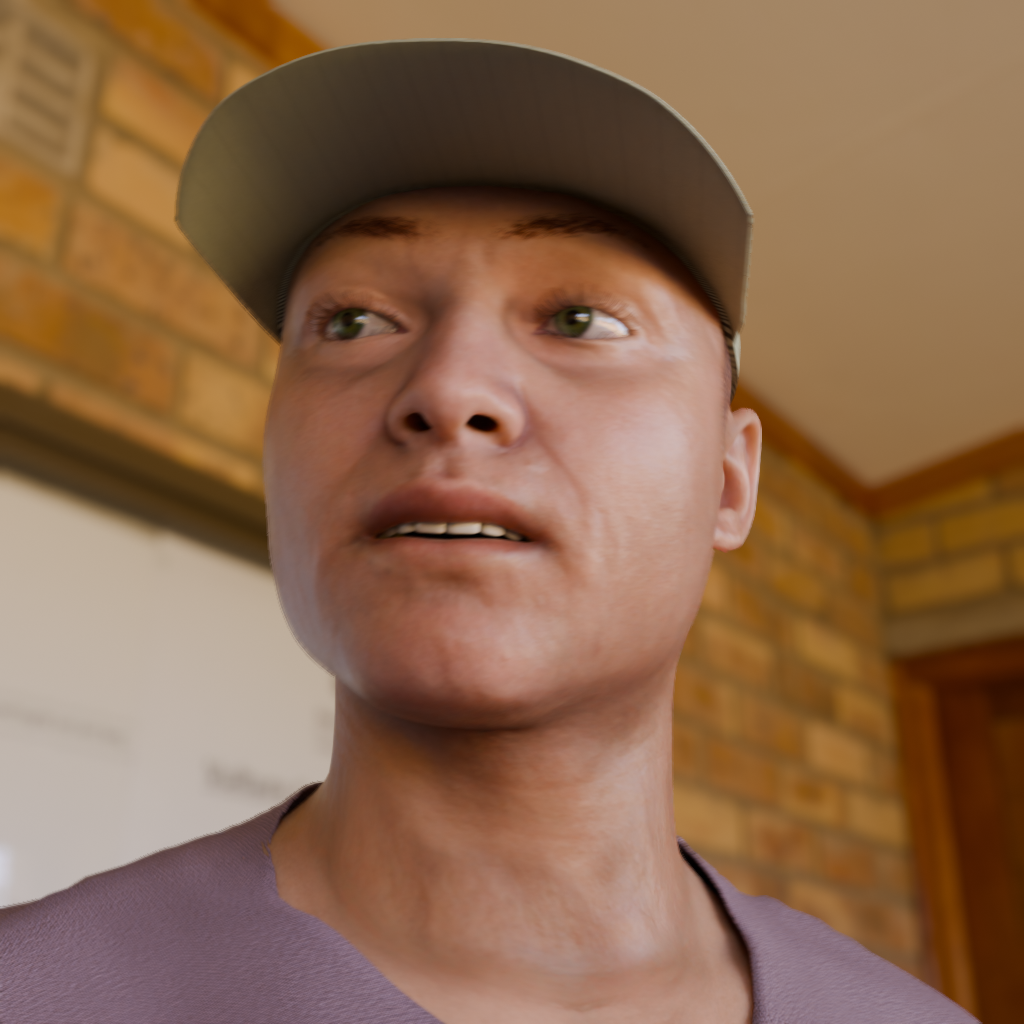} &
\includegraphics[width=0.13\textwidth]{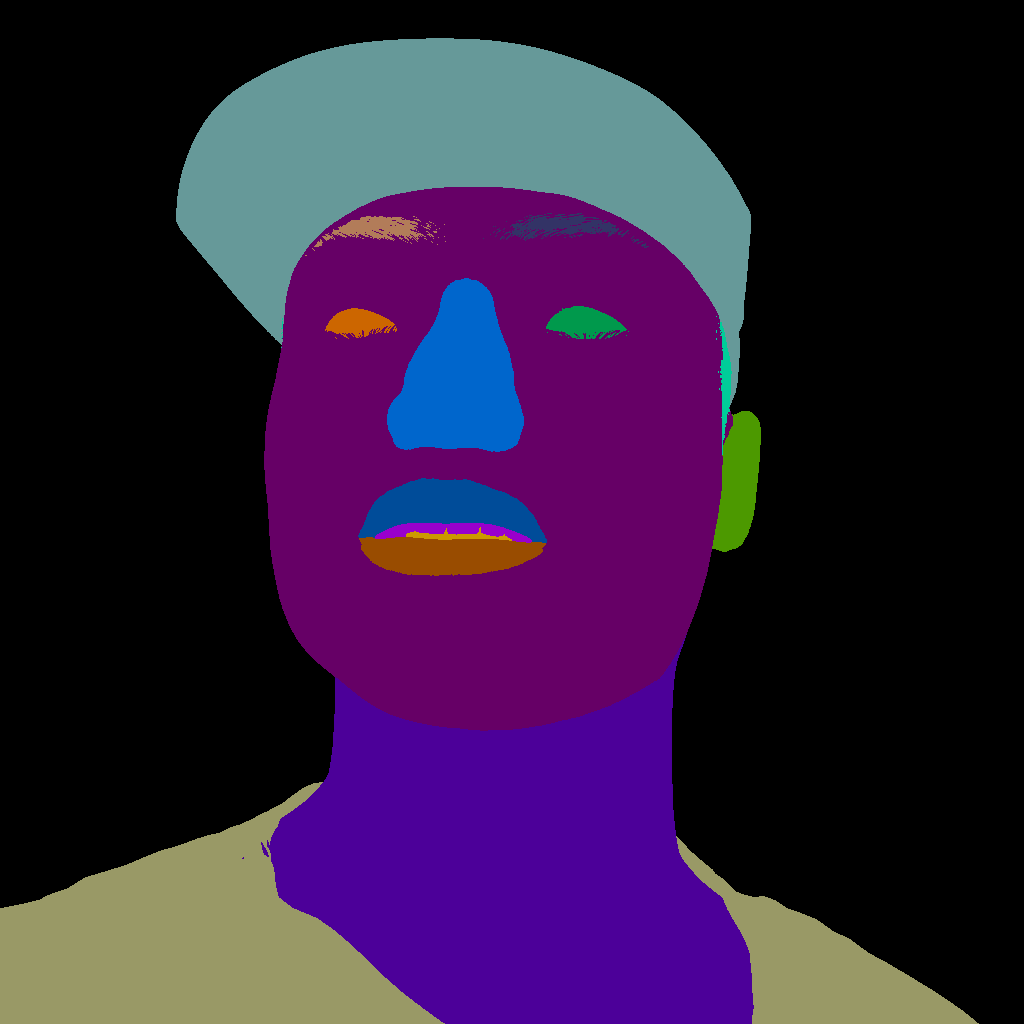} &
\includegraphics[width=0.13\textwidth]{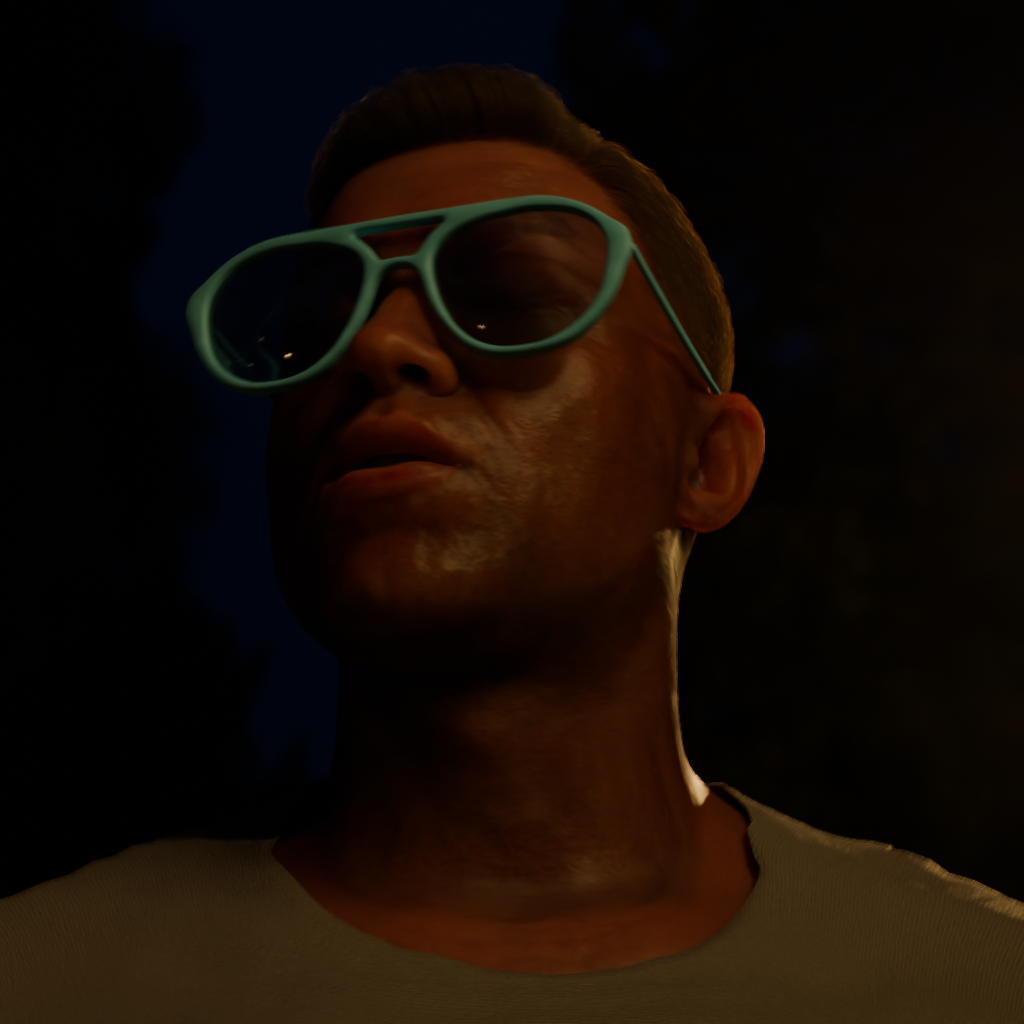} &
\includegraphics[width=0.13\textwidth]{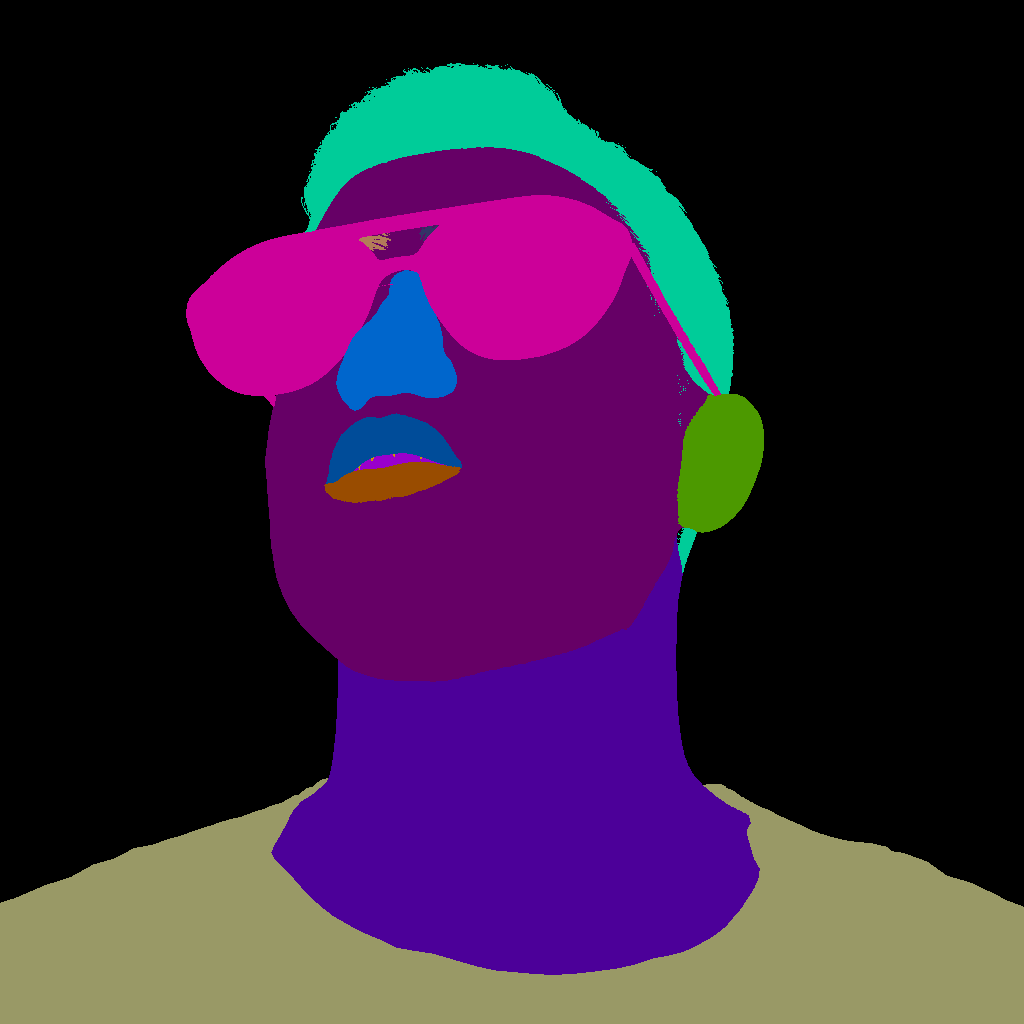} \\[-1mm]

\includegraphics[width=0.13\textwidth]{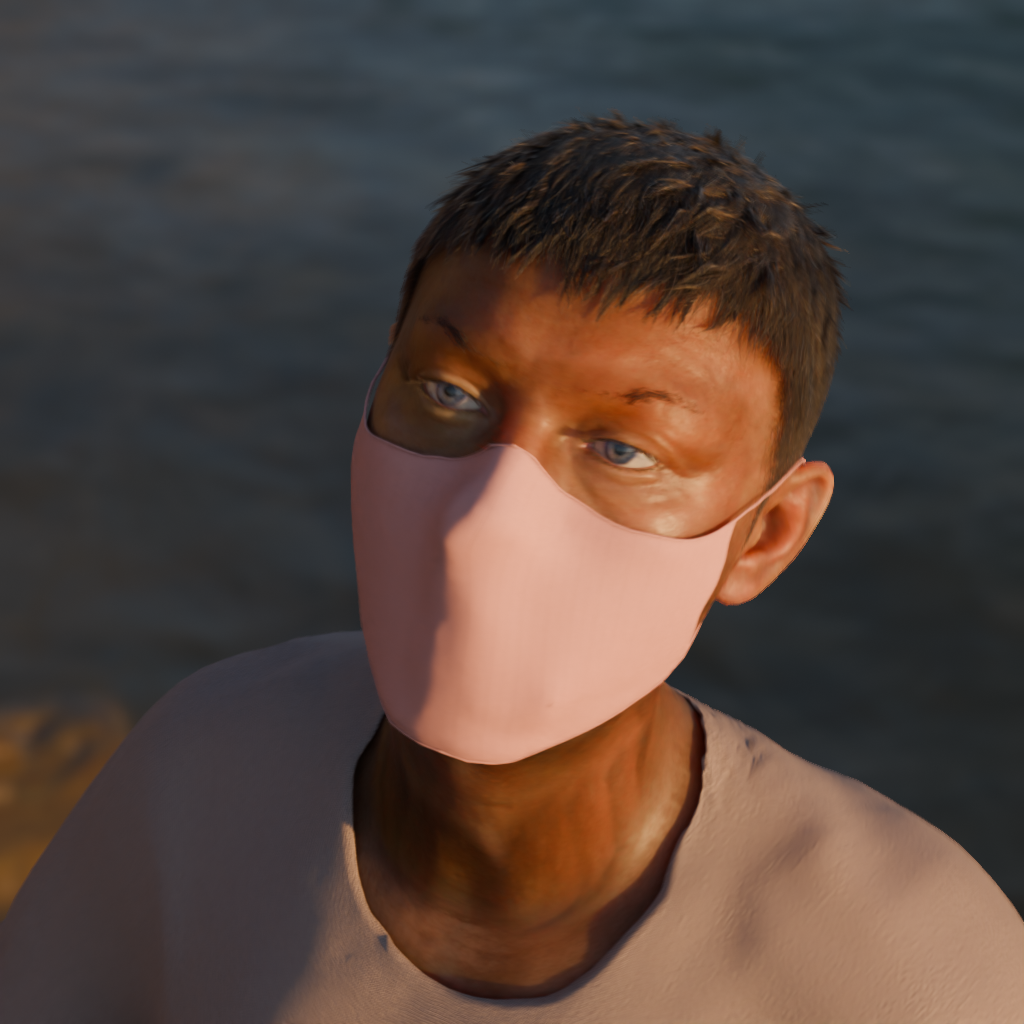} &
\includegraphics[width=0.13\textwidth]{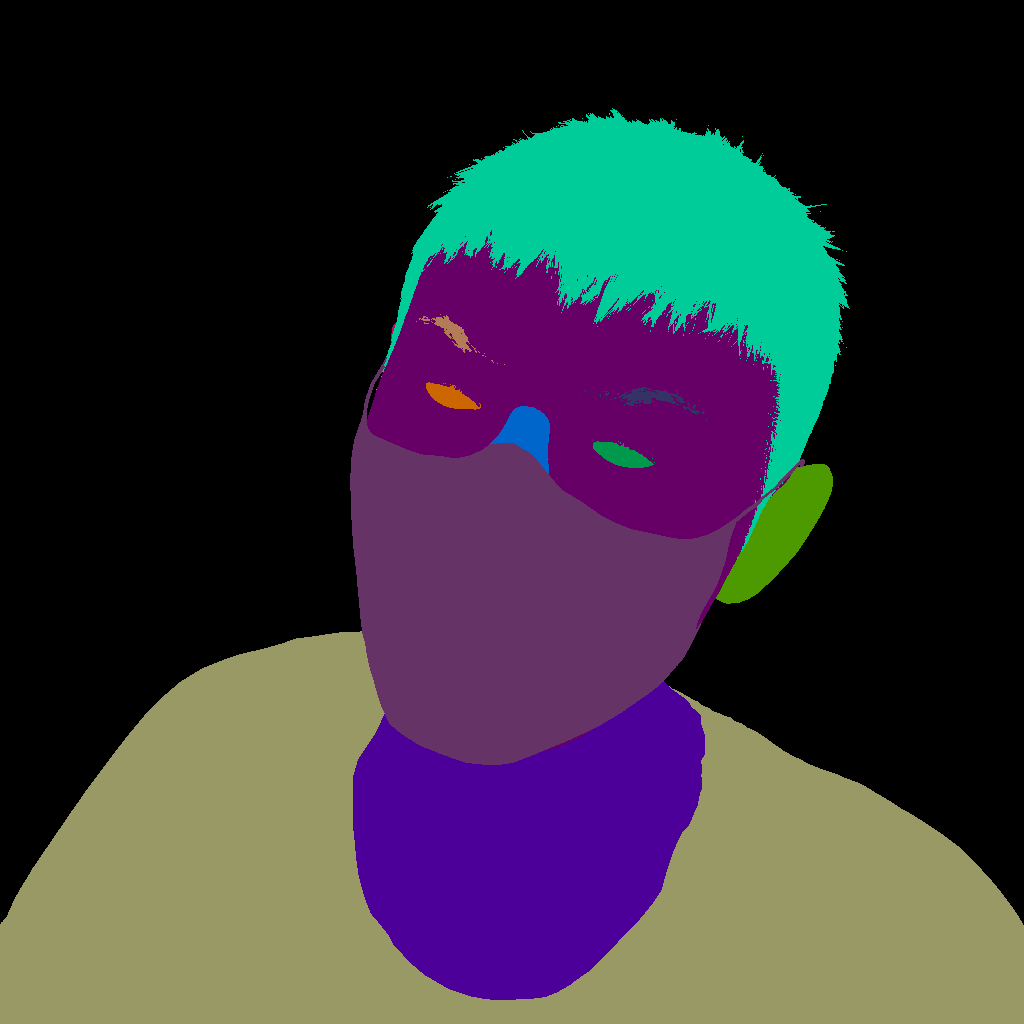} &
\includegraphics[width=0.13\textwidth]{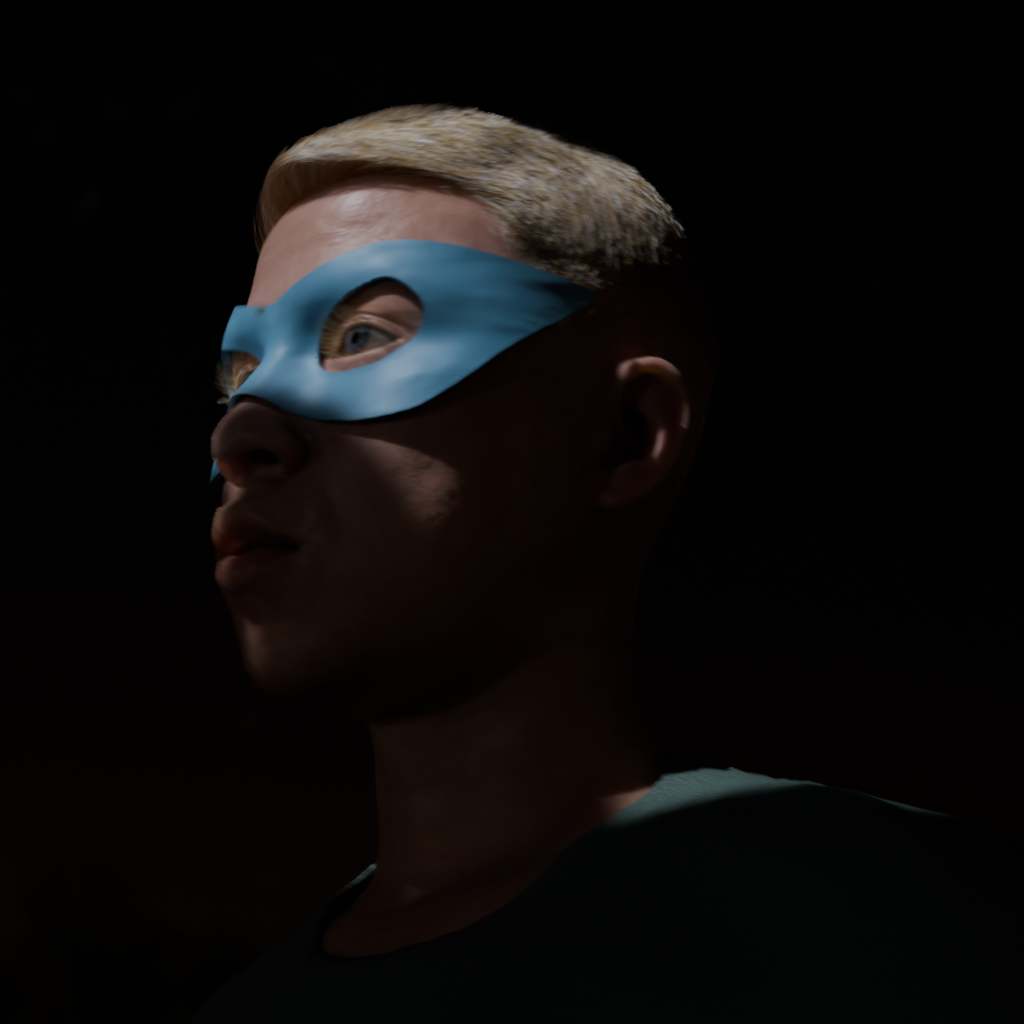} &
\includegraphics[width=0.13\textwidth]{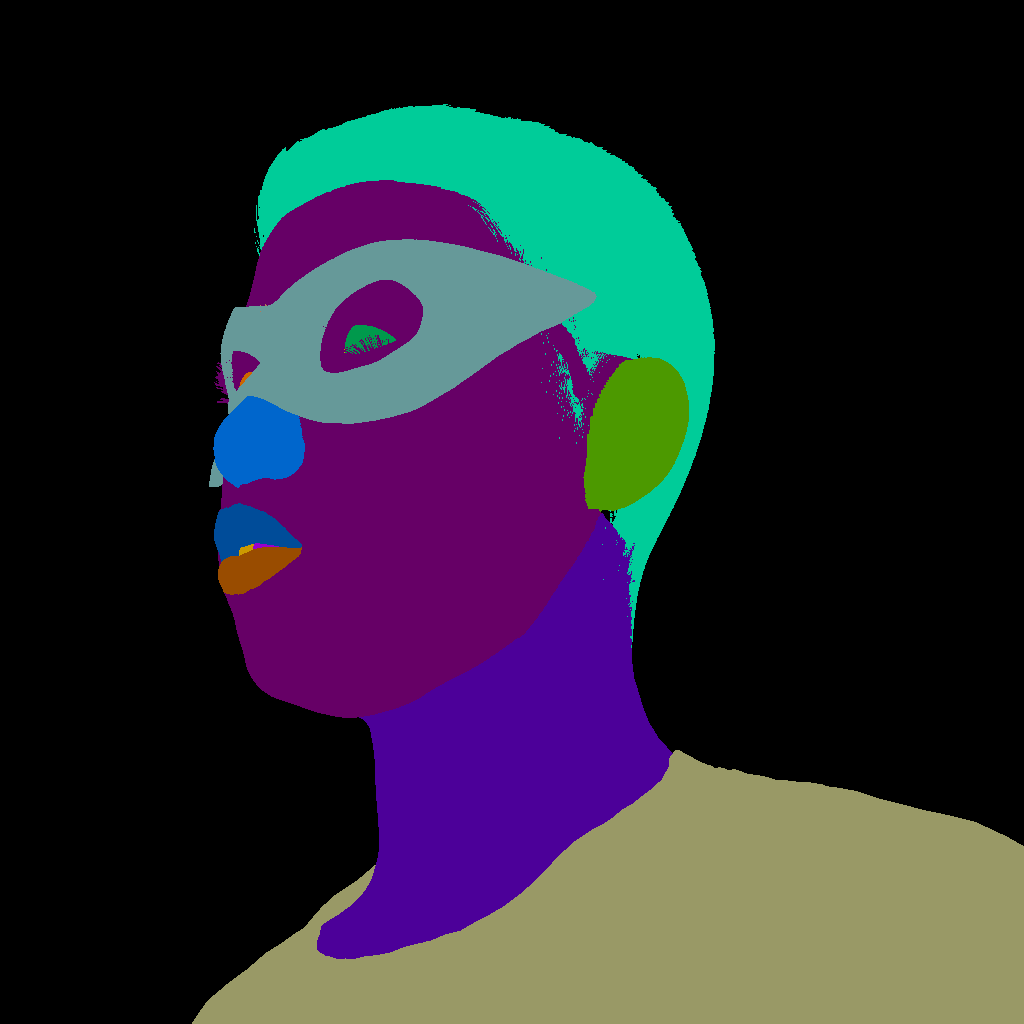} &
\includegraphics[width=0.13\textwidth]{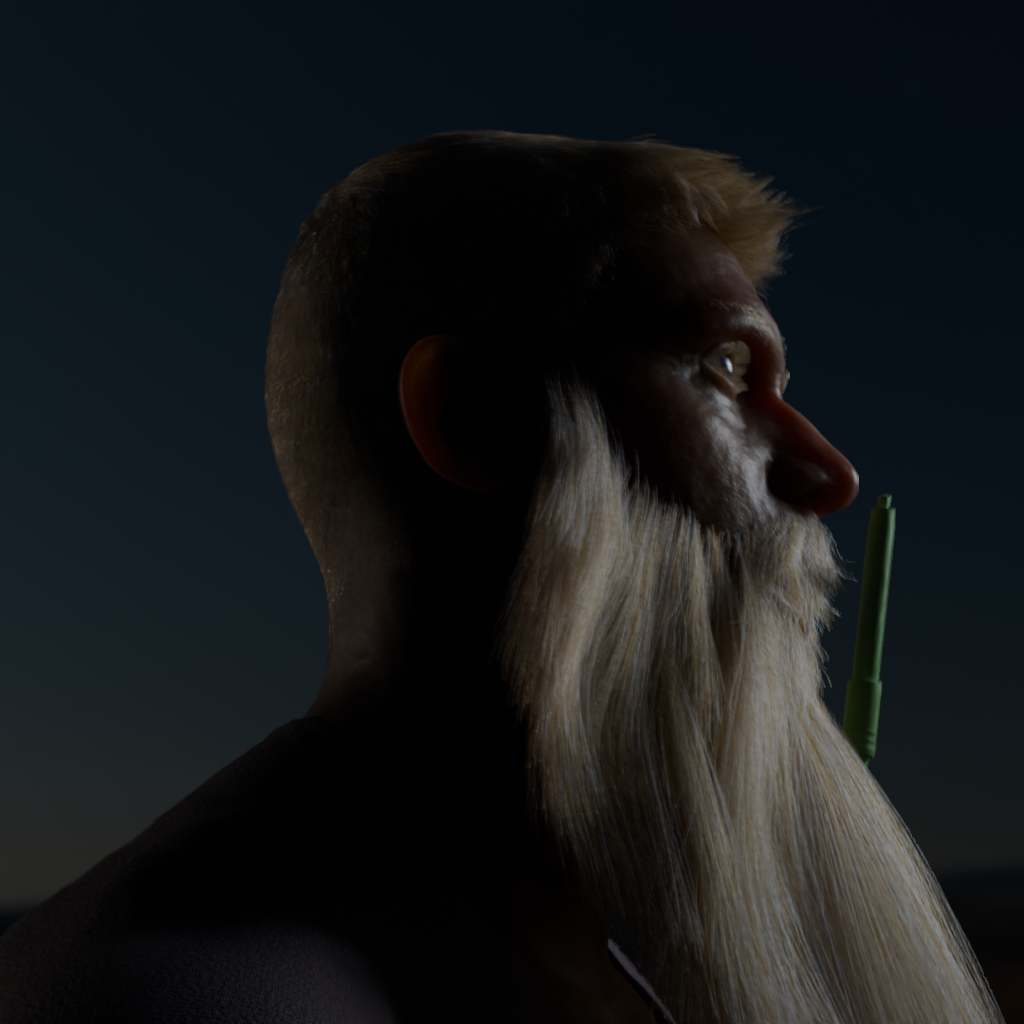} &
\includegraphics[width=0.13\textwidth]{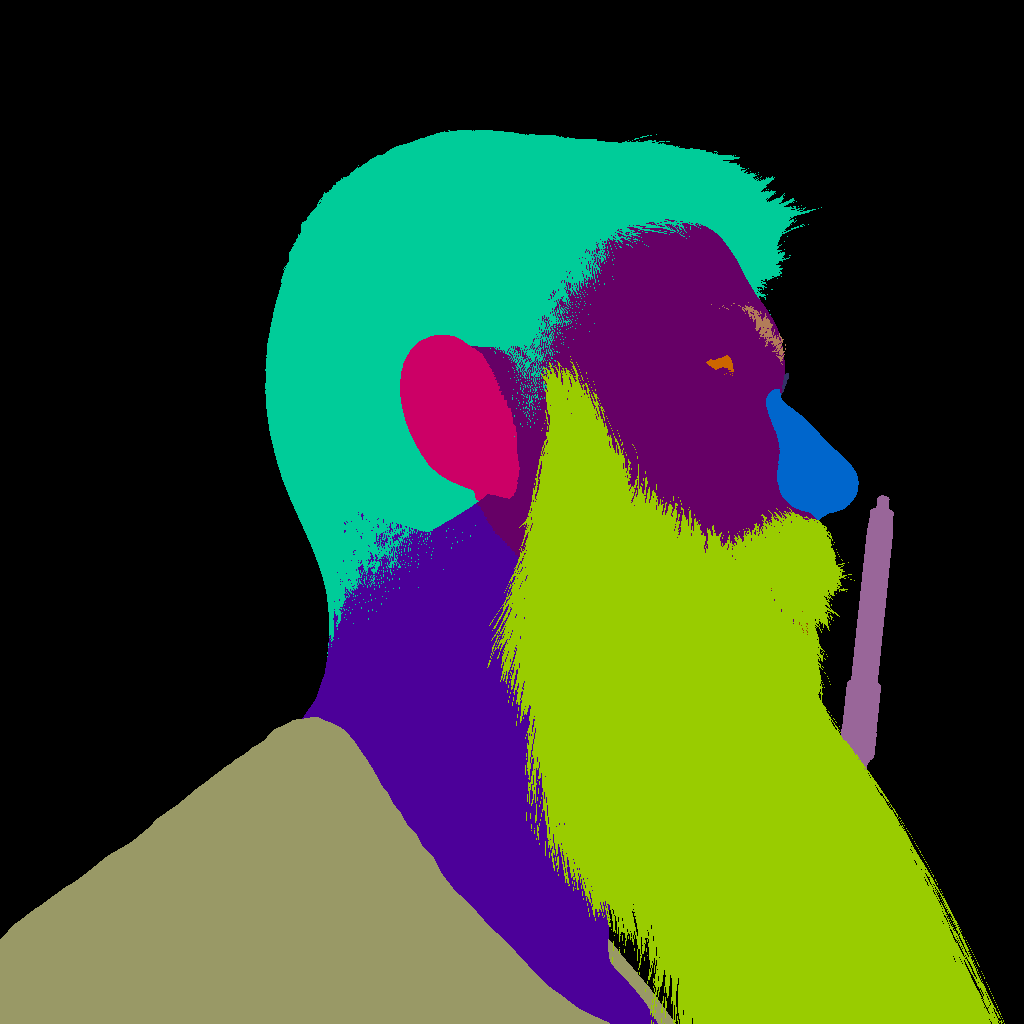} \\

\includegraphics[width=0.13\textwidth]{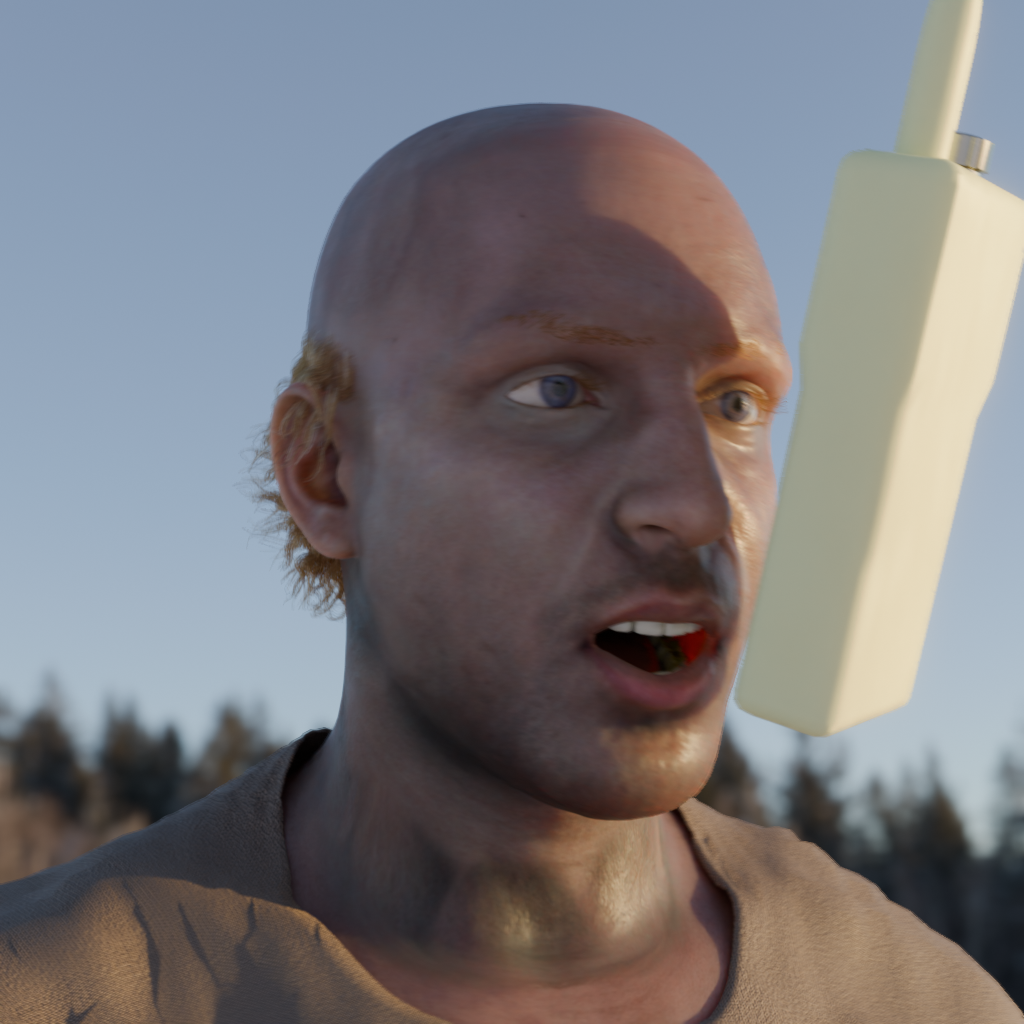} &
\includegraphics[width=0.13\textwidth]{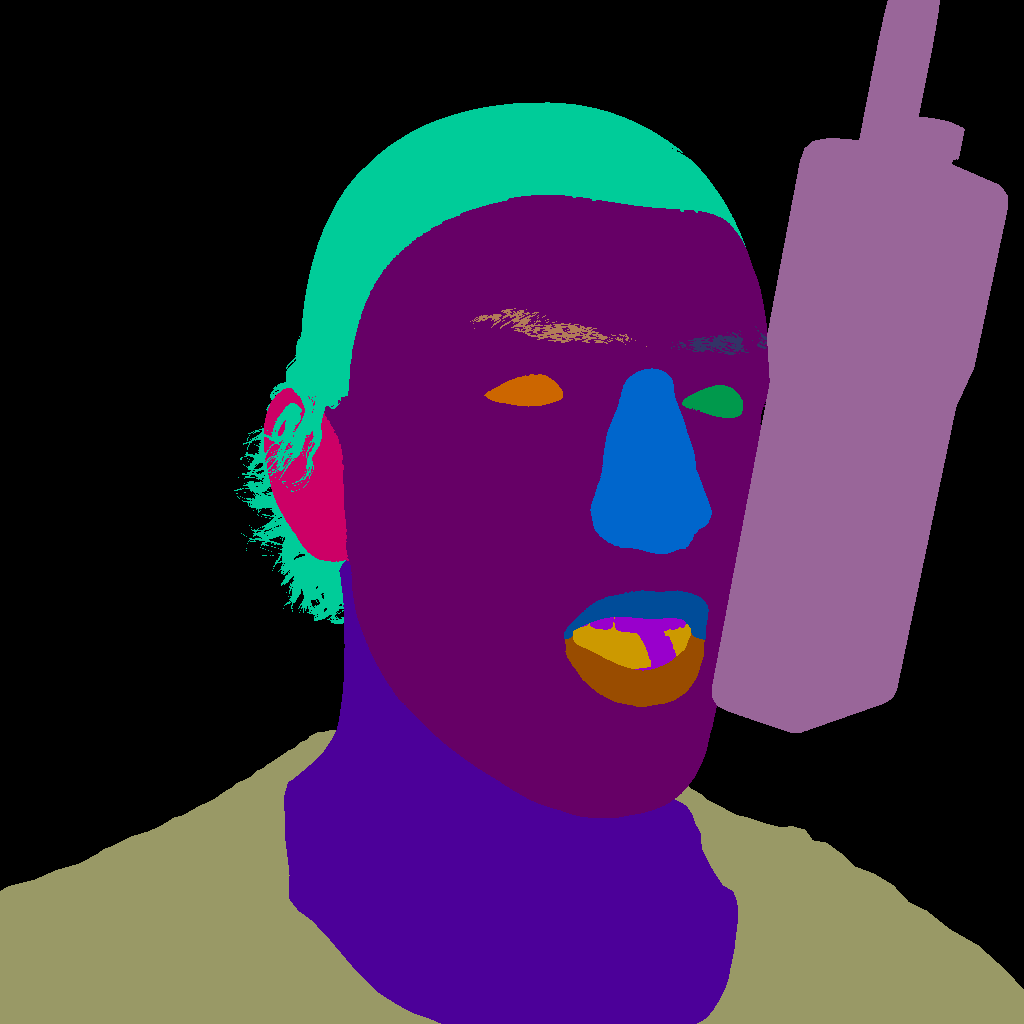} &
\includegraphics[width=0.13\textwidth]{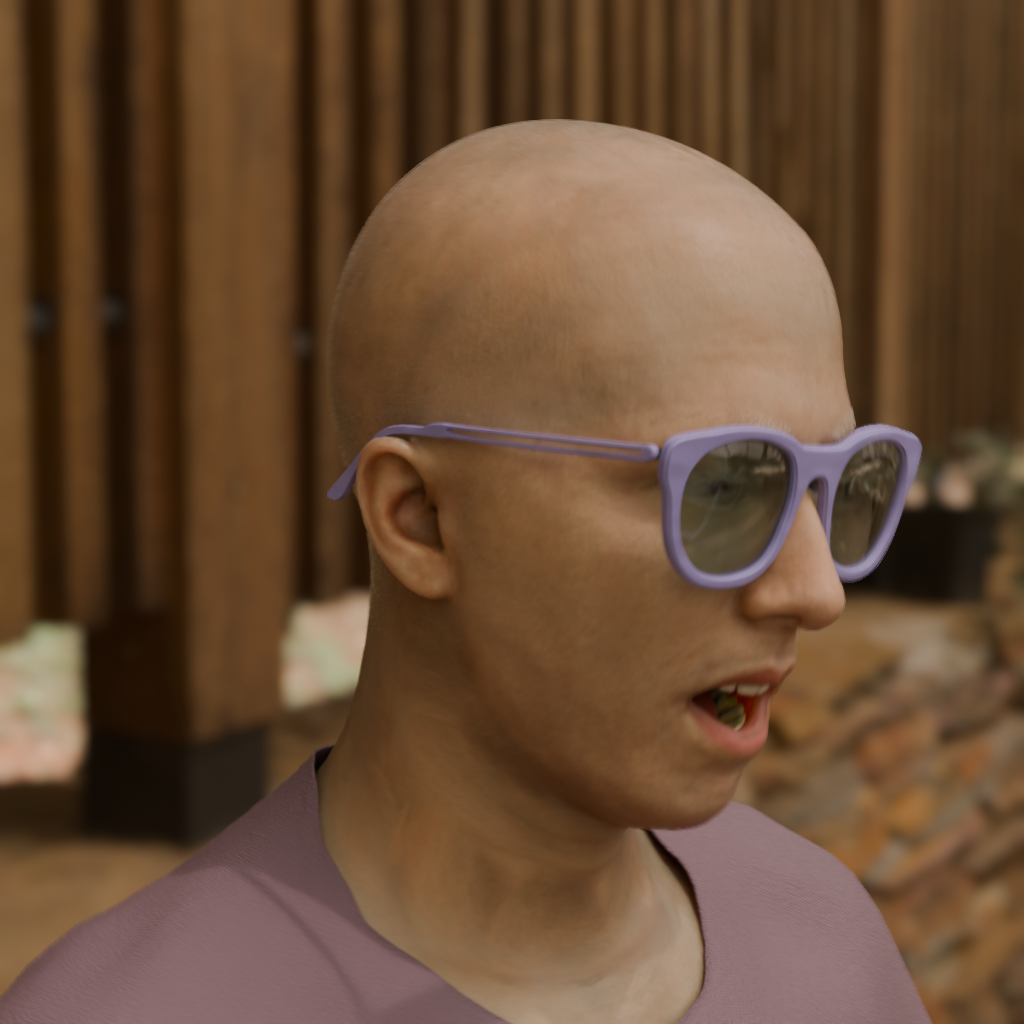} &
\includegraphics[width=0.13\textwidth]{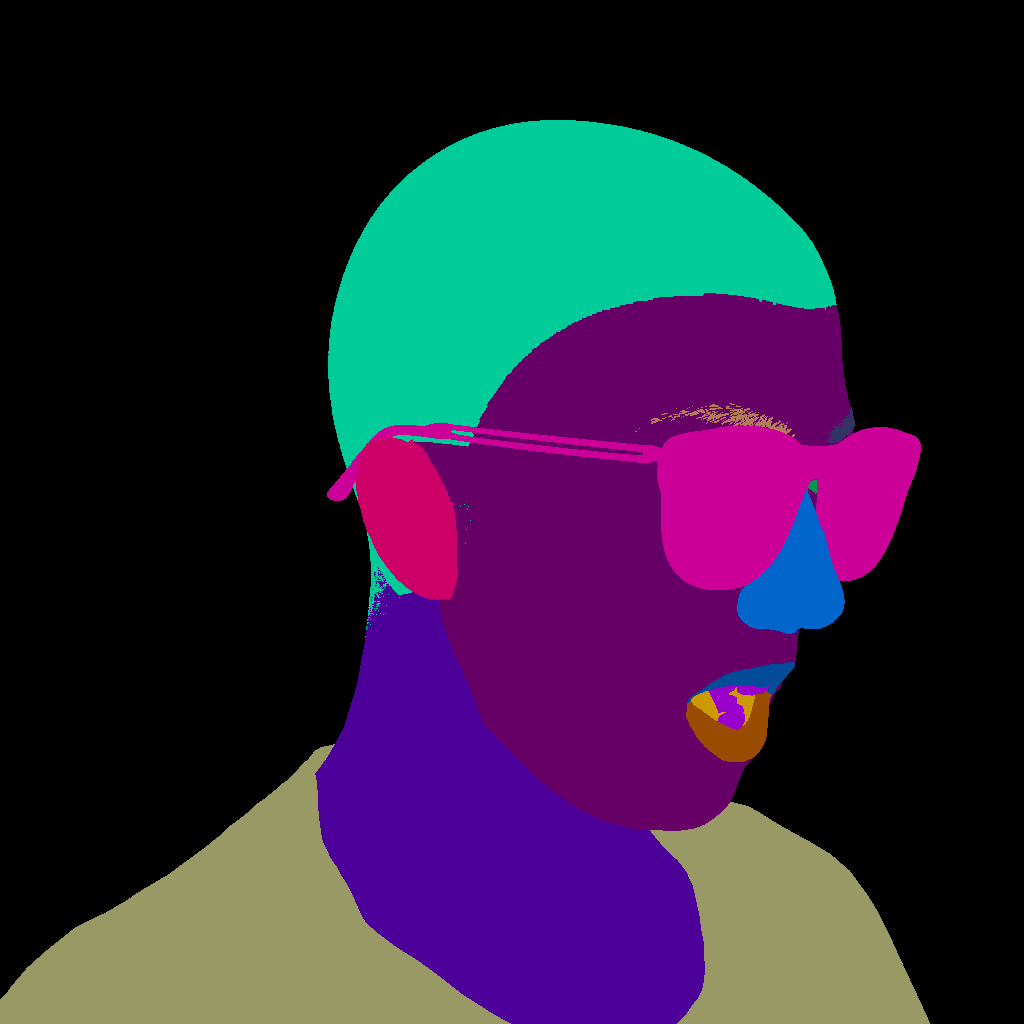} &
\includegraphics[width=0.13\textwidth]{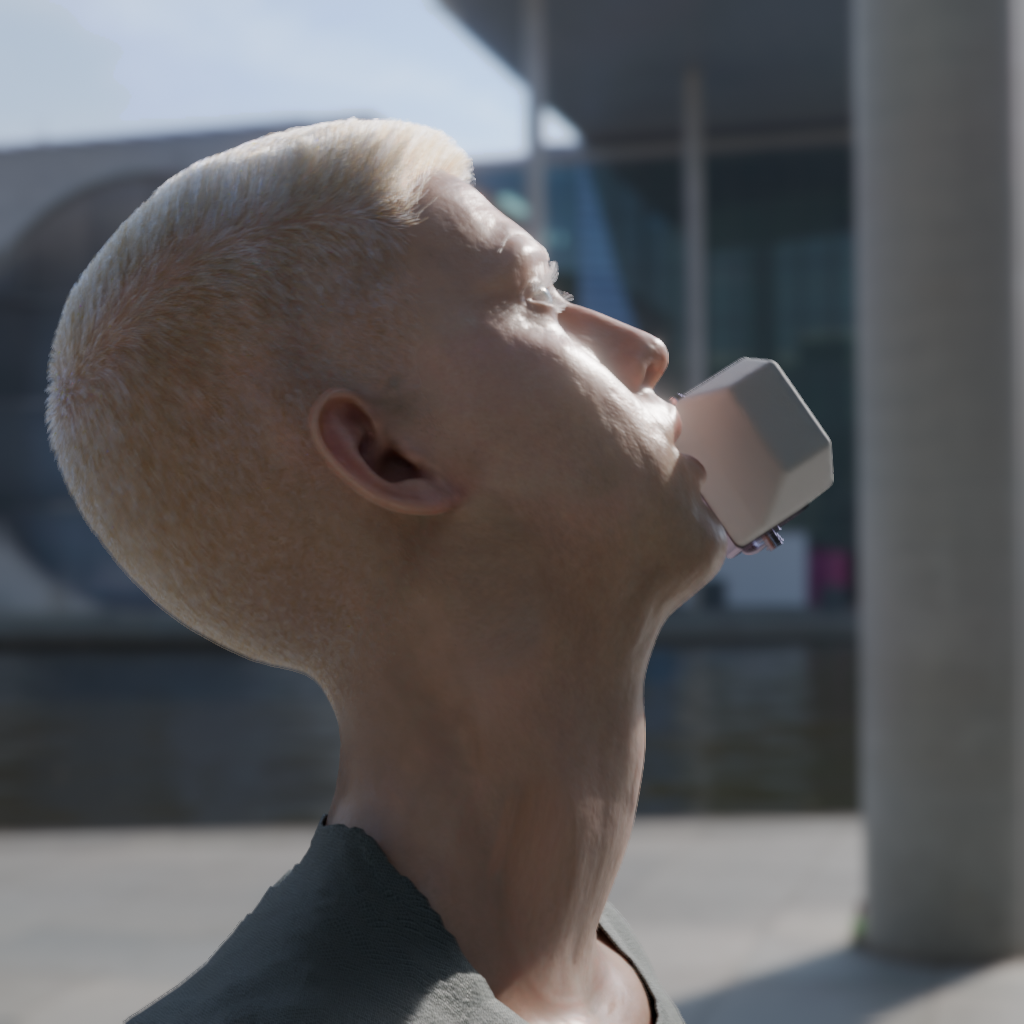} &
\includegraphics[width=0.13\textwidth]{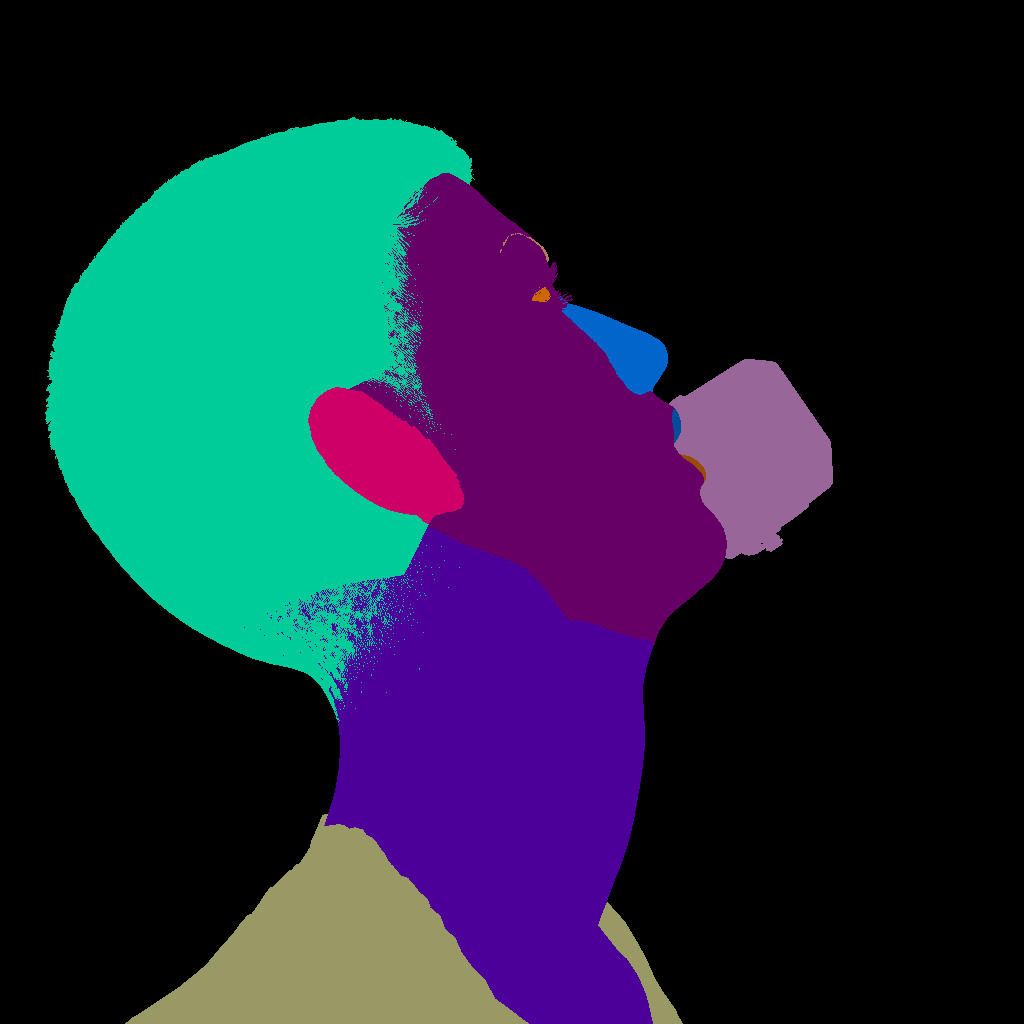} \\[-1mm]

\includegraphics[width=0.13\textwidth]{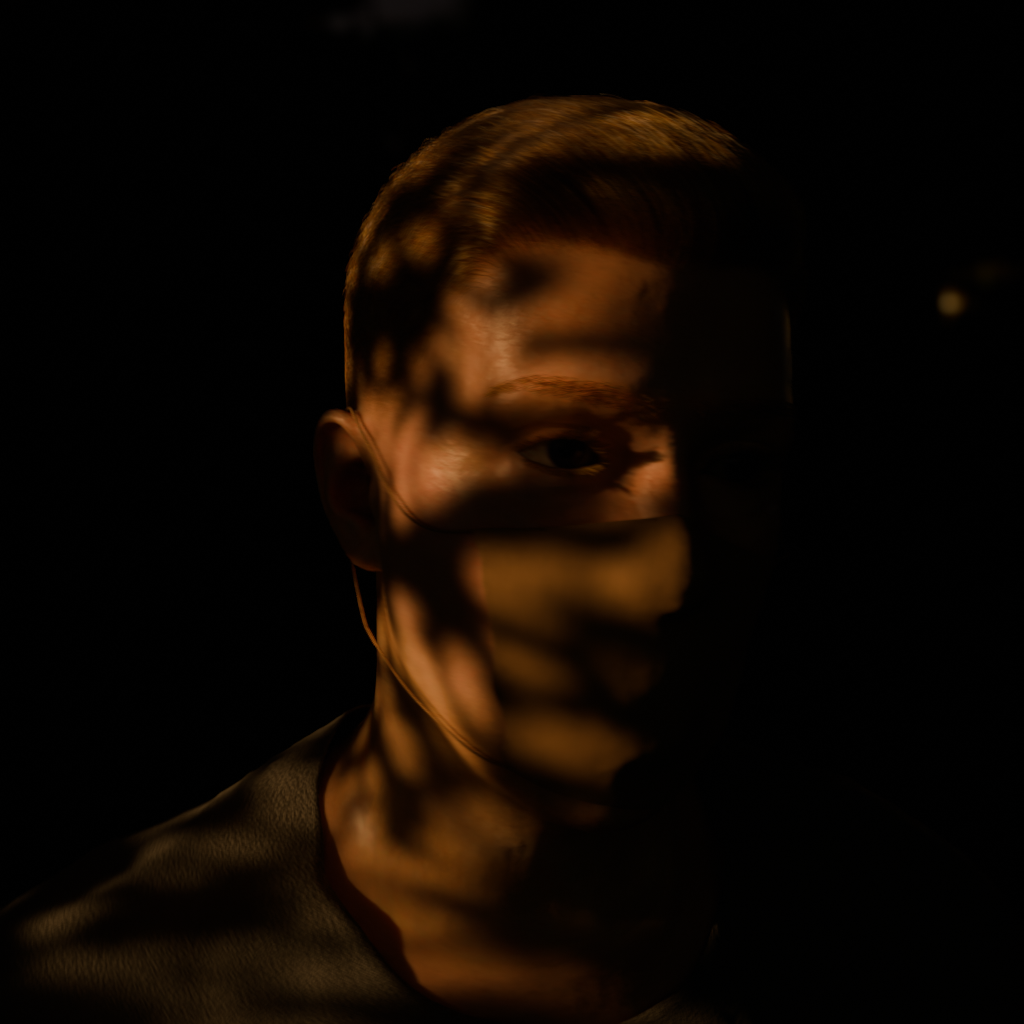} &
\includegraphics[width=0.13\textwidth]{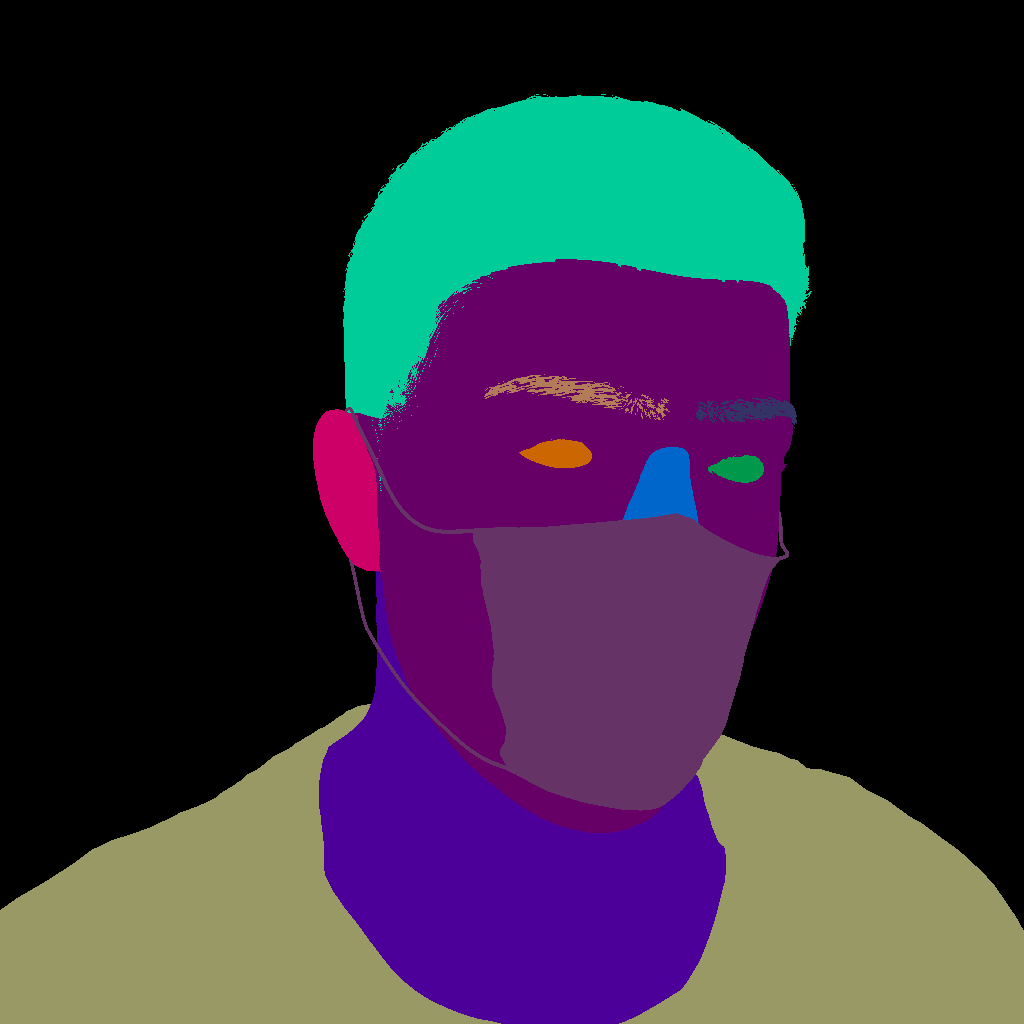} &
\includegraphics[width=0.13\textwidth]{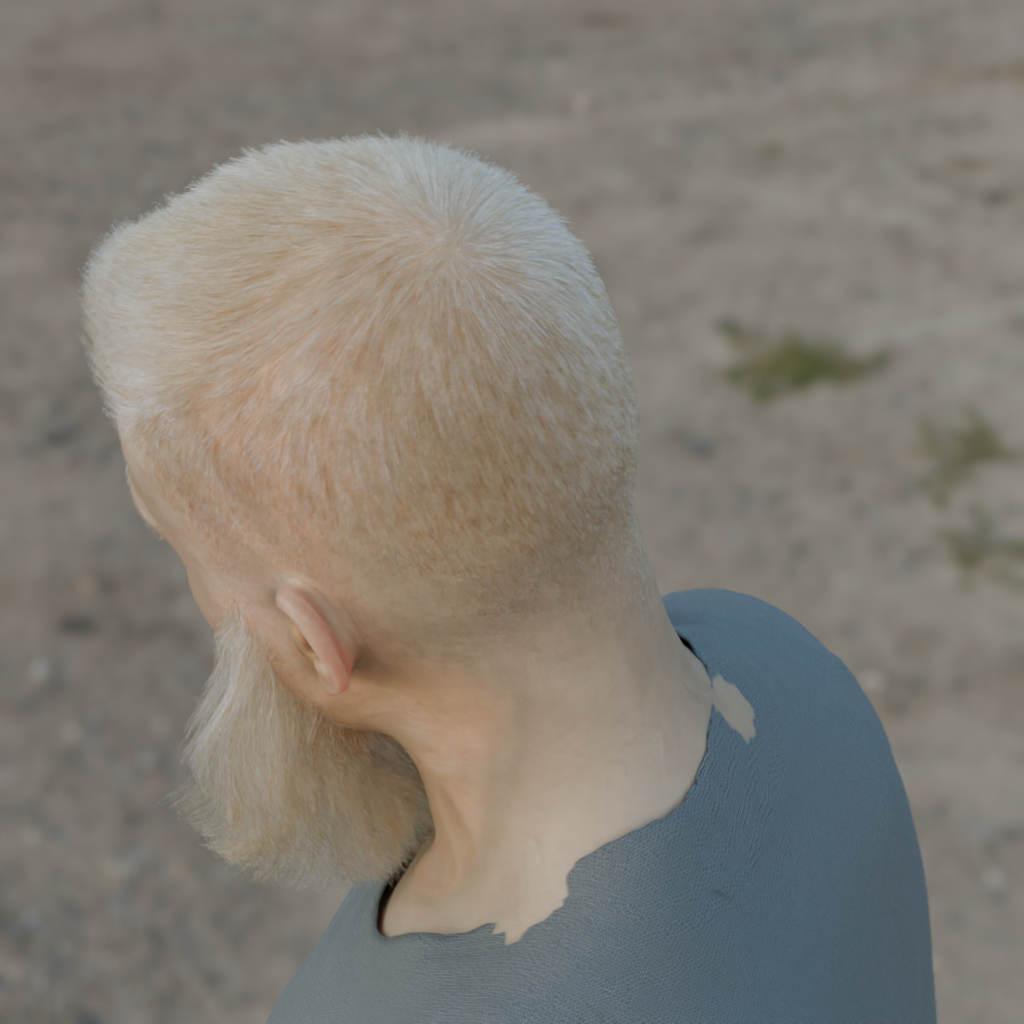} &
\includegraphics[width=0.13\textwidth]{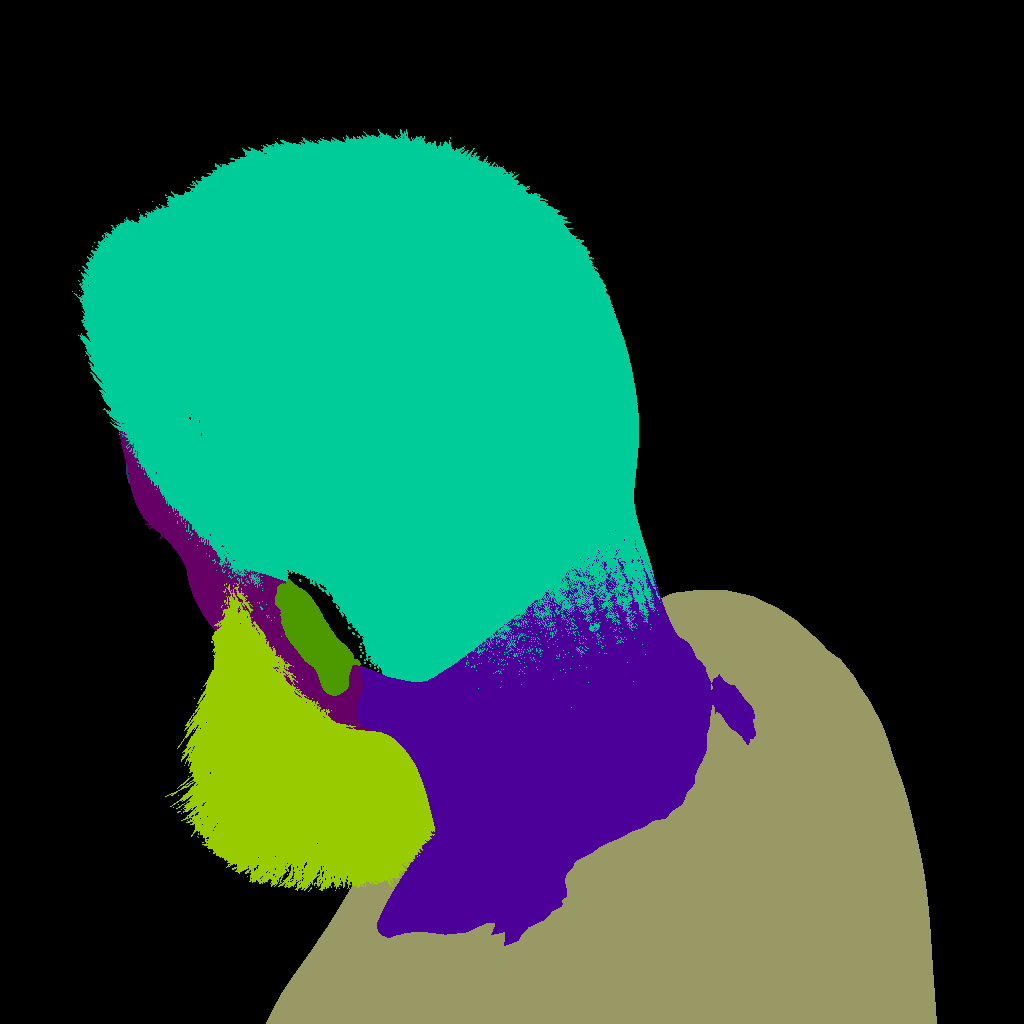} &
\includegraphics[width=0.13\textwidth]{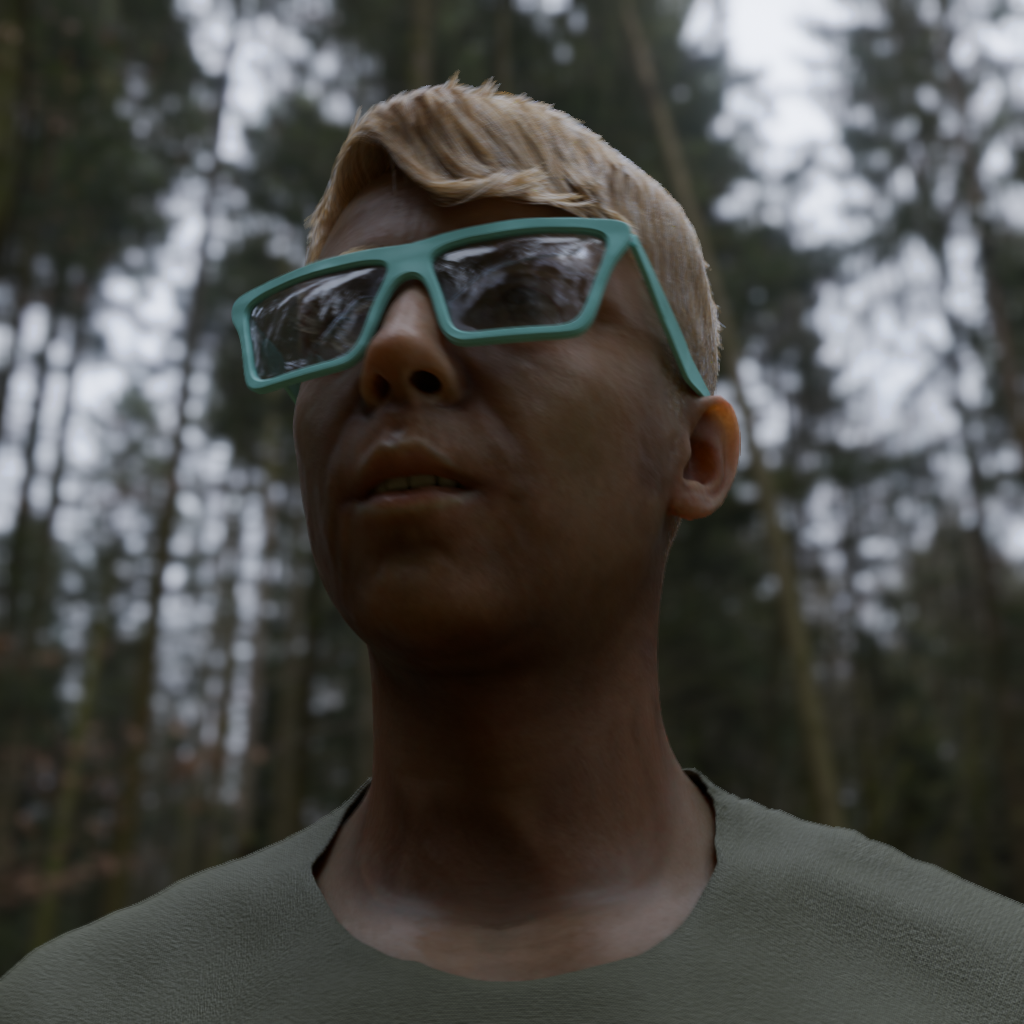} &
\includegraphics[width=0.13\textwidth]{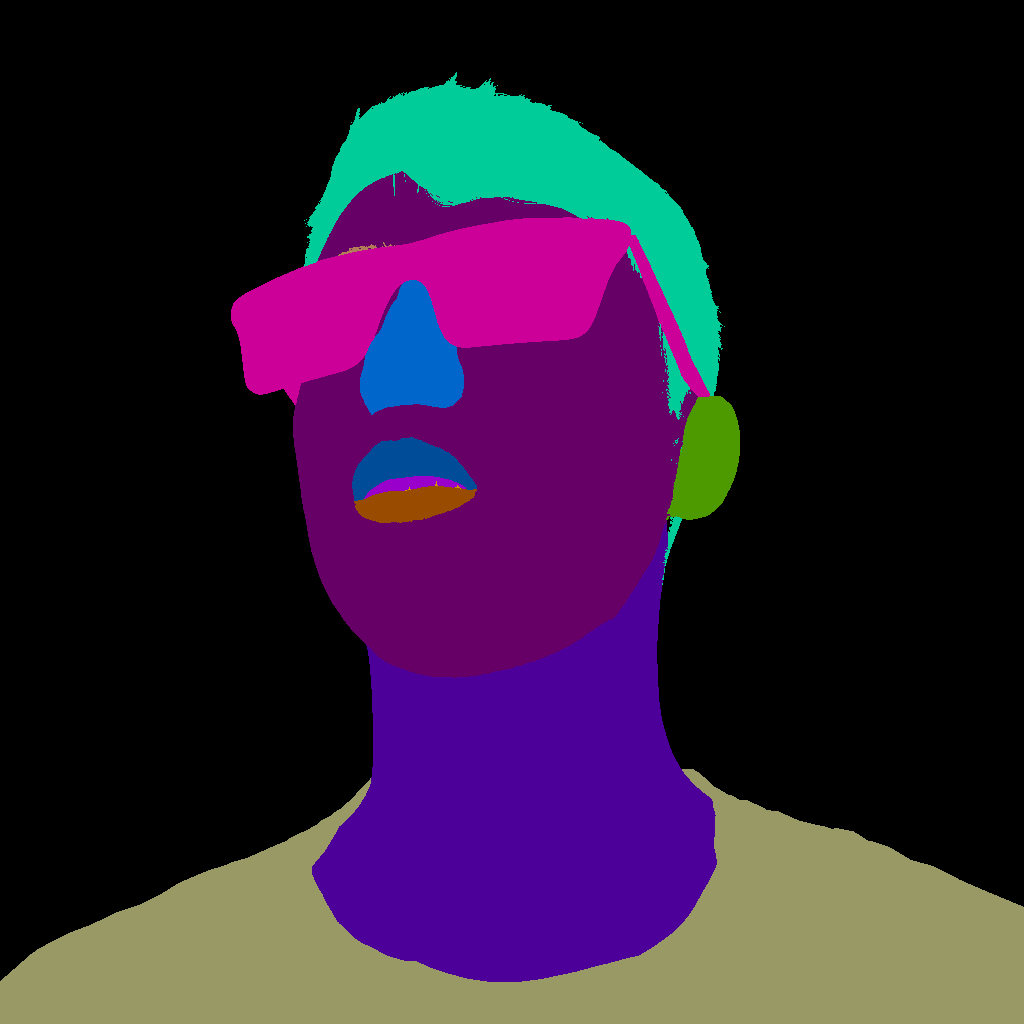} \\[-1mm]

\includegraphics[width=0.13\textwidth]{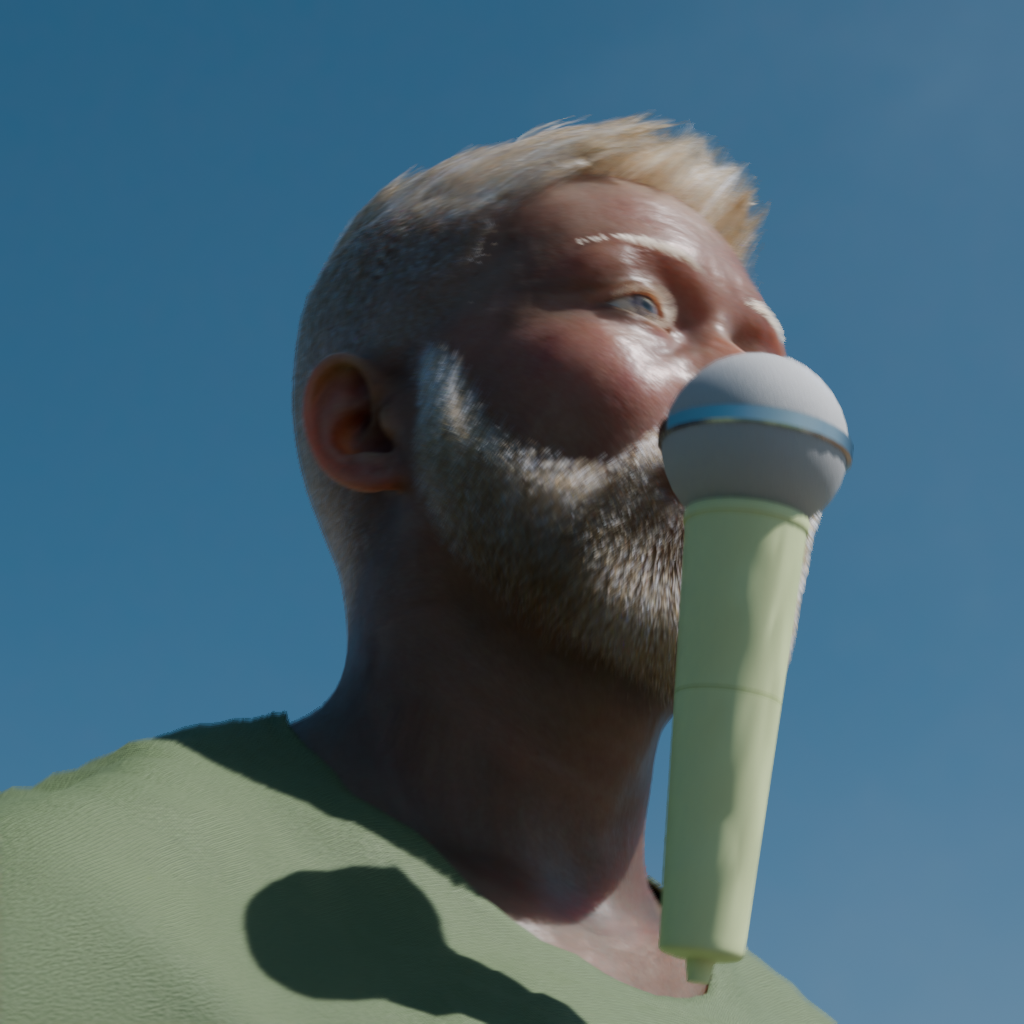} &
\includegraphics[width=0.13\textwidth]{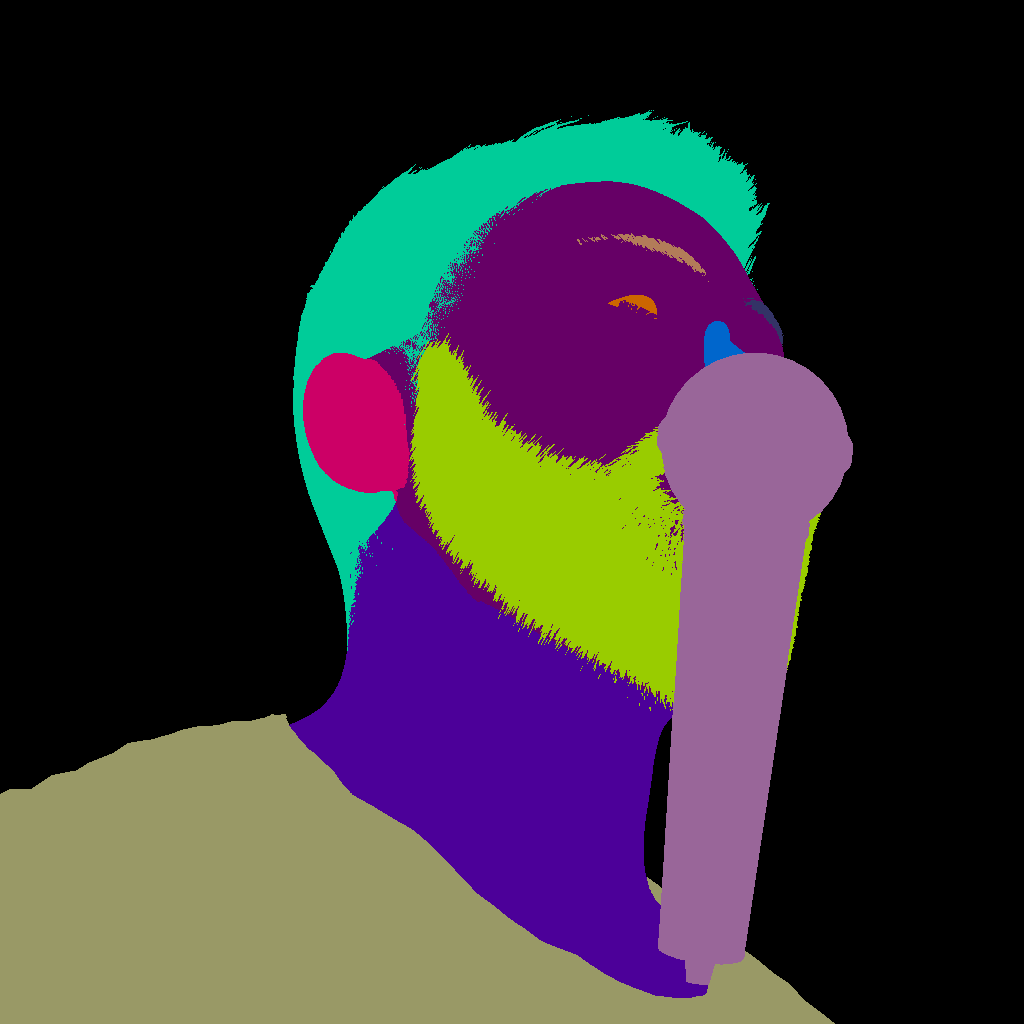} &
\includegraphics[width=0.13\textwidth]{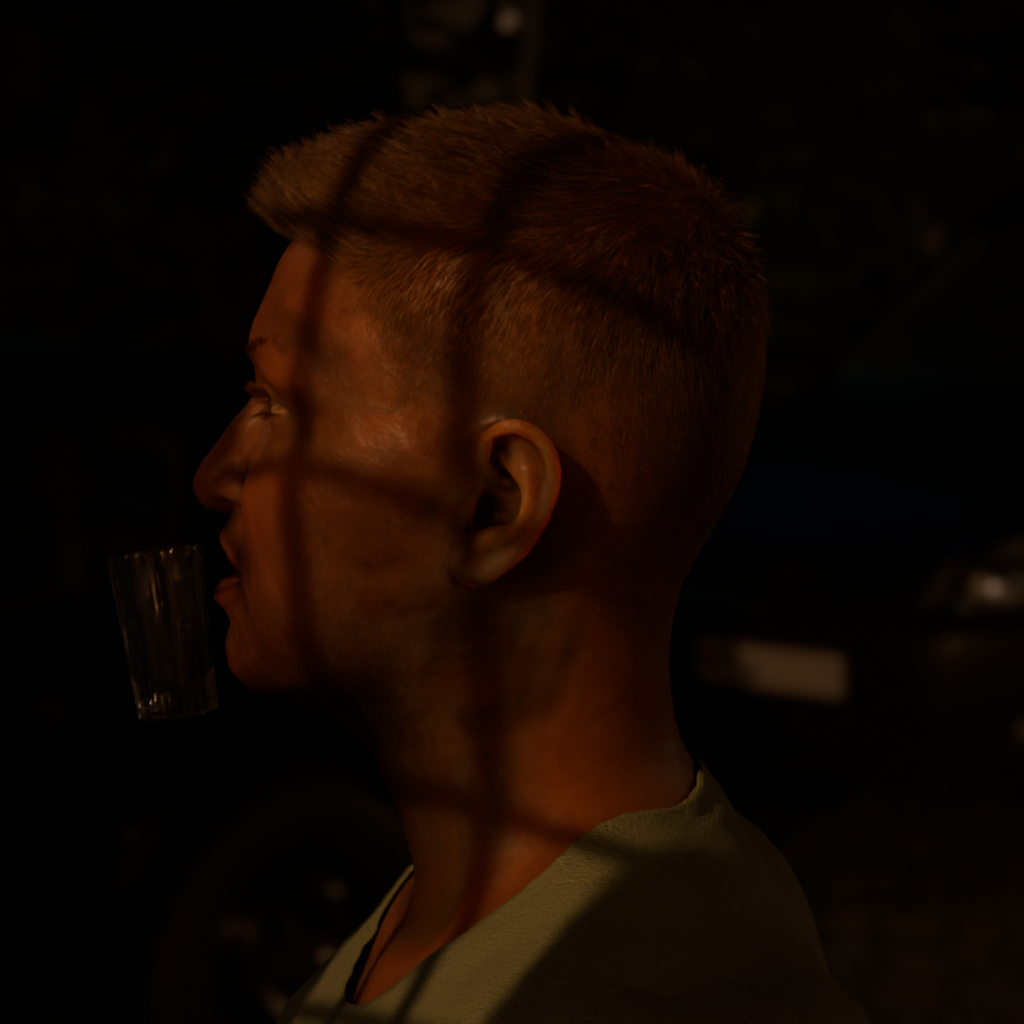} &
\includegraphics[width=0.13\textwidth]{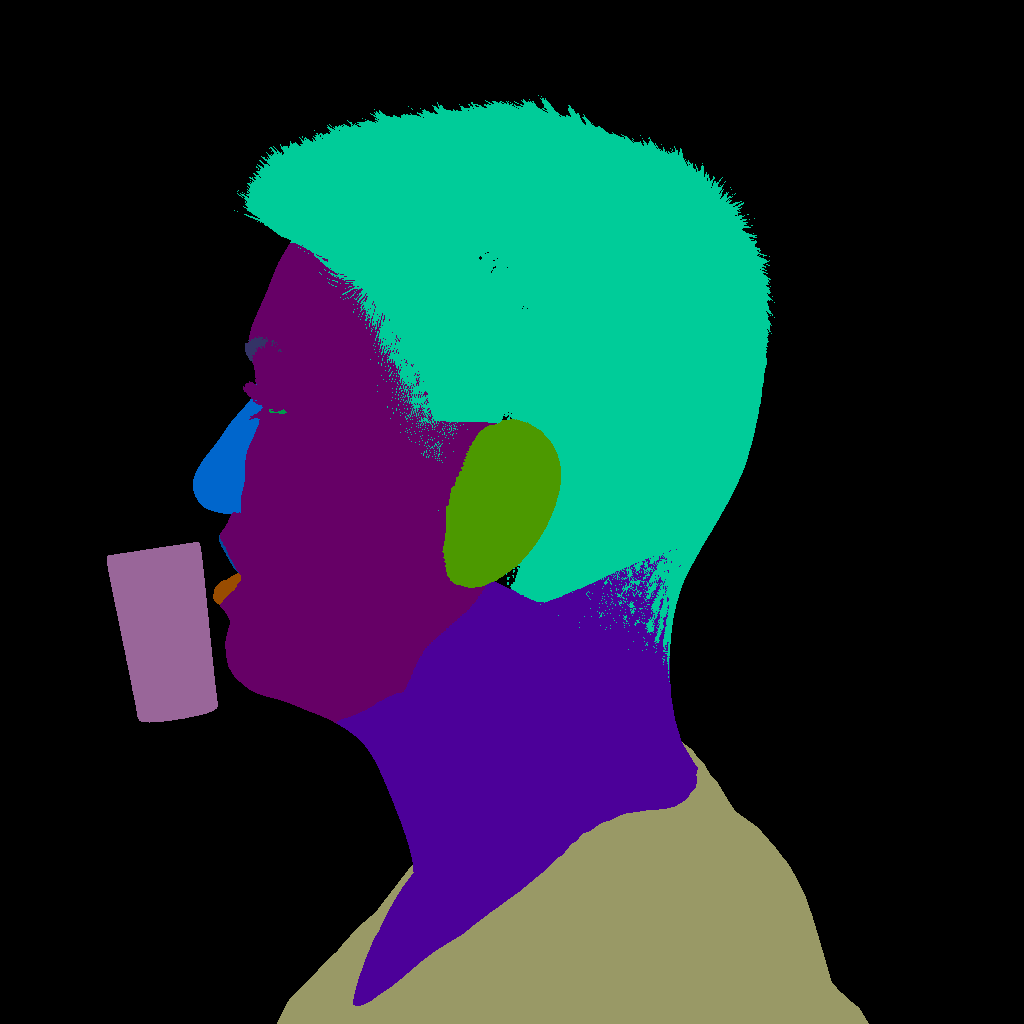} &
\includegraphics[width=0.13\textwidth]{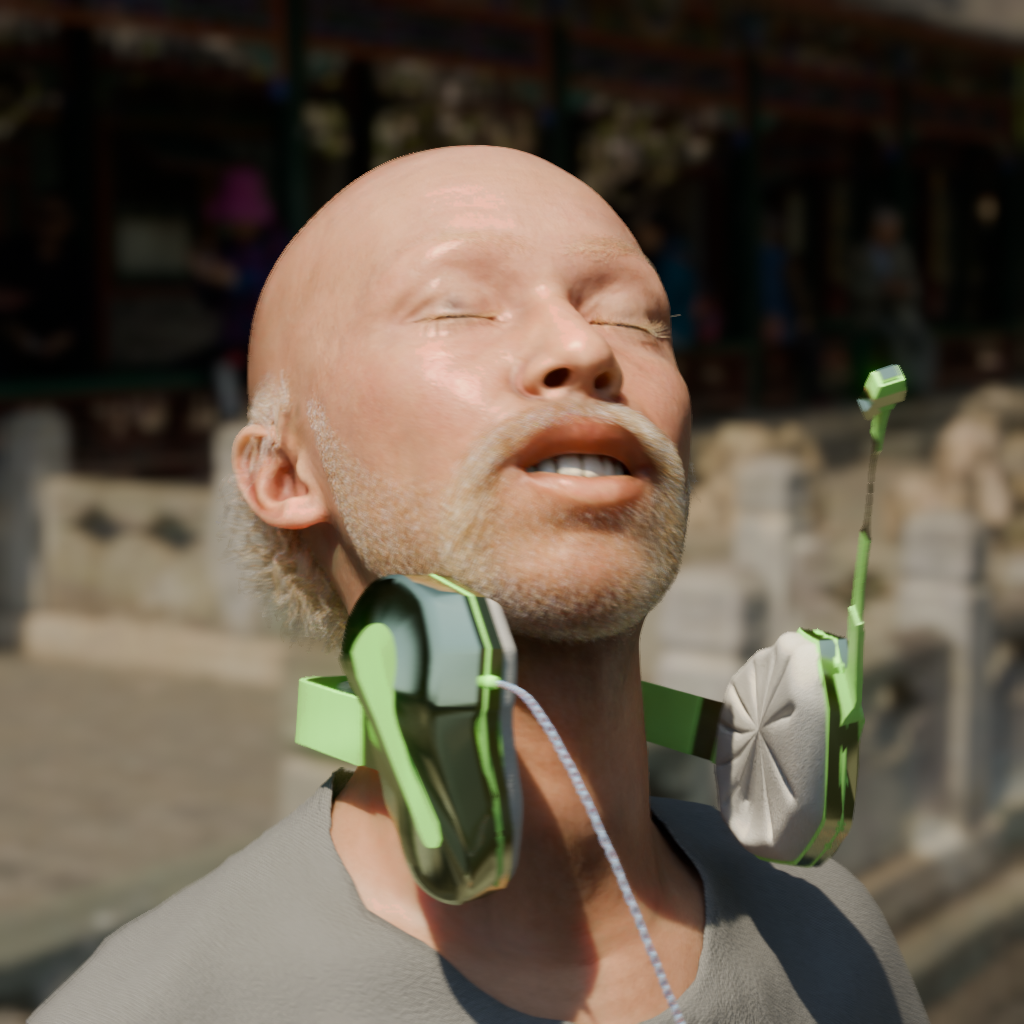} &
\includegraphics[width=0.13\textwidth]{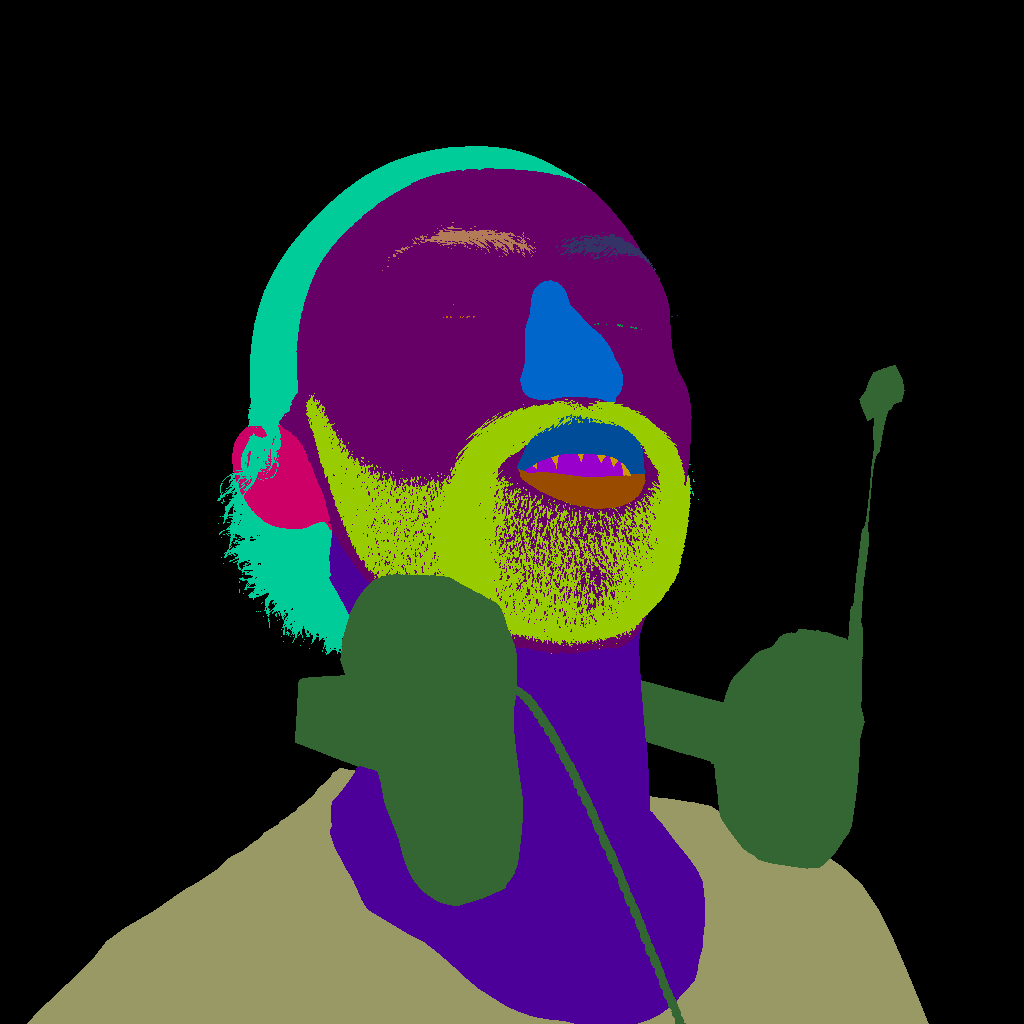} \\[-1mm]

\end{tabular}

\caption{\small Samples from FaceParse-Video alongside their ground truth annotations, illustrating diverse poses, skin tones, lighting conditions, hair and beard styles, and occlusions.}
\label{fig:faceparse_samples}
\end{figure*}

\section{Implementation Details}
\label{sec:impl_details}
\noindent\textbf{Training Details for the Image Segmenter.}
For FaceParse-Video, we train a lightweight segmentation head on a frozen C-RADIOv3-B backbone~\cite{radio}, which produces 768-dimensional features.

A four-stage deconvolution decoder combines RADIO bottleneck features with intermediate features from a frozen ResNet-50 encoder (conv1 through layer3), producing 76-channel feature maps. A two-layer ConvMLP head uses $1\times1$ convolutions with $76 \rightarrow 76$ channels and ReLU activation, followed by $76 \rightarrow 22$ channels for per-pixel logits. These convolutions preserve spatial resolution.

We train for $8$ epochs using Adam with a learning rate of $10^{-4}$, batch size $2$, and a MultiStep learning-rate schedule with decay factor $0.5$. Training images are resized to $512\times1024$. Augmentations include random affine transformations (scale $0.6$--$1.4$, translation $\pm0.3$, skew $\pm0.2$), average pooling blur, Gaussian noise, and color scaling.

\noindent\textbf{Proposal Matching for Refresh.}
Eq.~(4) of the main paper selects the same-class proposal with the highest IoU with the propagated mask. In all our experiments, this proposal replaces the propagated mask only if their IoU is at least $0.5$. Otherwise, the track keeps its propagated mask in that frame. This avoids refreshing a track with a poorly matching proposal. In the zero-shot setting, ``same-class'' refers to the image segmenter's COCO classes, since the GPT labels are assigned only after tracking.

\noindent\textbf{Track Scores on OVIS.}
OVIS AP ranks each video's tracks by a confidence score. For all methods, a track's score is the detection confidence averaged over the frames where its mask is non-empty. In each frame, the confidence comes from the same-class detection that best matches the mask, and counts as zero if their IoU is below $0.5$. The score uses the detector's classes, not the GPT labels.

\noindent\textbf{EntitySAM on FaceParse-Video.}
EntitySAM's low mIoU on FaceParse-Video comes from its labelling step. Following its own pipeline, we label its tracks with GPT-5.1, which often confuses fine-grained facial classes. If each EntitySAM track is instead given the C-RADIO class predicted for most of its pixels over the video, mIoU rises to 65.7 and fine-grained mIoU to 41.3, which is still well below \name{} (76.2 and 62.1).

\begin{table}[t]
\centering
\scriptsize
\caption{Mask fusion. Rules for resolving overlapping masks, on VIPEntitySeg with EoMT-B and SAM~2.1 ViT-S.}
\setlength{\tabcolsep}{4pt}
\begin{tabular}{lcccc}
\toprule
Mask fusion & VEQ & SQ & RQ & STQ-EN \\
\midrule
Highest logit per pixel (ours) & 53.91 & 84.12 & 64.08 & 45.27 \\
Largest mask first (DEVA~\cite{deva}) & 53.86 & 84.09 & 64.06 & 45.27 \\
\bottomrule
\end{tabular}
\label{tab:supp_fusion}
\end{table}

\section{Mask Fusion}
\label{sec:mask_fusion}
\name{} resolves overlapping masks by assigning each pixel to the instance with the highest SAM~2 logit (see Eq.~(5)). Table~\ref{tab:supp_fusion} compares this rule with the ordering of DEVA~\cite{deva}, which paints masks largest first so that smaller masks end on top. The two rules differ by at most 0.05 VEQ and yield the same STQ-EN, so \name{} is insensitive to the fusion algorithm. Before fusion, only 0.84\% of foreground pixels are claimed by more than one track, so the fusion rule decides very few pixels.

\section{Limitations}
\label{sec:limitations}
\name{} draws its corrections from image segmenters, so each correction depends only on the current frame and is unaffected by the errors that video models accumulate over time. However, these image models are not trained on video, so end-to-end methods with video-level training still achieve slightly better long-term temporal consistency. In addition, as for other methods, pixel-accurate boundaries of thin or ambiguous structures such as beards (see Figure~1(c)) remain challenging and are left for future work. \looseness=-1

\section{Track Labeling in the Zero-Shot Setting}
\label{sec:track_label}
In the zero-shot setting, the image segmenter predicts COCO classes, which differ from the benchmark's. Following EntitySAM~\cite{Ye2025EntitySAMSE}, we therefore label each track after tracking with a multimodal LLM (GPT-5.1) and EntitySAM's prompt. Each track is shown once, on the frame where its mask is largest, as a crop with everything outside the mask set to black and a red box around it. Three tracks are sent per request, at temperature 0 with high-detail images. The class list, the only dataset-specific part of the prompt, holds the benchmark's class names plus a background/stuff class, and tracks given that class are discarded. Figure~\ref{fig:llm_prompt} shows the prompt for OVIS.

\end{document}